\documentclass[letterpaper]{article} %
\usepackage{aaai2027}
\nocopyright
\usepackage{times}  %
\usepackage{helvet}  %
\usepackage{courier}  %
\usepackage[hyphens]{url}  %
\usepackage{graphicx} %
\usepackage{natbib}  %
\usepackage{caption} %
\usepackage{booktabs}
\usepackage{array}
\usepackage{amsmath,amssymb,amsthm}
\usepackage{xcolor}
\usepackage{tikz}
\usepackage{pgfplots}
\pgfplotsset{compat=1.18}
\usepgfplotslibrary{groupplots}
\usetikzlibrary{arrows.meta,positioning,calc,fit,backgrounds}

\newtheorem{proposition}{Proposition}
\newcommand{\M}[1]{\texttt{#1}}
\newcommand{\hA}{\texttt{terminus-2}}
\newcommand{\hB}{\texttt{mini-swe-agent}}

\newcommand{\PAllLuna}{0.589}

\newcommand{\PLuna}{0.620}

\newcommand{\driftHalfWidthMax}{0.069}
\newcommand{\driftHalfWidthMin}{0.040}

\newcommand{\eThreeChCap}{274}
\newcommand{\eThreeChHarness}{3}
\newcommand{\eThreeChNatural}{296}
\newcommand{\eThreeChSetupN}{38}
\newcommand{\eThreeChUndeclared}{4}

\newcommand{\eThreeDLS}{$+0.000$}
\newcommand{\eThreeDLSCI}{$[-0.073, +0.073]$}
\newcommand{\eThreeDLSStarted}{$-0.031$}
\newcommand{\eThreeDLSStartedCI}{$[-0.106, +0.041]$}
\newcommand{\eThreeDaysAfter}{40}

\newcommand{\eThreeDriftMinimax}{$[-0.122, -0.012]$}

\newcommand{\eThreeGLuna}{0.296}
\newcommand{\eThreeGMini}{0.000}

\newcommand{\eThreeGSonnet}{0.439}
\newcommand{\eThreeInsideCount}{5}

\newcommand{\eThreeN}{615}

\newcommand{\eThreePThreeAll}{4}
\newcommand{\eThreePThreeMissAll}{GPT-mini}
\newcommand{\eThreePThreeStarted}{5}
\newcommand{\eThreeSetup}{38}

\newcommand{\eThreeSetupPct}{6.2\%}

\newcommand{\gMax}{0.439}
\newcommand{\gMin}{0.000}
\newcommand{\gapChange}{$+0.132$}
\newcommand{\gapChangeCI}{$[+0.051, +0.216]$}
\newcommand{\gapChangeGraded}{$+0.121$}
\newcommand{\gapOneFifty}{$+0.163$}
\newcommand{\gapOneFiftyGraded}{$+0.142$}
\newcommand{\gapThirty}{$+0.031$}
\newcommand{\gapThirtyGraded}{$+0.021$}
\newcommand{\harnessStepsMax}{77}
\newcommand{\harnessStepsMin}{2}

\newcommand{\nHarness}{12}

\newcommand{\nPairs}{10}

\newcommand{\nRollouts}{1{,}230}

\newcommand{\nStepCapMinimax}{25}
\newcommand{\nTasks}{41}

\newcommand{\nVerifier}{3}

\newcommand{\nWallClockDeepseek}{10}
\newcommand{\oldCapCap}{100}
\newcommand{\oldCapModels}{1}
\newcommand{\oldCapReps}{17}
\newcommand{\oldCapTasks}{16}

\newcommand{\preregMaxDiff}{0.004}
\newcommand{\preregMaxDiffU}{0.020}

\newcommand{\DriftDeepseek}{+0.195\ [+0.118, +0.280]}

\newcommand{\EFiveRollouts}{615}
\newcommand{\EFourARollouts}{29}

\newcommand{\HOneBoot}{10{,}000}
\newcommand{\HOneReversals}{3}

\newcommand{\HarnCurveMinimaxTen}{0.008}

\newcommand{\HarnessNoNetDeepseek}{+0.149\ [+0.048, +0.250]}

\newcommand{\MLFidAgree}{438}

\newcommand{\MLFidN}{448}

\newcommand{\MLPElevenP}{0.005}
\newcommand{\MLPTwelveSig}{7}
\newcommand{\MLPooled}{0.706}
\newcommand{\MLRollouts}{480}

\newcommand{\MLTasks}{32}
\newcommand{\MiniFidAgree}{448}

\newcommand{\MiniFidN}{458}

\newcommand{\MiniPFifteenP}{0.009}

\newcommand{\PNineSig}{2}

\newcommand{\RankHarnDeepseekMini}{2}
\newcommand{\RankHarnDeepseekTerm}{4}

\newcommand{\RealMinimaxTen}{0.207}

\newcommand{\UnconfAware}{102}
\newcommand{\UnconfBlind}{7}
\newcommand{\ValCover}{5}

\newcommand{\WeekDriftDeepseekNoNet}{+0.083\ [+0.009, +0.162]}

\newcommand{\AwareDeclSigModels}{Sonnet, MiniMax and Luna}
\newcommand{\AwareScoreSigModels}{DeepSeek and Sonnet}
\newcommand{\CILevel}{95\%}
\newcommand{\CapFifty}{50}
\newcommand{\CapForty}{40}
\newcommand{\CapHundred}{100}
\newcommand{\CapLong}{150}
\newcommand{\CapSeventyFive}{75}
\newcommand{\CapTen}{10}
\newcommand{\CapThirty}{30}
\newcommand{\CapTwenty}{20}

\newcommand{\EFiveStarted}{615}
\newcommand{\EThreeStarted}{577}
\newcommand{\EarlyCaps}{10, 20, 30}
\newcommand{\EquivCILevel}{90\%}
\newcommand{\EquivMargin}{0.05}
\newcommand{\FamilyAlpha}{0.05/40}

\newcommand{\GoldRepeats}{2}

\newcommand{\InitialTaskPool}{45}
\newcommand{\MFortyFiveRollouts}{369}
\newcommand{\MFortySevenAnchors}{10}

\newcommand{\MFortySevenFresh}{150}

\newcommand{\MFortySevenPool}{455}
\newcommand{\MFortySevenReps}{2}
\newcommand{\MFortySevenSeed}{47}
\newcommand{\MFortySixRollouts}{246}

\newcommand{\MiniRollouts}{612}
\newcommand{\NetworkExcluded}{3}

\newcommand{\NonNaturalMaxModel}{MiniMax}

\newcommand{\ORMult}{2.42}

\newcommand{\PeriodEFive}{week 7}
\newcommand{\PeriodEThree}{week 7}
\newcommand{\PeriodGapWeeks}{6}
\newcommand{\PeriodHarness}{week 7}
\newcommand{\PeriodMFiftyThree}{weeks 8--9}
\newcommand{\PeriodMFortyFive}{week 7}
\newcommand{\PeriodMFortySeven}{weeks 7--8}
\newcommand{\PeriodMFortySix}{week 7}
\newcommand{\PeriodML}{week 7}
\newcommand{\PeriodMain}{week 1}
\newcommand{\PeriodSpanMax}{4}
\newcommand{\PeriodSpanMin}{1}

\newcommand{\nCapTenModels}{3}

\newcommand{\nDriftModels}{2}

\newcommand{\nFollowRepeats}{3}

\newcommand{\nModels}{5}
\newcommand{\nNetworkTasks}{3}

\newcommand{\nPerModel}{246}
\newcommand{\nRepeats}{6}

\newcommand{\ModRatioLuna}{27}
\newcommand{\ModRatioMini}{23}

\newcommand{\ModRatioSonnet}{49}
\newcommand{\ModReasonDeepSeek}{93\%}

\newcommand{\ModReasonMiniMax}{8\%}

\newcommand{\LCAnchorCaps}{10, 30, 150}
\newcommand{\LCAnchorDeepseekTen}{+0.167\ [+0.000, +0.350]}

\newcommand{\LCCloneAgree}{180}
\newcommand{\LCCloneDiffFailClonePass}{1}
\newcommand{\LCCloneDiffPassCloneFail}{2}
\newcommand{\LCCloneN}{183}

\newcommand{\LCCloneSkipped}{3}

\newcommand{\LCFamilyAlpha}{0.05/40}

\newcommand{\LCFlagged}{13}
\newcommand{\LCFloorUsdMini}{98\%}

\newcommand{\LCNeverStarted}{30}
\newcommand{\LCNoReportMax}{28}
\newcommand{\LCNoReportMin}{14}
\newcommand{\LCNotRun}{1}

\newcommand{\LCPFivePairs}{10}
\newcommand{\LCPFiveSig}{8}

\newcommand{\LCPSixOutHigh}{\ensuremath{-}0.247\ [\ensuremath{-}0.360, \ensuremath{-}0.137]}
\newcommand{\LCPSixOutHighBudget}{57{,}960}
\newcommand{\LCPSixOutLow}{\ensuremath{-}0.087\ [\ensuremath{-}0.193, +0.025]}
\newcommand{\LCPSixOutLowBudget}{3{,}126}
\newcommand{\LCPSixOutVerdict}{inconclusive}
\newcommand{\LCPSixQuantiles}{0.10, 0.25, 0.50, 0.75, 0.95}

\newcommand{\LCPSixTotHigh}{\ensuremath{-}0.223\ [\ensuremath{-}0.337, \ensuremath{-}0.110]}
\newcommand{\LCPSixTotLow}{\ensuremath{-}0.027\ [\ensuremath{-}0.129, +0.073]}
\newcommand{\LCPSixTotVerdict}{inconclusive}
\newcommand{\LCPSixUsdHigh}{\ensuremath{-}0.243\ [\ensuremath{-}0.357, \ensuremath{-}0.134]}

\newcommand{\LCPSixUsdLow}{\ensuremath{-}0.190\ [\ensuremath{-}0.283, \ensuremath{-}0.107]}
\newcommand{\LCPSixUsdLowBudget}{\$0.009}
\newcommand{\LCPSixUsdMiniLow}{0.010}
\newcommand{\LCPSixUsdMinimaxLow}{0.200}
\newcommand{\LCPSixUsdOrHigh}{\ensuremath{-}0.227\ [\ensuremath{-}0.339, \ensuremath{-}0.113]}
\newcommand{\LCPSixUsdOrLow}{\ensuremath{-}0.003\ [\ensuremath{-}0.043, +0.040]}
\newcommand{\LCPSixUsdOrVerdict}{inconclusive}
\newcommand{\LCPSixUsdVerdict}{refuted}
\newcommand{\LCPThreeVerdict}{valid at every limit}

\newcommand{\LCPredictions}{34}
\newcommand{\LCQThreeAurocMax}{0.48}
\newcommand{\LCQThreeAurocMin}{0.42}
\newcommand{\LCQThreeN}{860}
\newcommand{\LCQThreeSonnet}{0.424\ [0.341, 0.498]}

\newcommand{\LCQTwoVerdict}{survives}

\newcommand{\LCRollouts}{1{,}600}
\newcommand{\LCRowsPartial}{4}
\newcommand{\LCRowsReplication}{20}
\newcommand{\LCRowsSecond}{10}

\newcommand{\LCValidCaps}{10, 20, 30, 50, 100}

\newcommand{\MBndNeed}{7}
\newcommand{\MBndOf}{14}
\newcommand{\MBndPflip}{4\%}
\newcommand{\MBndPflipHi}{66\%}
\newcommand{\MCBillAheadHi}{\$0.030}
\newcommand{\MCBillAheadIv}{+0.137\ [+0.024, +0.246]}
\newcommand{\MCBillAheadLo}{\$0.024}

\newcommand{\MCBillBehindFrom}{\$0.17}
\newcommand{\MCMissing}{11}
\newcommand{\MCOutHigh}{\ensuremath{-}0.247\ [\ensuremath{-}0.360, \ensuremath{-}0.137]}
\newcommand{\MCOutLow}{+0.077\ [\ensuremath{-}0.037, +0.190]}
\newcommand{\MCOutVerdict}{inconclusive}
\newcommand{\MCSweepN}{13}
\newcommand{\MCTotHigh}{\ensuremath{-}0.223\ [\ensuremath{-}0.337, \ensuremath{-}0.110]}
\newcommand{\MCTotLow}{+0.173\ [+0.060, +0.286]}
\newcommand{\MCTotLowBudget}{74k}
\newcommand{\MCTotVerdict}{confirmed}
\newcommand{\MCUsdBehind}{11}
\newcommand{\MCUsdHigh}{\ensuremath{-}0.243\ [\ensuremath{-}0.357, \ensuremath{-}0.134]}
\newcommand{\MCUsdLow}{\ensuremath{-}0.160\ [\ensuremath{-}0.243, \ensuremath{-}0.080]}
\newcommand{\MCUsdOrHigh}{\ensuremath{-}0.227\ [\ensuremath{-}0.339, \ensuremath{-}0.113]}
\newcommand{\MCUsdOrLow}{\ensuremath{-}0.033\ [\ensuremath{-}0.107, +0.037]}
\newcommand{\MCUsdOrVerdict}{inconclusive}
\newcommand{\MCUsdVerdict}{refuted}
\newcommand{\MCostAgentH}{205}
\newcommand{\MCostApiBilled}{\$320}
\newcommand{\MCostApiLogged}{\$236}
\newcommand{\MCostDedupe}{30\%}
\newcommand{\MCostDiffMB}{47}
\newcommand{\MCostLiveH}{68}
\newcommand{\MCostLiveRatio}{0.33}
\newcommand{\MCostRatio}{1.8}
\newcommand{\MCostReplayH}{378}
\newcommand{\MDCIHi}{1.5\%}
\newcommand{\MDFlips}{1}
\newcommand{\MDN}{373}

\newcommand{\MDecDiffer}{24}
\newcommand{\MDecFlips}{3}
\newcommand{\MDecLate}{5}

\newcommand{\MEarlyRate}{1.3\%}
\newcommand{\MExBillHardLow}{\ensuremath{-}0.033\ [\ensuremath{-}0.107, +0.037]}
\newcommand{\MExBillHardVerdict}{inconclusive}
\newcommand{\MExBillSoftLow}{+0.097\ [+0.013, +0.180]}
\newcommand{\MExBillSoftVerdict}{confirmed}
\newcommand{\MExCovered}{3{,}417}
\newcommand{\MExNeeded}{3{,}423}
\newcommand{\MExTotLow}{+0.093\ [\ensuremath{-}0.020, +0.203]}
\newcommand{\MExTotVerdict}{inconclusive}
\newcommand{\MFidDiffer}{0}

\newcommand{\MHazMinimax}{4 of 30}
\newcommand{\MRunDiscDisMax}{19\%}
\newcommand{\MRunDiscDisMin}{7\%}
\newcommand{\MRunDiscWithinMax}{49\%}
\newcommand{\MRunDiscWithinMin}{14\%}
\newcommand{\MRunFreshDisMax}{26\%}
\newcommand{\MRunFreshDisMin}{7\%}
\newcommand{\MRunFreshWithinMax}{53\%}
\newcommand{\MRunFreshWithinMin}{21\%}
\newcommand{\MSelCompTen}{0.125}
\newcommand{\MSelCompTenWorse}{98\%}
\newcommand{\MSelCurveFifty}{0.012}
\newcommand{\MSelCurveTen}{0.017}
\newcommand{\MSelCurveThirty}{0.017}
\newcommand{\MSelSparseFifty}{0.073}
\newcommand{\MSelSparseThirty}{0.043}
\newcommand{\MSelSplits}{500}
\newcommand{\MSpCorrFifty}{+0.032\ [\ensuremath{-}0.003, +0.075]}
\newcommand{\MSpCurveFifty}{0.012}
\newcommand{\MSpCurveThirty}{0.017}
\newcommand{\MSpDiffHundred}{4}
\newcommand{\MSpFifty}{0.053}
\newcommand{\MSpThirty}{0.048}
\newcommand{\MWorstCells}{11}

\newcommand{\SHAbortTrials}{22}
\newcommand{\SHBoundary}{306}

\newcommand{\SHCapRun}{250}
\newcommand{\SHClockDeepseek}{4}
\newcommand{\SHClockMinimax}{19}
\newcommand{\SHClockNew}{12{,}000}
\newcommand{\SHClockOld}{3000}
\newcommand{\SHClockStepHi}{216}
\newcommand{\SHClockStepLo}{120}

\newcommand{\SHCrossHi}{50}
\newcommand{\SHCrossLo}{30}
\newcommand{\SHGridAdverse}{3}
\newcommand{\SHGridN}{4}
\newcommand{\SHHarnessVersion}{2.4.6}
\newcommand{\SHLitellmVersion}{1.106.0}
\newcommand{\SHLongPairs}{10}
\newcommand{\SHLunaMissing}{2}
\newcommand{\SHMcpVersion}{2.3.0}
\newcommand{\SHMiniGap}{\ensuremath{-}0.016\ [\ensuremath{-}0.057, +0.024]}

\newcommand{\SHRegradeFlips}{0}
\newcommand{\SHRegradeHi}{3.5\%}
\newcommand{\SHRegradeN}{104}
\newcommand{\SHRegradeShare}{10\%}
\newcommand{\SHRegradeTarget}{2\%}
\newcommand{\SHReplayFail}{9}
\newcommand{\SHReplayRetried}{42}
\newcommand{\SHRepsOne}{1}
\newcommand{\SHRepsPair}{2}
\newcommand{\SHRollouts}{1{,}048}
\newcommand{\SHRowsNoResult}{2}

\newcommand{\SHSetupTimeout}{1200}
\newcommand{\SHSpend}{\$260}

\newcommand{\SHStateAgree}{16{,}239}
\newcommand{\SHStateN}{16{,}270}

\newcommand{\SHTermModels}{1}
\newcommand{\SHTermReps}{3}
\newcommand{\SHTermRollouts}{246}

\newcommand{\SHTokHigh}{\ensuremath{-}0.407\ [\ensuremath{-}0.516, \ensuremath{-}0.293]}
\newcommand{\SHTokLow}{+0.340\ [+0.237, +0.445]}
\newcommand{\SHTrivial}{4{,}880}
\newcommand{\SHTrivialFrom}{20}

\newcommand{\SHUsdHigh}{\ensuremath{-}0.417\ [\ensuremath{-}0.527, \ensuremath{-}0.301]}
\newcommand{\SHUsdLow}{+0.100\ [+0.010, +0.193]}

\newcommand{\SHValidCapMax}{200}
\newcommand{\SHValidCapMin}{5}

\newcommand{\SHValidStepMax}{9}
\newcommand{\SHValidStepMin}{1}
\newcommand{\SHWorstLong}{\ensuremath{-}0.293\ [\ensuremath{-}0.407, \ensuremath{-}0.177]}
\newcommand{\SHWorstTen}{+0.223\ [+0.081, +0.363]}
\newcommand{\SHWorstTrials}{44}

\newcommand{\SYCalls}{59{,}758}
\newcommand{\SYDblCalls}{210}
\newcommand{\SYDblTimeouts}{2}
\newcommand{\SYDedupCall}{87.4\%}
\newcommand{\SYDedupLive}{85.5\%}
\newcommand{\SYDedupReplay}{82.9\%}
\newcommand{\SYDedupStop}{47.6\%}
\newcommand{\SYDenseAllCaps}{17}

\newcommand{\SYDenseAllPerRollout}{1.68}

\newcommand{\SYFinalPerRollout}{0.05}
\newcommand{\SYMaxActions}{5}
\newcommand{\SYMaxActionsMiniLuna}{4}
\newcommand{\SYMultiActionPct}{1.69\%}
\newcommand{\SYMultiLuna}{9.4\%}
\newcommand{\SYMultiMini}{11.9\%}
\newcommand{\SYMultiSonnet}{0\%}
\newcommand{\SYNetErr}{6}
\newcommand{\SYNetErrCells}{190}
\newcommand{\SYReplayRatio}{1.84}

\newcommand{\SYShareClockPooled}{6.8\%}
\newcommand{\SYShareDeepseek}{4.4\%}
\newcommand{\SYShareLuna}{14.7\%}
\newcommand{\SYShareMiniMedian}{56\%}
\newcommand{\SYShareMiniSpan}{27}
\newcommand{\SYShareMinimax}{5.8\%}
\newcommand{\SYShareSonnet}{15.8\%}
\newcommand{\SYSnapActions}{61{,}070}
\newcommand{\SYSnapMax}{311}
\newcommand{\SYSnapMedian}{0.66}
\newcommand{\SYSnapPNinety}{2.1}
\newcommand{\SYSparsePerRollout}{1.00}
\newcommand{\SYStepMismatch}{32.5\%}

\newcommand{\SYZeroCostFinal}{994}

\newcommand{\UCSparseCalls}{0.57}
\newcommand{\UCDenseCalls}{1.25}
\newcommand{\UCDenseOverSparse}{2.2}
\newcommand{\UCTenGain}{+9.9 [+4.5, +16.4] points}
\newcommand{\UCFiftyGain}{+3.2 [-0.3, +7.5] points}
\newcommand{\UCRollouts}{1500}

\newcommand{\SHStatePct}{99.8\%}

\newcommand{\MDecBiasMinPts}{16}
\newcommand{\MDecBiasMaxPts}{52}

\newcommand{\IntHOneHolm}{35}
\newcommand{\IntN}{50}
\newcommand{\HTwoGapMinPts}{3.0}
\newcommand{\HTwoGapMaxPts}{37.8}
\newcommand{\HTwoGapMinimaxPts}{3.0}
\newcommand{\IntHTwoHolm}{34}

\newcommand{\InfAgreeMin}{95\%}
\newcommand{\InfAgreeMax}{100\%}
\newcommand{\InfOutBand}{6}
\newcommand{\InfCells}{24}

\newcommand{\NetFlagOne}{17}
\newcommand{\NetRollOne}{1500}
\newcommand{\NetSonnetOne}{12}

\newcommand{\NetFlagTwo}{35}
\newcommand{\NetRollTwo}{1048}
\newcommand{\NetSonnetTwo}{16}

\newcommand{\NetExclHOneRange}{16--52}
\newcommand{\NetExclHTwoRange}{3--40}
\newcommand{\NetExclVerdict}{confirmed}

\newcommand{\RealThirtyStoppedStarted}{\ensuremath{-}0.061 [\ensuremath{-}0.167, +0.041]}
\renewcommand{\MSpCorrFifty}{+0.032 [+0.002, +0.068]}
\renewcommand{\UCFiftyGain}{+3.2 [+0.2, +6.8] points}
\newcommand{\HTwoSelTen}{+20.3 [+13.2, +27.3] points}

\newcommand{\HTwoSelTasks}{148}
\newcommand{\HTwoSelTenRound}{20}
\newcommand{\UCTenGainRound}{10}
\newcommand{\LCPOneTenPts}{+21.7\ [+9.7, +33.0]}
\newcommand{\LCPOneLongPts}{\ensuremath{-}24.7\ [\ensuremath{-}36.0, \ensuremath{-}13.7]}
\newcommand{\SHOneTenPts}{+36.7\ [+26.0, +47.7]}
\newcommand{\SHOneLongPts}{\ensuremath{-}40.0\ [\ensuremath{-}51.3, \ensuremath{-}28.7]}
\newcommand{\SHOneRunPts}{\ensuremath{-}42.7\ [\ensuremath{-}53.7, \ensuremath{-}31.0]}
\newcommand{\MWorstLowPts}{+21.0\ [+8.4, +32.3]}
\newcommand{\MWorstHighPts}{\ensuremath{-}23.7\ [\ensuremath{-}35.3, \ensuremath{-}12.3]}

\newcommand{\ReplayGapMaxPts}{3.3}
\newcommand{\LCPopWidestPts}{4.1}
\newcommand{\RealThirtyCompPts}{+17.9 [+8.1, +27.6]}
\newcommand{\RealThirtyStoppedPts}{\ensuremath{-}8.9 [\ensuremath{-}20.3, +1.6]}

\newcommand{\gMaxPct}{44\%}
\newcommand{\EquivMarginPts}{5}
\newcommand{\MFiveIThirtyOne}{+35 [+29, +42]}
\newcommand{\MFiveDCompOne}{22}
\newcommand{\MFiveDStopOne}{13}

\newcommand{\MFiveIThirtyTwo}{+52 [+45, +58]}
\newcommand{\MFiveDCompTwo}{32}
\newcommand{\MFiveDStopTwo}{20}

\newcommand{\MFiveCompMmxTwo}{3\%}

\newcommand{\MFiveLeakMmx}{44}
\newcommand{\MFiveLeakRuns}{600}

\newcommand{\LongRealAgreeMaxPts}{4}
\newcommand{\LongRealMmxTwoPts}{21}
\newcommand{\RealThirtyMmxTwoNoSeen}{57.3\%}
\newcommand{\MFiveLeakMmxTwo}{9}
\newcommand{\MFiveLeakMmxOne}{35}
\newcommand{\MFiveAllTasks}{150}
\newcommand{\MFiveDroppedTasks}{93}
\newcommand{\MFiveLimitSeen}{19}
\newcommand{\MFiveLimitSeenI}{+54}
\newcommand{\MFiveDStopCIOne}{\ensuremath{-}13 [\ensuremath{-}20, \ensuremath{-}7]}
\newcommand{\MFiveDCompCIOne}{+22 [+15, +29]}
\newcommand{\MFiveDStopCITwo}{\ensuremath{-}20 [\ensuremath{-}27, \ensuremath{-}13]}
\newcommand{\MFiveDCompCITwo}{+32 [+26, +39]}
\newcommand{\PeriodMFiftyFour}{week 12}
\newcommand{\PeriodMFiftyFive}{week 12}

\newcommand{\MFourFetchTasksOne}{144}
\newcommand{\MFourFetchTasksTwo}{148}

\newcommand{\CleanDCompOne}{+20 [+9, +32]}
\newcommand{\CleanDStopOne}{\ensuremath{-}12 [\ensuremath{-}24, \ensuremath{-}1]}
\newcommand{\CleanIOne}{+32}
\newcommand{\CleanDCompTwo}{+34 [+24, +45]}
\newcommand{\CleanDStopTwo}{\ensuremath{-}18 [\ensuremath{-}29, \ensuremath{-}6]}
\newcommand{\CleanITwo}{+52}
\newcommand{\CleanN}{57}
\newcommand{\EndedDCompOne}{+19 [+12, +27]}
\newcommand{\EndedIOne}{+33 [+27, +39]}
\newcommand{\EndedExtraOne}{8}
\newcommand{\EndedDCompTwo}{+36 [+29, +43]}
\newcommand{\EndedITwo}{+56 [+49, +62]}
\newcommand{\EndedExtraTwo}{11}
\newcommand{\ExNotSub}{292}
\newcommand{\ExPass}{167}

\title{Same Runs, Different Winner: Step-Limit Leaderboards\\ Can Pick the Wrong Coding Agent}
\author{Amit Singh Bhatti, Vishal Vaddina}
\affiliations{Phi Labs, Quantiphi\\
\{amit.bhatti, vishal.vaddina\}@quantiphi.com}

\begin{document}
\maketitle

\begin{abstract}
Coding-agent leaderboards compare models under a step limit, and their charts estimate how each model would score
with fewer steps by reading shorter limits off one longer run. The SWE-bench leaderboard's chart counts a task as solved
at a limit only if the agent submitted a passing answer within that many steps (\emph{completion-only} scoring). But
an agent that runs out of steps still leaves code behind, and that code often already passes the hidden tests. We
grade it instead (the \emph{stopped-state} score). In a pre-registered test we stopped GPT-5.4-mini and MiniMax-M3 at a
real 30-step limit on \MFortySevenFresh{} held-out SWE-bench Verified tasks, under two agent harnesses, and scored the
same runs both ways. The two scores name opposite winners: completion-only puts GPT-5.4-mini ahead by \MFiveDCompOne{}
and \MFiveDCompTwo{} points, while the code the runs left puts MiniMax-M3 ahead by \MFiveDStopOne{} and \MFiveDStopTwo{}.
All four 95\% intervals exclude zero, and the registered test that the two scores differ is confirmed on both harnesses. Post
hoc, the flip remains after dropping the \MFiveDroppedTasks{} tasks in which MiniMax-M3 read outside copies of the code.
In long runs of five models, completion-only understates every model at 10 steps, by \MDecBiasMinPts{}--\MDecBiasMaxPts{}
points on \hA{}, and, as pre-registered, the step limit itself reorders the pair. Our measurement system,
CURVE (\textbf{C}ap-\textbf{U}naware \textbf{R}eplay for \textbf{V}alidated \textbf{E}valuation), snapshots the repository after every step or replays logs, so one
long run gives the stopped-state score at every smaller limit; it matched real 30-step runs in three of four
model--harness cells, for an extra third of the agents' container time. Rankings built on completion-only scores can pick the
wrong model for a budget; grading where runs stop gives the ranking a budget-limited deployment actually gets.
\end{abstract}
\begin{figure}[!t]
\centering
\input{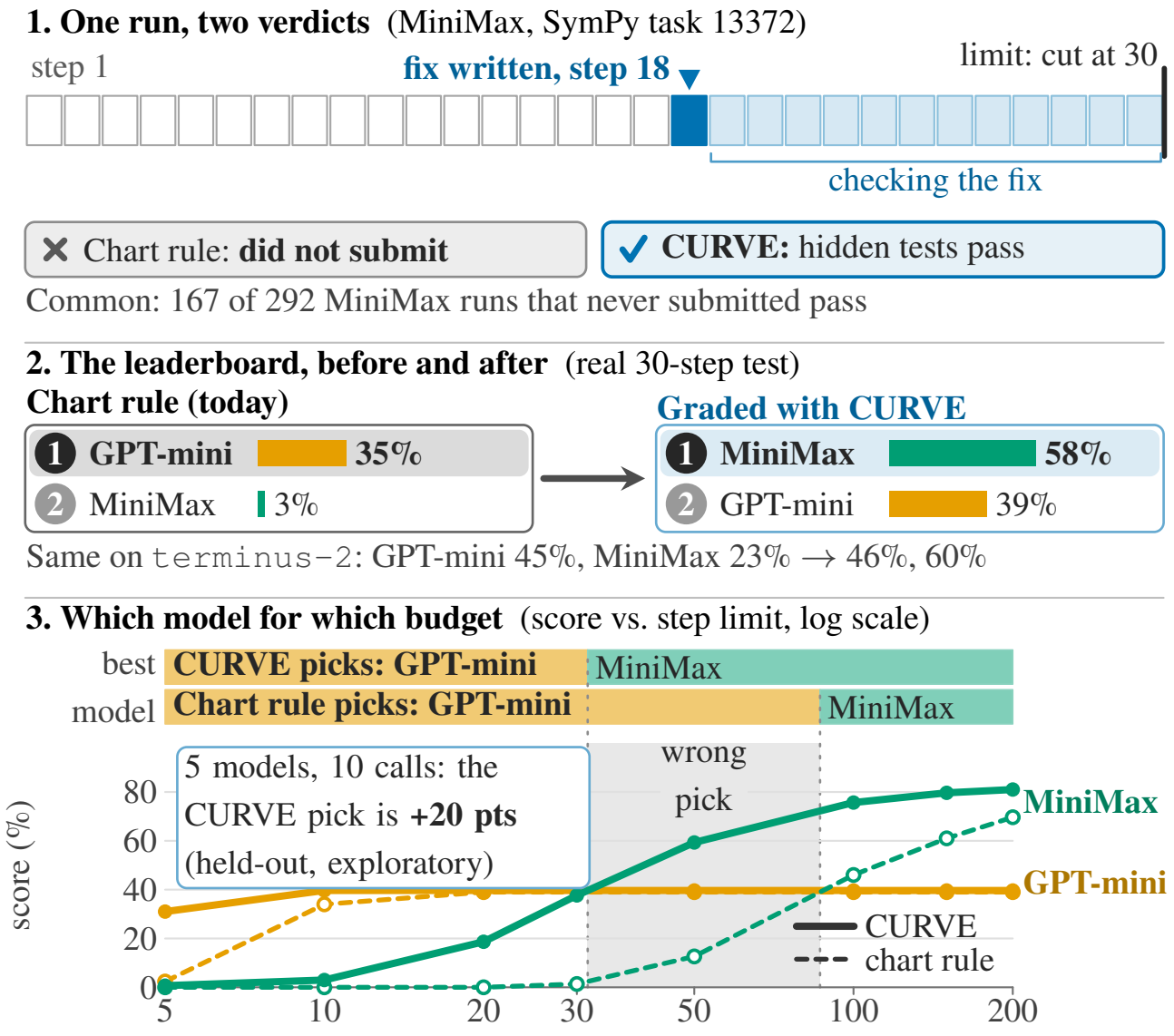}
\caption{What changes when runs are graded where the limit stops them. Chart rule: the step-limit chart counts a
run only if it submitted within the limit and passed (completion-only). CURVE: our system snapshots the repository after
every step and grades the state at the limit (stopped state). (1) A real MiniMax-M3 run writes its fix at step 18 and is
still checking it when the 30-step limit stops it. (2) Pre-registered test, 150 held-out SWE-bench Verified tasks, real
30-step limit, two runs each: the two rules rank GPT-5.4-mini (GPT-mini) and MiniMax-M3 in opposite order on both
agent harnesses (each label rounded separately). (3) Long runs on \texttt{mini-swe-agent}, the leaderboard's harness: which model is better depends on
the step budget, and the chart rule moves the switch point far later; the callout is the exploratory five-model
selection result of \S\ref{sec:select}.}
\label{fig:teaser}
\end{figure}

\section{Introduction}\label{sec:intro}
\begin{figure*}[t]
\centering
\resizebox{\textwidth}{!}{\input{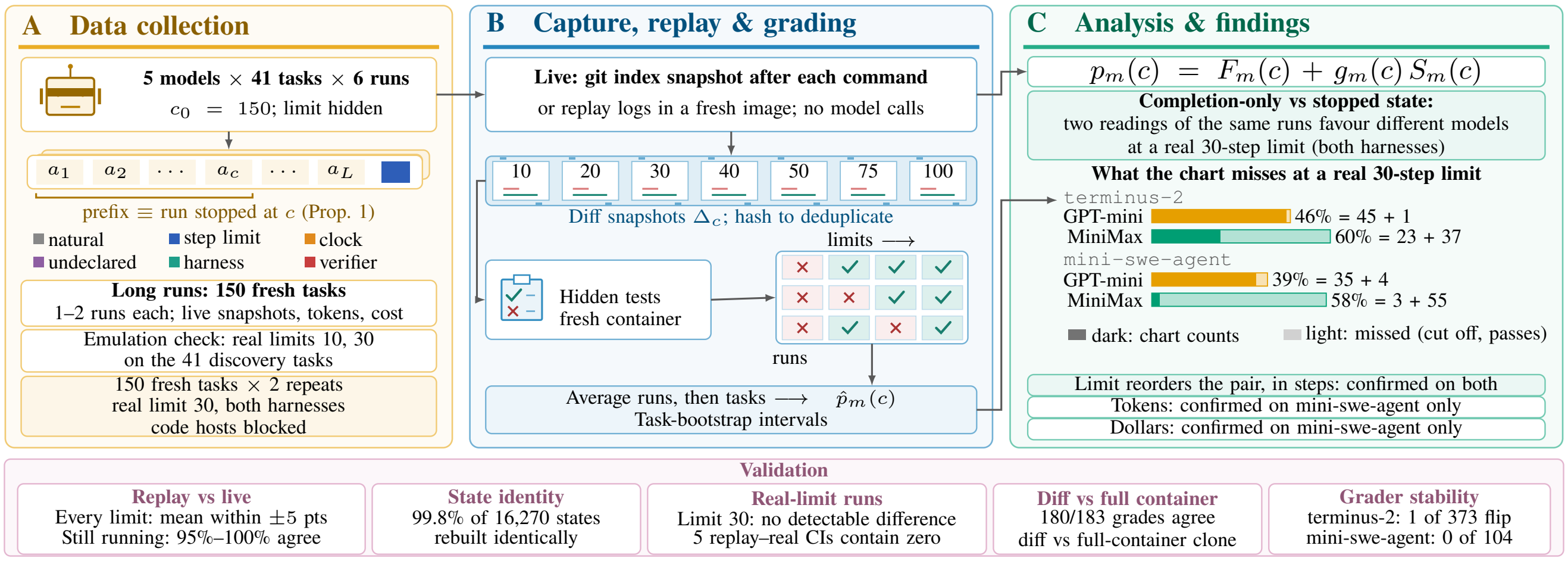}}
\caption{Study overview. (A) Data: limit-blind runs at a large limit $c_0$ (the limit of the long run; the agent is never
told it) on the discovery tasks, several per task, coloured by how each run ended (natural: submitted; step limit: hit
the limit; clock: wall-clock limit; undeclared: stopped without submitting; harness or verifier: error); long runs on 150 fresh tasks with live snapshots; independent real-limit runs; and the real
30-step test on the fresh tasks with code hosts blocked. (B) Capture, replay and grading: the repository is snapshotted
live after each command (git index) or rebuilt by replaying logged commands in a fresh image; each distinct diff is
graded once by the hidden tests, and the pass/fail grid is averaged over runs and tasks. (C) Analysis and findings: the
decomposition of Equation~\ref{eq:decomp}, the measured split of each stopped-state score at the real 30-step limit into the part the chart counts ($F$) and the part it misses ($gS$, runs cut off whose code already passes; each value rounded separately), the two headline
findings, and the reversal's verdict in each budget unit. Validation band: replay versus live on \hA{}, state identity on
\hB{}, real-limit runs on the discovery tasks, and grader stability on both.}
\label{fig:system}
\end{figure*}
A coding-agent leaderboard reports one resolved rate per submission \citep{swebench2024}, but every run stops at some
limit. In an audit of 20 SWE-bench Verified submissions (Appendix~\ref{sec:limitsaudit}), those that record a limit use
250 steps, 150 calls or 100 iterations, usually with a \$3 per-task cost budget. The leaderboard shows none of them, and
its shared bash-only configuration fixes one limit for every model.

The dependence on the limit is recognised, and it is usually measured by reading smaller limits off a longer run. The
leaderboard's resolved-versus-step-limit chart for its \texttt{mini-swe-agent} entries counts a task as solved at limit
$c$ only if the run was resolved and used at most $c$ model calls in total \citep{swebenchsite2026}; a maintainer uses
the same reading to conclude that GPT-5 models gain little after 30 steps \citep{lieret2025gpt5}, and SWE-smith derives
step-limit curves the same way \citep{swesmith2025}. This \emph{completion-only}
reading answers a well-defined question: would the run have submitted, declared itself done, in time? A deployment that stops an
agent at $c$ steps keeps a different thing, the repository the agent left. The two differ whenever a run reaches a
passing state before it submits, as when an agent writes a fix and then keeps testing it, and in real \CapThirty{}-step runs of our emulation check on the \nTasks{} tasks we used to form our hypotheses (the
\emph{discovery} tasks) the share of limit-stopped runs that already passed
reached up to \gMaxPct, depending on the model. Scoring such a run as failed is like an examiner who marks
only the papers handed in early: it treats a run the limit cut off as a failed run, although what a deployment keeps,
the code in the repository, can be graded directly.

\paragraph{An example.} In our real 30-step test, MiniMax-M3 under \hB{} worked on the SymPy task
\texttt{sympy\_\_sympy-13372}, a crash when a product such as \texttt{Mul(x, Max(0, y))} is evaluated numerically.
It edited \texttt{core/evalf.py} at step 18 and spent steps 19--30 re-running the failing case, comparing against the
original code and reading the existing tests. The limit stopped it before it submitted, so completion-only scoring
records a failure; the hidden tests pass on the repository it left. This is common: \ExNotSub{} of MiniMax-M3's 300
runs there stopped without submitting, and \ExPass{} of those already passed.

We measure the second quantity, the \emph{stopped-state score}: the pass rate of the repository at the moment the
limit stops each run, for agents that never see their limit. Our instrument, CURVE (Cap-Unaware Replay for Validated Evaluation), snapshots the repository after
every agent command into a separate git index, or rebuilds it by replaying logged commands in a fresh container,
tags each state with the harness's own model-call counter, and grades each distinct state once with the hidden tests
(Figure~\ref{fig:system}, \S\ref{sec:system}). Because the harness never tells the agent its limit, one long run gives the stopped-state score at every
smaller limit, provided serving does not change between runs (Proposition~\ref{prop:emu}; \S\ref{sec:rq3} tests this).

We use it on SWE-bench Verified with five models, called here Sonnet (\M{claude-sonnet-5}), MiniMax (\M{minimax-m3}), Luna (\M{gpt-5.6-luna}),
DeepSeek (\M{deepseek-v4-flash}) and GPT-mini (\M{gpt-5.4-mini}) (\S\ref{sec:setup}), at provider-default settings and two agent harnesses, \hA{}
and \hB{} (the leaderboard's harness), in the studies of
Table~\ref{tab:studies}. On fresh tasks (\MFortySevenFresh{} tasks not used to form the hypotheses) stopped by a real 30-step limit, completion-only scoring and the stopped state of
the same runs name different winners on both harnesses (Figure~\ref{fig:teaser}). Reading a 10-step limit by completion
understates every model by \MDecBiasMinPts{}--\MDecBiasMaxPts{} points on \hA{} and \HTwoGapMinPts{}--\HTwoGapMaxPts{} on
\hB{}, and across limits 10 to 100 the difference between two models moves detectably in \IntHOneHolm{} of \IntN{} pair--limit comparisons on \hA{}
(\S\ref{sec:rq-missing}). The limit itself reorders
GPT-mini and MiniMax, a reversal pre-registered and confirmed under both harnesses
(\S\ref{sec:rq2}); on \hB{}, the limit at which they swap differs between two collection weeks, which also differ in how MiniMax was served. Replay reproduces live
snapshots; against real 30-step runs a long run shows no detectable difference on the discovery tasks and comes within
\LongRealAgreeMaxPts{} points on \hA{}, but not for MiniMax on \hB{} across collections (\S\ref{sec:rq3}). Section~\ref{sec:discussion} draws the consequence for choosing models under a budget, and
Table~\ref{tab:status} marks each result as pre-registered or exploratory.

\section{Related Work}\label{sec:related}
\paragraph{Benchmarks and evaluation reliability.} SWE-bench evaluates repository-level issue resolution
\citep{swebench2024}; its Verified subset is human-validated \citep{swebverified}, and OpenAI later reported
contamination and test-quality concerns \citep{openairetire2026}. SWE-agent studies agent--computer interfaces
\citep{sweagent2024}, \texttt{mini-swe-agent} uses a plain shell \citep{miniswe}, and Terminal-Bench introduces the
Harbor harness \citep{terminalbench2026}. Leaderboard analyses report unresolved adjacent comparisons
\citep{converged2026}, run-to-run variation \citep{randomness2026} and other ranking uncertainty \citep{hardy2026};
flaky tests and resource limits add noise \citep{monkeys2024,infranoise2026}.

\paragraph{Budgets and compute.} \citet{aiagents2024} argue for accuracy--cost frontiers and HAL \citep{hal2025} reports them from a separate run per
setting, METR measures capability as a human time horizon \citep{kwa2025metr}, and
\citet{curveshift2026} separate level from shape across releases. The closest work is \citet{mcfadyen2026}: they read
the score at every token budget off one long trajectory, crediting a task once its first correct submission falls within
the budget, find that fixed budgets understate newer models, and recommend comparing models at matched budgets (see
also \citealp{aisi2026}). \citet{liu2026elotoken} likewise track the best scored submission per budget on open-ended
tasks. Both credit what the agent submitted. Where an agent may submit many times, as in their settings, that is close to
the state at the budget; under SWE-bench's single submission, a run that finishes later has submitted nothing at the
limit, yet its repository may already pass; we grade that stopped state, for agents that never see the limit.
Anytime benchmarking in optimisation also reads a curve off one run \citep{hansen2016cocoperf}, but there the
best value so far is always observable; for an agent it must be recovered. Our score decomposition is the
cumulative-incidence view of competing risks \citep{finegray1999}. Related tools track budgets
\citep{budgettool2025} or predict remaining resource use \citep{bagen2026}.

\paragraph{Replay and partial outcomes.} \citet{swesmith2025} derive step-limit curves from a longer run, counting a
success after the limit as a failure, which is the completion-only rule. \citet{failfast2026} replay command prefixes and
grade intermediate patches to train failure predictors, \citet{swereplay2026} reuse archived trajectories for test-time
scaling, and \citet{replaygap2026} separates replay fidelity from validity. Our contribution is a measurement
finding. Scoring the stopped repository state at each limit, with conditions under which replay identifies
it and validation against live snapshots and independent real-limit runs, shows that completion-only scoring
underestimates scores and shifts comparisons, including a pre-registered ranking reversal.

\section{Problem Formulation}\label{sec:method}
\label{sec:curve}
\paragraph{Stopped-state score.} A \emph{rollout} is one execution on one task. A \emph{step} is one model call, which can issue several commands; we
write \emph{limit} for a limit in steps and \emph{budget} for a limit in tokens or dollars. Let $L$ be a rollout's last step and
$T$ the step at which it ends on its own, almost always by \emph{submitting}, i.e.\ declaring it is done ($T=\infty$ if a
limit stops it). The grade under limit $c$ is $Y_c\in\{0,1\}$,
and a missing grade counts as failure. For model $m$ the stopped-state score is $p_m(c)=\Pr_m(Y_c=1)$, and with
$\mathcal N_c=\{T\le c\}$ it decomposes as
\begin{equation}\label{eq:decomp}
p_m(c)=F_m(c)+g_m(c)\,S_m(c),
\end{equation}
where $F_m(c)=\Pr_m(\mathcal N_c,Y_c=1)$ counts runs that had ended by step $c$ and pass,
$S_m(c)=1-\Pr_m(\mathcal N_c)$ is the share of runs not yet completed, and
$g_m(c)=\Pr_m(Y_c=1\mid\mathcal N_c^{\mathsf c})$ is the pass rate among them. The completion-only reading reports
$F_m(c)$ alone, which is the leaderboard chart's rule (resolved, and ended within $c$ calls); it omits $g_mS_m$, the passing states among runs still going or stopped otherwise.

\begin{proposition}[limit emulation]\label{prop:emu}
Assume (i) the harness is \emph{limit-blind}: conditional on history, the action distribution does not depend on $c$,
which enters only as a stopping rule; and (ii) the environment, other stopping mechanisms and verifier have the same
conditional laws across limits. For $c\le c_0$, the history stopped at $c$ or an earlier ending has the same law under
limit $c$ as the corresponding prefix under limit $c_0$.
\end{proposition}
\begin{proof}
Couple both protocols on the same random inputs. Their histories agree until step $c$ or an earlier ending.
\end{proof}
So one run at a large limit $c_0$ (our long runs use \CapLong{} steps on \hA{} and \SHCapRun{} on \hB{}) identifies $F_m(c)$ and $S_m(c)$, and grading the state at $c$ identifies $g_m(c)$.
Without that grade, $p_m(c)$ is only bounded, $p_m(c)\in[F_m(c),F_m(c)+S_m(c)]$. Wall-clock termination under machine
load can violate (ii), and so can a changed serving period; \S\ref{sec:rq3} tests both against real-limit runs.

\paragraph{The replay estimator.}\label{sec:replay-method} Where states were not captured live, we re-execute logged
commands in a fresh container of the original image and grade the repository diff $\Delta_c(r)$ at each measured limit.
With $\mathcal R_m$ model $m$'s rollouts and $Y_r$ rollout $r$'s original final grade,
\begin{equation}\label{eq:replay}
\hat p_m(c)=\frac{1}{|\mathcal R_m|}\sum_{r\in\mathcal R_m}Q_r(c),
\end{equation}
\[
Q_r(c)=\begin{cases}
0 & Y_r\text{ missing},\\
Y_r & L_r\le c\text{ or }c=c_0,\\
\mathrm{grade}(\Delta_c(r)) & \text{otherwise}.
\end{cases}
\]
A run with no final grade counts as failed at every limit on the discovery tasks; the fresh-task studies grade its
earlier states instead, and \S\ref{sec:robust} shows the choice changes no conclusion. Replay estimates $p_m(c)$ if re-execution reaches the original state (R1, \emph{prefix
fidelity}), grading the diff equals grading the full container (R2, \emph{diff sufficiency}), and a state gets the same
grade across executions (R3, \emph{verifier stability}). Network, clock or random inputs can break R1, state outside
the diff R2, and unstable tests R3; \S\ref{sec:rq3} tests each.

\section{The CURVE Measurement System}\label{sec:system}
CURVE has three stages, capture, reconstruction and grading, joined by one record: a repository diff tagged with the
task, the harness's model-call counter, and cumulative tokens and cost. Table~\ref{tab:syscost}
gives the measured cost of each stage.

\paragraph{How a snapshot is taken.} After every agent command, a wrapper writes the working tree into a temporary git
index, separate from the repository's own, and stores the resulting diff with the index hashes before and after
capture. The agent's view of the repository is unchanged, and the harness never tells it the limit. On \hB{} capture
took a median of \SYSnapMedian\,s per command (90th percentile \SYSnapPNinety\,s, largest \SYSnapMax\,s, over
\SYSnapActions{} commands), \SYShareClockPooled{} of in-run wall clock pooled over rollouts. Capture is cheap for long
runs (\SYShareMinimax{} for MiniMax and \SYShareDeepseek{} for DeepSeek), larger for medium ones (\SYShareLuna{} for
Luna and \SYShareSonnet{} for Sonnet), and takes a large share of GPT-mini's short runs (median
\SYShareMiniMedian{} of a median \SYShareMiniSpan\,s span). The span we measure excludes container start-up, so these
shares are upper estimates. Where a harness cannot be instrumented, replay
re-executes each logged command in a fresh container of the original image and writes the same record at every
measured limit (\S\ref{sec:replay-method}).

\paragraph{A step is a model call.} A budget must be counted in the unit the harness enforces, and
\texttt{mini-swe-agent}'s step limit counts model calls, one of which can issue several commands. Of \SYCalls{} calls that
issued a command, \SYMultiActionPct{} issued more than one, and the share is \SYMultiMini{} for GPT-mini and \SYMultiLuna{}
for Luna (up to \SYMaxActionsMiniLuna{} commands per call, and \SYMaxActions{} for DeepSeek), against \SYMultiSonnet{}
for Sonnet. Indexing states by command rather than call
therefore distorts the early curve of exactly the models that batch (Appendix~\ref{sec:m53-dev}). CURVE indexes every
score curve by the harness's own call counter, so every \hB{} score in this paper counts model calls; the command count
differs from it in \SYStepMismatch{} of rollouts, almost all from the models that batch.

\paragraph{Content-addressed grading.} A state is graded by applying its diff in a fresh container of the task image
and running the hidden tests. Grades are cached under the hash of task and diff, so a state reached by many rollouts,
steps or stages is graded once. A cache is valid only for one task image, verifier and grading configuration, so each
configuration needs its own namespace. On \hB{} the cache removes \SYDedupLive, \SYDedupReplay{} and \SYDedupCall{} of
grading calls when grading live snapshots, replayed states, and replayed states re-indexed by model call, and
\SYDedupStop{} for the states at which a token or dollar budget stops a run, which are more often unique. The
live stage also reuses the harness's own verdict for \SYZeroCostFinal{} final states.

\begin{table}[t]
\centering\footnotesize\setlength{\tabcolsep}{3pt}
\caption{Measured cost of the measurement system. Capture time is per agent command; its share of run wall clock excludes
container start-up, so it is an upper estimate. Cache savings are the share of grading calls the content-addressed cache
removed. Grading calls per rollout for each schedule are in Figure~\ref{fig:utilcost}(c). --: not measured.}
\label{tab:syscost}
\begin{tabular*}{\columnwidth}{@{\extracolsep{\fill}}>{\raggedright\arraybackslash}p{0.44\columnwidth}rr@{}}\toprule
& {\scriptsize\texttt{terminus-2}} & \shortstack[r]{\scriptsize\texttt{mini-swe-}\\\scriptsize\texttt{agent}}\\\midrule
Capture per command, median (p90) & -- & 0.66\,s (2.1)\\
Capture share of wall clock & -- & 6.8\%\\
Cache saving, live states & 37.0\% & 85.5\%\\
Cache saving, replayed states & 30.0\% & 82.9\%\\
Container-hours: agent / replay+grade / grade live & \MCostAgentH/\MCostReplayH/\MCostLiveH & --\\
Grades changed on regrading (95\% upper bound) & 1/373 (1.5\%) & 0/104 (3.5\%)\\
\bottomrule\end{tabular*}

\end{table}

\paragraph{Cost of a curve.} On \hA{}, the agent runs took \MCostAgentH{} container-hours, full replay
with grading took \MCostReplayH{} (\SYReplayRatio{} times as much), partly because replay waits out the recorded gaps
between steps, and grading checkpoints recorded live took \MCostLiveH{} (\MCostLiveRatio{} of the agent runs). On \hB{}, all \SYDenseAllCaps{} live
limits (steps 1 to 10, 20, 30, 50, 100, 150 and 200 and the final state; grading cost counts states as captured, one per command) together need
\SYDenseAllPerRollout{} distinct grading calls per rollout after caching, steps \CapTen, \CapThirty, \CapFifty{} and
the final state need \SYSparsePerRollout, and the final state alone needs \SYFinalPerRollout, because the harness's
verifier already grades it. We therefore recommend live capture as the
default for new evaluations and replay for logs that already exist. Appendix~\ref{sec:cost} weighs grading cost
against what it buys for model selection.

\paragraph{Artifact.}\label{sec:artifact} The anonymized artifact
(\url{https://anonymous.4open.science/r/aaai-curve-765F/}) contains the checkpoint wrapper and snapshot-replay
agents for both harnesses, the grading driver with its content-addressed cache, the pre-registrations, and the analysis
scripts that generate the paper's numbers as macros and assert each stated claim against the saved results. One
command, \texttt{make reproduce}, regenerates 61 analysis outputs from the shipped data and checks each against the
paper, and declares the 38 it does not rebuild as inputs.

\section{Experimental Setup}\label{sec:setup}\label{sec:m47}\label{sec:m53}
\paragraph{Models and harnesses.} We evaluate Sonnet (\M{claude-sonnet-5}), MiniMax (\M{minimax-m3}), Luna
(\M{gpt-5.6-luna}), DeepSeek (\M{deepseek-v4-flash}) and GPT-mini (\M{gpt-5.4-mini}) at provider-default decoding and reasoning
settings (Appendix~\ref{sec:models}); MiniMax and DeepSeek are served through OpenRouter, the others by their providers.
Two limit-blind harnesses run them: \hA{} (harbor 0.7.0) and \hB{}
2.4.6, the harness of the leaderboard's bash-only entries. On both, a step is one model call.

\paragraph{Terms.}\label{sec:terms} A \emph{rollout} is one run of one model on one task; a \emph{step} is one model
call, which may issue several commands; a \emph{limit} $c$ is the most steps a run may take, and a \emph{budget} is a
limit in tokens or dollars. A run \emph{submits} when the agent declares it is done; the harness is \emph{limit-blind}
(it never tells the agent its limit). A \emph{collection} is the set of runs gathered in
one period, and weeks count from the start of the discovery study (week 1). \emph{Upstream code} is any copy of a task
repository's public history, which may contain the fix. \emph{Completion-only} counts a run only if it submitted within the limit
and passed (see \S\ref{sec:robust}); \emph{stopped-state} grades the repository at the moment the limit stops it; a model's \emph{shortfall} is
the second minus the first. A \emph{long run} is one run at a large limit $c_0$, read at every smaller limit.
\emph{Discovery} tasks (\nTasks) formed the hypotheses and \emph{fresh} tasks (\MFortySevenFresh) tested them; \MFortySevenAnchors{} discovery \emph{anchor} tasks were re-run in the \hA{} long runs. A
\emph{pair--limit comparison} is two models at one limit, and $I$ is GPT-mini minus MiniMax under completion-only,
minus the same under the stopped state. Differences are in \emph{points} (pass-rate percentage points).

\paragraph{Studies.} Three main studies carry the findings (Table~\ref{tab:studies}): long runs on each harness, read at
every smaller limit, and a real-limit test. Two supporting studies generated the hypotheses and tested replay against real
limits. All use SWE-bench Verified. The \emph{fresh} tasks are
\MFortySevenFresh{} tasks sampled with seed \MFortySevenSeed{} from \MFortySevenPool{} tasks the discovery study never used,
whose reference fixes pass the task's tests in \GoldRepeats{} separate online checks.
Appendix Table~\ref{tab:runs} lists every run and its
collection week.

\begin{table}[t]
\centering\footnotesize\setlength{\tabcolsep}{2pt}
\caption{Studies at a glance. Pre-reg.: tests and decision rules fixed before the data existed. Limits are in steps
(one model call each); terms are defined in \S\ref{sec:terms}.}
\label{tab:studies}
\begin{tabular}{@{}>{\raggedright\arraybackslash}p{0.17\columnwidth}>{\raggedright\arraybackslash}p{0.24\columnwidth}>{\raggedright\arraybackslash}p{0.43\columnwidth}>{\raggedright\arraybackslash}p{0.12\columnwidth}@{}}\toprule
Study & Tasks, harness & Design & Role\\\midrule
\multicolumn{4}{@{}l}{\emph{Main studies (the findings)}}\\
Long runs & \MFortySevenFresh{} fresh + \MFortySevenAnchors{} anchor,\newline{\scriptsize\hA} & 5 models, \MFortySevenReps{} repeats, limit \CapLong{}; live snapshots & pre-reg.\\
Long runs & \MFortySevenFresh{} fresh,\newline{\scriptsize\hB} & 5 models, \SHRepsPair{} repeats (GPT-mini, MiniMax) or \SHRepsOne, limit \SHCapRun; live snapshots & pre-reg.\\
Real-limit test & \MFortySevenFresh{} fresh, both & GPT-mini, MiniMax, 2 repeats, real limit 30; code hosts blocked & pre-reg.\\\midrule
\multicolumn{4}{@{}l}{\emph{Supporting studies}}\\
Discovery & \nTasks{},\newline{\scriptsize\hA} & 5 models, \nRepeats{} repeats, limit \CapLong{}; replay & hypo\-theses\\
Emulation check & \nTasks{},\newline{\scriptsize\hA} & 5 models at real limit \CapThirty, \nCapTenModels{} at \CapTen; \nFollowRepeats{} repeats; vs.\ replay & replay check\\\bottomrule
\end{tabular}
\end{table}

\paragraph{Pre-registered tests.}\label{sec:h1-method} Models $a,b$ \emph{reverse} if the task-clustered interval for
$\hat p_a(c)-\hat p_b(c)$ excludes zero with one sign at a short limit and the opposite sign at \CapLong{}; the long runs on each
harness register this for GPT-mini and MiniMax, with intervals corrected for all \nPairs{} pairs at limits \CapTen, \CapTwenty, \CapThirty{} and \CapLong{}
($\alpha=\FamilyAlpha$). Replay is valid at a limit if every model's \EquivCILevel{} interval for replay minus live lies
inside $\pm\EquivMarginPts$ points. The real-limit test registers that $I$, the GPT-mini-minus-MiniMax difference under completion-only
scoring minus the same difference under the stopped state, is nonzero, Holm-adjusted over the two harnesses (a standard correction for testing twice). Live snapshots were graded at steps 10, 20, 30, 50 and 100 and the final state on
\hA{}, and at all \SYDenseAllCaps{} limits listed in \S\ref{sec:system} on \hB; each figure states the limits it plots. Intervals resample tasks with their repeats (\HOneBoot{} replicates,
fixed seeds). Appendix~\ref{sec:m47-verdicts} lists the registered predictions of the long runs with their verdicts and the
real-limit test's registration.

\section{Results}\label{sec:results}
We report three findings: completion-only scoring picks a different winner than the code the runs left
(\S\ref{sec:rq-missing}); the step limit itself changes which model is better (\S\ref{sec:rq2}); and replay reproduces live
snapshots, while long runs match real limits only in part (\S\ref{sec:rq3}). Section~\ref{sec:robust} gathers the robustness
checks, and Table~\ref{tab:status} gives the status of every result. Scores average the repeated runs of each task, and
every interval resamples tasks together with their repeats. All differences are in points (out of 100).

\subsection{Finding 1: completion-only scoring picks a different winner}\label{sec:rq-missing}
\begin{figure}[t]
\centering
\definecolor{mSonnet}{HTML}{D55E00}\definecolor{mMinimax}{HTML}{009E73}\definecolor{mLuna}{HTML}{0072B2}
\definecolor{mDeepseek}{HTML}{CC79A7}\definecolor{mMini}{HTML}{E69F00}
\definecolor{pPur}{HTML}{5E3C99}\definecolor{pBrn}{HTML}{A6611A}\definecolor{pMag}{HTML}{9E1F63}\definecolor{pLo}{HTML}{F2F0F7}\definecolor{pHi}{HTML}{3F007D}\definecolor{pLav}{HTML}{CBC3E3}\definecolor{pNs}{HTML}{9A8FB8}\definecolor{pTx}{HTML}{222222}
\providecommand{\mkM}[2]{\tikz[baseline=-0.6ex]\draw[#1,fill=#1] plot[mark=#2,mark size=1.4pt] coordinates{(0,0)};}
\begin{tikzpicture}
\begin{axis}[name=lA,at={(0,0)},anchor=north west,scale only axis,width=3.45cm,height=2.3cm,xmode=log,log basis x=10,ymin=0,ymax=118,ytick={0,25,50,75,100},tick label style={font=\scriptsize},xlabel={step limit},xlabel style={font=\scriptsize,yshift=3pt},ylabel style={font=\scriptsize,yshift=-4pt},axis line style={gray!60},ymajorgrids,grid style={very thin,gray!20},title style={yshift=-4pt,font=\scriptsize\bfseries},clip=false,minor tick num=0,xmin=8,xmax=125,xtick={10,20,30,50,100},xticklabels={10,20,30,50,100},ylabel={score (\%)},title={(a) \texttt{terminus-2}}]
\addplot[mMini,solid,line width=.8pt,mark=*,mark size=1.1pt,mark options={solid}] coordinates {(10,44.33) (20,49.67) (30,50.00) (50,51.00) (100,51.67)};
\addplot[mMini,dashed,line width=.8pt,mark=o,mark size=1.1pt,mark options={solid}] coordinates {(10,28.00) (20,45.67) (30,48.00) (50,49.67) (100,50.67)};
\node[font=\scriptsize,text=mMini,anchor=south west,inner sep=1pt] at (axis cs:10.5,56) {GPT-mini};
\addplot[mMinimax,solid,line width=.8pt,mark=*,mark size=1.1pt,mark options={solid}] coordinates {(10,22.67) (20,47.00) (30,58.33) (50,67.33) (100,75.00)};
\addplot[mMinimax,dashed,line width=.8pt,mark=o,mark size=1.1pt,mark options={solid}] coordinates {(10,2.00) (20,7.67) (30,17.67) (50,40.33) (100,66.00)};
\node[font=\scriptsize,text=mMinimax,anchor=south east,inner sep=1pt] at (axis cs:100,78) {MiniMax};
\end{axis}
\begin{axis}[name=lB,at={(lA.east)},anchor=west,xshift=0.15cm,scale only axis,width=3.45cm,height=2.3cm,xmode=log,log basis x=10,ymin=0,ymax=118,ytick={0,25,50,75,100},tick label style={font=\scriptsize},xlabel={step limit},xlabel style={font=\scriptsize,yshift=3pt},ylabel style={font=\scriptsize,yshift=-4pt},axis line style={gray!60},ymajorgrids,grid style={very thin,gray!20},title style={yshift=-4pt,font=\scriptsize\bfseries},clip=false,minor tick num=0,xmin=4,xmax=250,xtick={5,10,30,100,200},xticklabels={5,10,30,100,200},yticklabels={},title={(b) \texttt{mini-swe-agent}}]
\addplot[mMini,solid,line width=.8pt,mark=*,mark size=1.1pt,mark options={solid}] coordinates {(5,31.00) (10,39.67) (20,39.67) (30,39.67) (50,39.67) (100,39.67) (150,39.67) (200,39.67)};
\addplot[mMini,dashed,line width=.8pt,mark=o,mark size=1.1pt,mark options={solid}] coordinates {(5,2.33) (10,34.00) (20,39.00) (30,39.00) (50,39.00) (100,39.00) (150,39.00) (200,39.00)};
\node[font=\scriptsize,text=mMini,anchor=south west,inner sep=1pt] at (axis cs:5.8,46) {GPT-mini};
\addplot[mMinimax,solid,line width=.8pt,mark=*,mark size=1.1pt,mark options={solid}] coordinates {(5,0.67) (10,3.00) (20,18.67) (30,37.67) (50,59.33) (100,75.67) (150,79.67) (200,81.00)};
\addplot[mMinimax,dashed,line width=.8pt,mark=o,mark size=1.1pt,mark options={solid}] coordinates {(5,0.00) (10,0.00) (20,0.00) (30,1.33) (50,12.67) (100,46.00) (150,61.00) (200,69.67)};
\node[font=\scriptsize,text=mMinimax,anchor=south east,inner sep=1pt] at (axis cs:200,84) {MiniMax};
\end{axis}
\node[font=\scriptsize,anchor=south west,inner sep=0pt] at ([yshift=0.42cm,xshift=1.6cm]lA.north west) {\tikz[baseline=-0.5ex]\draw[black,line width=.8pt] (0,0)--(0.4,0); stopped state\quad \tikz[baseline=-0.5ex]\draw[black,dashed,line width=.8pt] (0,0)--(0.4,0); completion-only};

\begin{axis}[name=cC,at={(lA.south west)},xshift=-0.55cm,yshift=-1.15cm,anchor=north west,scale only axis,width=2.9cm,height=1.5cm,ybar,bar width=4.5pt,
  symbolic x coords={10,20,30,50,100},xtick=data,ymin=0,ymax=21,ytick=\empty,title style={yshift=-4pt,font=\scriptsize\bfseries},tick label style={font=\scriptsize},label style={font=\scriptsize},axis line style={gray!60},
  xlabel={step limit},xlabel style={font=\scriptsize,yshift=3pt},
  nodes near coords,every node near coord/.append style={font=\scriptsize,inner sep=1pt,/pgf/number format/.cd,fixed,precision=0},
  title={(c) pairs that move (of 10)}]
\addplot[fill=pPur,draw=none] coordinates {(10,8) (20,8) (30,8) (50,7) (100,4)};
\addplot[fill=pBrn,draw=none] coordinates {(10,7) (20,8) (30,6) (50,7) (100,6)};
\end{axis}
\begin{axis}[name=cD,at={(cC.north east)},anchor=north west,xshift=1.45cm,scale only axis,width=2.9cm,height=1.5cm,xmin=0,xmax=62,ymin=-0.55,ymax=4.55,
  xtick={0,20,40,60},ytick={4,3,2,1,0},yticklabels={{Sonnet\,\mkM{mSonnet}{*}},{MiniMax\,\mkM{mMinimax}{square*}},{Luna\,\mkM{mLuna}{triangle*}},{DeepSeek\,\mkM{mDeepseek}{diamond*}},{GPT-mini\,\mkM{mMini}{pentagon*}}},ytick style={draw=none},xlabel={shortfall (points)},xlabel style={font=\scriptsize,yshift=3pt},
  xmajorgrids,grid style={very thin,gray!20},title style={yshift=-4pt,font=\scriptsize\bfseries},tick label style={font=\scriptsize},label style={font=\scriptsize},axis line style={gray!60},title={(d) all five models, step 10}]
\addplot[only marks,mSonnet,mark=*,mark size=1.3pt,error bars/.cd,x dir=both,x explicit,error bar style={mSonnet,line width=.6pt}] coordinates {(51.67,4.20) += (7.33,0) -= (7.00,0)};
\addplot[only marks,mSonnet,mark=square*,mark options={fill=white,draw=mSonnet,solid},mark size=1.3pt,error bars/.cd,x dir=both,x explicit,error bar style={mSonnet,line width=.6pt}] coordinates {(37.33,3.80) += (8.00,0) -= (8.00,0)};
\addplot[only marks,mMinimax,mark=*,mark size=1.3pt,error bars/.cd,x dir=both,x explicit,error bar style={mMinimax,line width=.6pt}] coordinates {(20.67,3.20) += (5.67,0) -= (5.33,0)};
\addplot[only marks,mMinimax,mark=square*,mark options={fill=white,draw=mMinimax,solid},mark size=1.3pt,error bars/.cd,x dir=both,x explicit,error bar style={mMinimax,line width=.6pt}] coordinates {(3.00,2.80) += (2.33,0) -= (2.00,0)};
\addplot[only marks,mLuna,mark=*,mark size=1.3pt,error bars/.cd,x dir=both,x explicit,error bar style={mLuna,line width=.6pt}] coordinates {(38.33,2.20) += (6.33,0) -= (6.00,0)};
\addplot[only marks,mLuna,mark=square*,mark options={fill=white,draw=mLuna,solid},mark size=1.3pt,error bars/.cd,x dir=both,x explicit,error bar style={mLuna,line width=.6pt}] coordinates {(37.84,1.80) += (7.80,0) -= (7.64,0)};
\addplot[only marks,mDeepseek,mark=*,mark size=1.3pt,error bars/.cd,x dir=both,x explicit,error bar style={mDeepseek,line width=.6pt}] coordinates {(31.00,1.20) += (6.67,0) -= (6.33,0)};
\addplot[only marks,mDeepseek,mark=square*,mark options={fill=white,draw=mDeepseek,solid},mark size=1.3pt,error bars/.cd,x dir=both,x explicit,error bar style={mDeepseek,line width=.6pt}] coordinates {(9.33,0.80) += (4.67,0) -= (4.67,0)};
\addplot[only marks,mMini,mark=*,mark size=1.3pt,error bars/.cd,x dir=both,x explicit,error bar style={mMini,line width=.6pt}] coordinates {(16.33,0.20) += (5.00,0) -= (4.33,0)};
\addplot[only marks,mMini,mark=square*,mark options={fill=white,draw=mMini,solid},mark size=1.3pt,error bars/.cd,x dir=both,x explicit,error bar style={mMini,line width=.6pt}] coordinates {(5.67,-0.20) += (3.33,0) -= (2.67,0)};
\end{axis}
\node[font=\scriptsize,anchor=north west,inner sep=0pt,align=left] at ([xshift=2pt,yshift=-2pt]cC.north west) {\tikz[baseline=-0.5ex]{\fill[pPur] (0,-.065) rectangle (.12,.065);}\,\mkM{black}{*}\,\texttt{terminus-2}\\[1pt]\tikz[baseline=-0.5ex]{\fill[pBrn] (0,-.065) rectangle (.12,.065);}\,\tikz[baseline=-0.6ex]\draw[black,fill=white] plot[mark=square*,mark size=1.4pt,mark options={fill=white}] coordinates{(0,0)};\,\texttt{mini-swe-agent}};
\end{tikzpicture}
\caption{What the completion-only reading misses. (a, b) Measured score against step limit for GPT-mini and MiniMax in the long runs on the
150 fresh tasks, read two ways from the same runs: stopped state (solid) and completion-only (dashed); on \hB{} limits
count model calls. The vertical distance between a model's two lines is its shortfall; completion-only (dashed) places the
crossing of the two models later than the stopped state (solid) does. (c) Pairs, of 10 per limit, whose difference between the two models
moves detectably between the readings (paired task bootstrap of the change, Holm over 50 pair--limit comparisons;
\IntHOneHolm{} of \IntN{} on \hA{}, \IntHTwoHolm{} on \hB{}). (d) Shortfall of all five models at step \CapTen{}
on each harness, with 95\% task-clustered intervals; every limit is in Appendix Figure~\ref{fig:completionheat}.}
\label{fig:completion}
\end{figure}
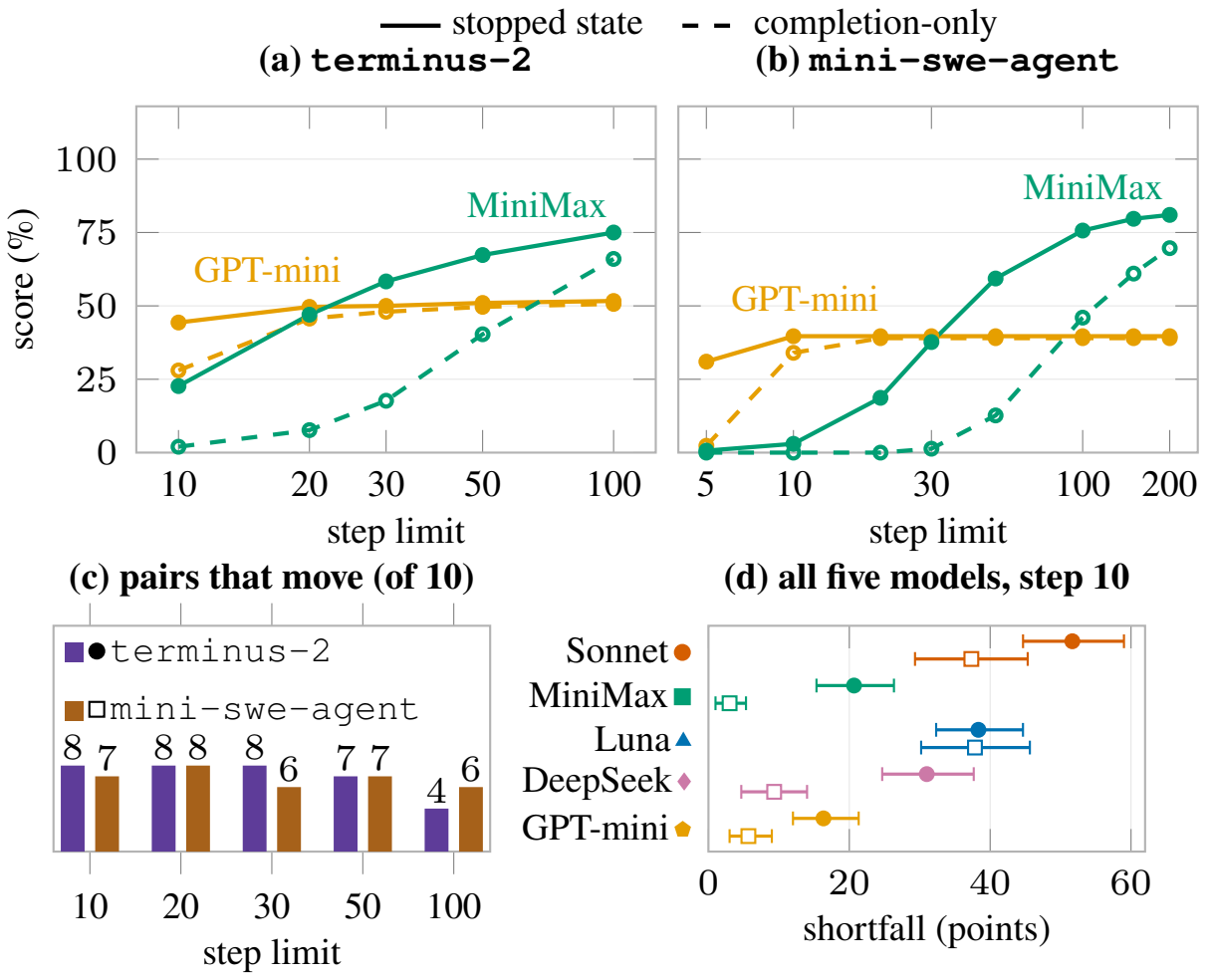
Scoring a run only if it submitted within the limit gives a different answer from grading the code it
left: at a real limit it names a different winner, and read off long runs it understates every model.

\paragraph{At a real limit.} The real-limit test stops GPT-mini and MiniMax with a real 30-step limit on the fresh tasks,
with upstream code hosts blocked by host name (Figure~\ref{fig:teaser}, panel 2; intervals in Appendix Figure~\ref{fig:m55}). Because the harness never shows the limit, the
completion-only score of these runs is the value a leaderboard chart would report at 30 steps from long runs
(Proposition~\ref{prop:emu}). Under completion-only scoring, GPT-mini minus MiniMax is
\MFiveDCompCIOne{} points on \hA{} and \MFiveDCompCITwo{} on \hB{}, because MiniMax seldom submits within 30
steps (\MFiveCompMmxTwo{} of runs on \hB{}). Grading the repositories the same runs left reverses the order:
\MFiveDStopCIOne{} and \MFiveDStopCITwo{} points (95\% intervals). The pre-registered difference between the two
readings, $I$, is \MFiveIThirtyOne{} points on \hA{} and \MFiveIThirtyTwo{} on \hB{}, confirmed on both, and it holds when
every task with upstream access is excluded (\S\ref{sec:robust}). The registered test is that the readings differ;
that they name opposite winners is read from the two differences, each of whose intervals excludes zero.

\paragraph{Reading limits off long runs.} On the long runs of both harnesses, the completion-only reading of a
10-step limit scores every model \MDecBiasMinPts{}--\MDecBiasMaxPts{} points below its stopped-state score (its \emph{shortfall}) on \hA{} and
\HTwoGapMinPts{}--\HTwoGapMaxPts{} on \hB{}, smallest for MiniMax on \hB{} (\HTwoGapMinimaxPts;
Figure~\ref{fig:completion}d). This shortfall differs between models, so it changes comparisons: a paired test of whether the difference between two
models moves between the readings finds a detectable move for \IntHOneHolm{} of \IntN{} pair--limit comparisons
(\nPairs{} pairs, five limits) on \hA{} and \IntHTwoHolm{} on \hB{} (Figure~\ref{fig:completion}c). In all, of the \IntN{} pair--limit
comparisons on \hA{} the difference moves detectably in \IntHOneHolm, the pairwise decision (which model leads and whether
its interval excludes zero) changes in \MDecDiffer, and the leader itself flips in \MDecFlips. How runs end is itself model-specific (Appendix~\ref{sec:rq1}).

\subsection{Finding 2: the step limit changes which model is better}\label{sec:rq2}
\begin{figure}[t]
\centering
\input{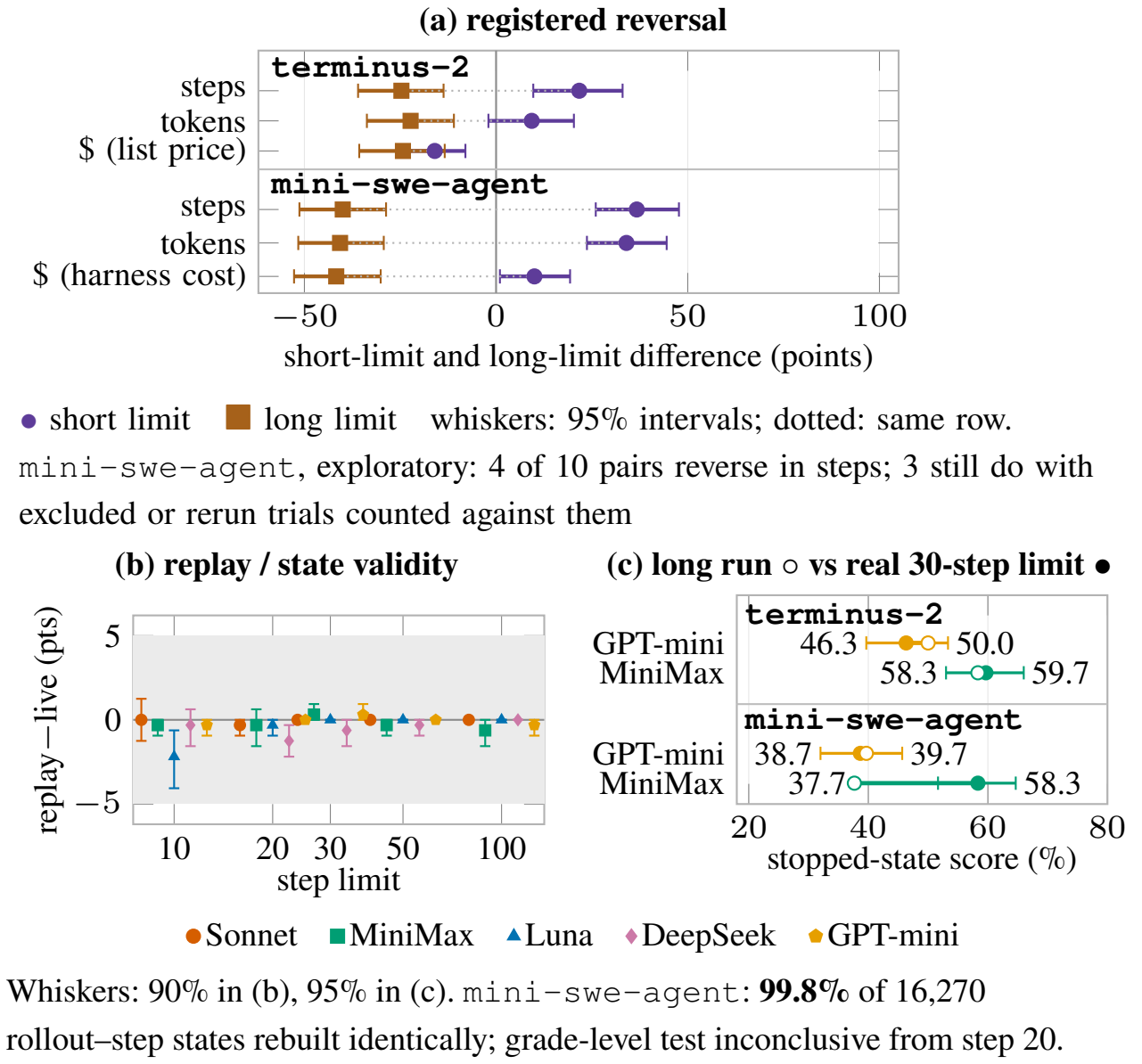}
\caption{Evidence by harness. (a) The pre-registered reversal: GPT-mini minus
MiniMax at the short (purple circle) and long (brown square) limit, with full-family intervals, in steps, tokens and
dollars (\hA{} tokens at exact stop states). (b) Replay minus live mean grade per model and limit on the \hA{} fresh tasks, with
90\% intervals against the registered $\pm\EquivMarginPts$-point band (gray), and the \hB{} identical-state rate. (c) Stopped-state score at 30 steps on the fresh tasks, read off
the long runs (open) and measured in the real-limit test (filled, 95\% interval); the two differ in week and, for
MiniMax, in serving. Adverse: every excluded or rerun trial set against the claim. \hA{} and \hB{} dollar
tests differ in pricing basis and stopping rule; Table~\ref{tab:status} lists every verdict.}
\label{fig:evidence}
\end{figure}
\begin{table}[t]
\centering\scriptsize\setlength{\tabcolsep}{2pt}
\caption{Reversing pairs on \hB{} under the registered \hA{} rule (exploratory). Early leader minus other, in points;
intervals at $\alpha=\LCFamilyAlpha$. ``Adverse'': holds with each pair's excluded and rerun trials set against it.}
\label{tab:m53grid}
\resizebox{\columnwidth}{!}{\begin{tabular}{@{}lccc@{}}\toprule
early leader vs.\ other & step \CapTen{} & step \CapLong{} & adverse\\\midrule
Luna vs.\ Sonnet & +25.0\ [+12.2, +39.2] & \ensuremath{-}18.2\ [\ensuremath{-}31.1, \ensuremath{-}6.1] & holds\\
GPT-mini vs.\ MiniMax & +36.7\ [+26.0, +47.7] & \ensuremath{-}40.0\ [\ensuremath{-}51.3, \ensuremath{-}28.7] & holds\\
Luna vs.\ DeepSeek & +52.7\ [+39.9, +66.2] & \ensuremath{-}12.8\ [\ensuremath{-}25.5, \ensuremath{-}1.4] & not robust\\
GPT-mini vs.\ DeepSeek & +30.3\ [+19.1, +41.0] & \ensuremath{-}43.0\ [\ensuremath{-}55.6, \ensuremath{-}30.7] & holds\\
\bottomrule\end{tabular}

}
\end{table}
Read from the same long runs at step \CapTen{} and at step \CapLong, GPT-mini leads MiniMax at the short limit and trails
at the long one, on both harnesses. The reversal was found on the discovery
tasks, registered, and confirmed on fresh tasks (Figure~\ref{fig:evidence}a).

\paragraph{Confirmation.} On \hA{}, GPT-mini minus MiniMax is \LCPOneTenPts{} points at step \CapTen{} and \LCPOneLongPts{} at
\CapLong{}; on \hB{} it is \SHOneTenPts{} and \SHOneLongPts{}, with intervals corrected for all \nPairs{} pairs at limits \CapTen, \CapTwenty, \CapThirty{} and \CapLong{}
 ($\alpha=\LCFamilyAlpha$). The registered reversal is confirmed on both harnesses; on \hB{} MiniMax
still leads at the run limit of \SHCapRun{} steps (\SHOneRunPts). Where between the two limits the order flips on \hB{} differs between collections (\S\ref{sec:rq3}).

\paragraph{Origin.} On the \nTasks{} discovery tasks, replayed curves cross (Appendix Figure~\ref{fig:curves}): Luna's
score changes little after \CapForty{} steps, while MiniMax and DeepSeek more than triple their \CapTen-step scores.
GPT-mini--MiniMax was one of \HOneReversals{} pairs that reversed there, and the one we registered for confirmation
(Appendix~\ref{sec:m47-verdicts}). Applied to all ten pairs on \hB{}, the same rule finds \SHGridN{} short-limit
reversals (exploratory; Table~\ref{tab:m53grid}), each between a model that submits early (GPT-mini or Luna) and
one that keeps working.

\paragraph{Other budget units.} In tokens and dollars the registered reversal is confirmed on \hB{}. On
\hA{} it is inconclusive in tokens and refuted in dollars under the registered rule, and confirmed only at billed prices
when the call that crosses the budget may finish (Appendix~\ref{sec:checks}); a budget must name its unit, pricing
basis and stopping rule.

\subsection{Finding 3: replay reproduces live snapshots; long runs match real limits in part}\label{sec:rq3}
Reading a smaller limit off a long run rests on two claims, tested separately (Appendix~\ref{sec:checks}). (a) Replaying a
run's logs reproduces the live snapshots of the same run: this holds wherever it could be tested (on \hB{} the grade-level test is
inconclusive from step 20, where few runs are still going). (b) A long run read at a smaller
limit matches a run actually stopped there: at 30 steps the two came within \LongRealAgreeMaxPts{} points on \hA{} and for GPT-mini on \hB{} (equivalence not
tested), but missed by \LongRealMmxTwoPts{} for MiniMax on \hB{} across collections, and at 10 steps it was not confirmed for GPT-mini (the registered consistency rule was not met). The real-limit test of Finding~1 uses
real runs, so it rests on neither.

\paragraph{Replay versus live snapshots (\hA{}).} Replaying each long run's logs gives the same mean grade as its live
snapshot, within $\pm\EquivMarginPts$ points for every model at every limit in $\{\LCValidCaps\}$ (widest bound \LCPopWidestPts), so
replay is \LCPThreeVerdict{} under the registered rule. Both give the same pairwise verdict in all 50 comparisons at
limits \CapTen{}--\CapHundred.

\paragraph{State identity (\hB{}).} Replayed and live repository states after the same number of model calls are identical
in \SHStateAgree{} of \SHStateN{} rollout--step pairs (\SHStatePct).

\paragraph{Grading.} Grading the diff matches grading the full container in \LCCloneAgree{} of \LCCloneN{} \hA{} cases.
Regrading changed \MDFlips{} of \MDN{} checkpoint diffs on \hA{} and \SHRegradeFlips{} of \SHRegradeN{} final states on \hB{}
(95\% upper bounds \MDCIHi{} and \SHRegradeHi; the registered \hB{} target was \SHRegradeTarget).

\paragraph{Real limits, discovery tasks.} The emulation check compares replay with independent runs stopped by a real limit on
the discovery tasks. At \CapThirty{} steps all \ValCover{} replay-minus-real intervals contain zero (no detectable difference, largest \ReplayGapMaxPts{} points; equivalence is not shown), and on these real runs the two readings again disagree: completion-only puts GPT-mini ahead of
MiniMax by \RealThirtyCompPts{} points, while grading the stopped state removes that lead (\RealThirtyStoppedPts{}, counting every scheduled run;
Appendix~\ref{sec:checks} gives the same difference over started runs only). At \CapTen{}
steps a change in serving between collection weeks complicates the check; replaying same-week runs brings MiniMax, and
DeepSeek after excluding the \nNetworkTasks{} tasks whose tests call an external web service, within our
pre-registered rule for calling replay and real runs consistent; for GPT-mini the rule is not met.

\paragraph{Real limits, fresh tasks.} The long runs (\PeriodMFiftyThree{} on \hB{}) and the real-limit test (\PeriodMFiftyFive)
differ in week and in how MiniMax was served: only the real-limit test pinned it to its own company's servers. At 30 steps their stopped-state
scores agree within \LongRealAgreeMaxPts{} points in three cells, but MiniMax on \hB{} scores \LongRealMmxTwoPts{} points
higher in the real-limit test (Figure~\ref{fig:evidence}c). Neither the limit-seen runs (\RealThirtyMmxTwoNoSeen{} without them) nor the \MFiveLeakMmxTwo{} \hB{} runs
that reached the fix (\S\ref{sec:robust}) account for this, and our data cannot tell whether the provider or the week caused it. The real-limit finding is
unaffected, because it compares two readings of the same runs; but where the \hB{} order flips differs between the
two collections: between \SHCrossLo{} and \SHCrossHi{} calls in the long runs, by 30 in the real-limit test.

\subsection{Robustness checks}\label{sec:robust}
\paragraph{Upstream access.} The winner flip holds without outside code. The task repositories are public, so the
real-limit test blocked code hosts and the package index by host name. MiniMax still reached fix-bearing code in
\MFiveLeakMmx{} of its \MFiveLeakRuns{} runs (\MFiveLeakMmxOne{} on \hA, \MFiveLeakMmxTwo{} on \hB), through pinned
GitHub addresses, unblocked package archives or newer package copies in the image; GPT-mini did in none. We then drop
every task in which MiniMax read any outside copy of the task's code, fix or not (\MFiveDroppedTasks{} of
\MFiveAllTasks{}; a rule set after seeing the runs, so post hoc). On the \CleanN{} tasks left, completion-only still puts
GPT-mini ahead, by \CleanDCompOne{} points on \hA{} and \CleanDCompTwo{} on \hB, and the stopped state still puts MiniMax
ahead (GPT-mini minus MiniMax \CleanDStopOne{} and \CleanDStopTwo{}; on \hA{} the upper bound is close to zero);
$I$ is \CleanIOne{} and \CleanITwo{} points. These are the tasks MiniMax did not look up, so they may differ from the
rest; GPT-mini, which never reached outside code, is unaffected. The block matters: in an open-network run of the same
week, MiniMax served by its own provider looked up the upstream fix in nearly every task (Appendix~\ref{sec:m54}). In
the long runs, commands that could fetch upstream code appear in \NetFlagOne{} of \NetRollOne{} \hA{} and \NetFlagTwo{}
of \NetRollTwo{} \hB{} rollouts (\NetSonnetOne{} and \NetSonnetTwo{} of them Sonnet's); without them the
step-\CapTen{} shortfall is \NetExclHOneRange{} and \NetExclHTwoRange{} points and the reversal is still
\NetExclVerdict. The artifact lists the patterns and flagged runs.

\paragraph{Which runs count as completed.} The choice changes no conclusion. Completion-only counts runs that
submitted; also counting runs that ended on their own for another reason (a format error or a dead session) and passed
adds \EndedExtraOne{} runs on \hA{} and \EndedExtraTwo{} on \hB. GPT-mini then leads under completion-only by
\EndedDCompOne{} and \EndedDCompTwo{} points, and $I$ is \EndedIOne{} and \EndedITwo{} points. In the long runs on \hB,
counting only submitted runs leaves every step-\CapTen{} score unchanged.

\paragraph{Limit visibility.} Runs that saw their limit do not drive the result. The harness never tells the agent its
limit, but in \MFiveLimitSeen{} \hB{} runs of the real-limit test MiniMax opened its own run log, which records it;
without those runs $I=\MFiveLimitSeenI$ points on \hB{}.

\paragraph{Uncertain cells and missing grades.} Neither changes the reversal. On \hA{} it survives dropping the
\LCFlagged{} checkpoints whose index hash changed during capture, and an adverse assignment of all \MWorstCells{}
uncertain cells (a missing or flagged grade, or a replay--live disagreement) still gives \MWorstLowPts{} points at
\CapTen{} and \MWorstHighPts{} at \CapLong{}; on \hB{} an adverse assignment of rerun trials still confirms it
(Appendix~\ref{sec:m53-dev}). Runs with a missing final grade give the same conclusions whether scored as failures
(Equation~\ref{eq:replay}), scored by their earlier graded states, or dropped.

\begin{table}[t]
\centering\footnotesize\setlength{\tabcolsep}{2pt}
\caption{Status of each result. Pre-reg.: the test and its decision rule were fixed before the data existed; explor.:
exploratory; post hoc: a check whose rule was set after seeing the data. Two descriptive grids are in Appendix~\ref{sec:grids}.}
\label{tab:status}
\begin{tabular}{@{}>{\raggedright\arraybackslash}p{0.38\columnwidth}l>{\raggedright\arraybackslash}p{0.20\columnwidth}>{\raggedright\arraybackslash}p{0.20\columnwidth}@{}}\toprule
Result & Status & \multicolumn{1}{l}{\scriptsize\texttt{terminus-2}} & \multicolumn{1}{l}{\scriptsize\texttt{mini-swe-}}\\[-2pt]& & & \multicolumn{1}{l}{\scriptsize\texttt{agent}}\\\midrule
Completion-only shortfall, step \CapTen{} & explor. & \MDecBiasMinPts--\MDecBiasMaxPts{} pts & \HTwoGapMinPts--\HTwoGapMaxPts{} pts\\
Pair differences that move (of \IntN) & explor. & \IntHOneHolm & \IntHTwoHolm\\
Readings differ, real limit 30 & pre-reg. & confirmed & confirmed\\
Winner flips, tasks without outside code & post hoc & holds & holds\\
GPT-mini--MiniMax reversal, steps & pre-reg. & confirmed & confirmed\\
Reversing pairs (of 10) & explor. & -- & \SHGridN\\
Same reversal in tokens / dollars & pre-reg. & \MExTotVerdict{} / \MCUsdVerdict{} & confirmed / confirmed\\
Replay = live mean grade & pre-reg. & valid at every limit & --\\
Replay = live repository state & pre-reg. & -- & \SHStatePct{} identical\\
Selection gain, step \CapTen{} & explor. & +\UCTenGainRound{} pts & +\HTwoSelTenRound{} pts\\
Verifier stability & pre-reg. & holds (\MDFlips{} of \MDN) & holds by point estimate (\SHRegradeFlips{} of \SHRegradeN; bound \SHRegradeHi)\\
Readings differ, real limit 30, discovery tasks & explor. & GPT-mini's lead removed & --\\
Long run = real 10-step limit, GPT-mini & pre-reg. & not confirmed & --\\\bottomrule
\end{tabular}
\end{table}

\section{Discussion}\label{sec:discussion}
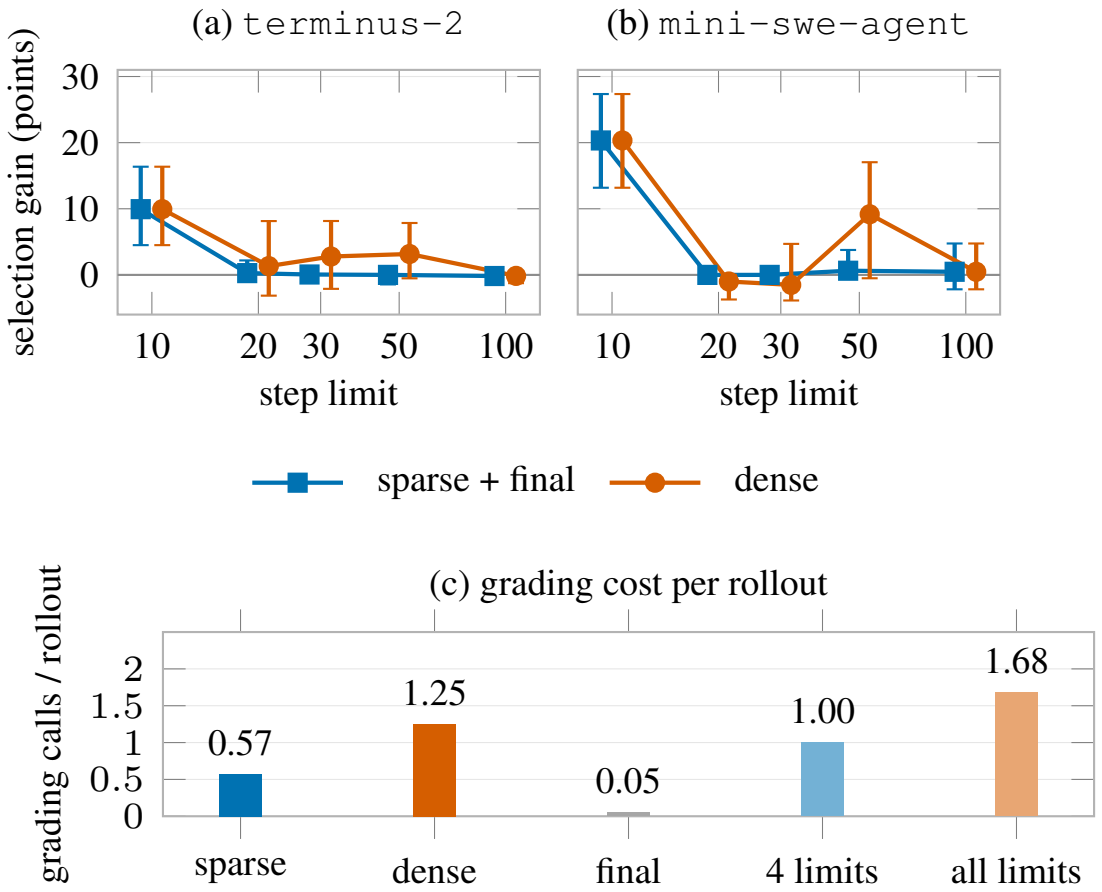
\begin{figure}[t]
\centering
\definecolor{cPos}{HTML}{0072B2}\definecolor{cNeg}{HTML}{D55E00}
\begin{tikzpicture}
\begin{axis}[name=uA,width=0.52\columnwidth,height=3.2cm,xmode=log,xmin=8,xmax=125,xtick={10,20,30,50,100},xticklabels={10,20,30,50,100},ymin=-0.06,ymax=0.31,ytick={0,0.1,0.2,0.3},yticklabels={0,10,20,30},yticklabel style={/pgf/number format/fixed},tick label style={font=\scriptsize},xlabel={step limit},xlabel style={font=\scriptsize,yshift=3pt},ylabel style={font=\scriptsize,yshift=-3pt},title style={yshift=-4pt,font=\scriptsize},axis line style={gray!60},ymajorgrids,grid style={very thin,gray!20},ylabel={selection gain (points)},title={(a) \texttt{terminus-2}},
  legend style={font=\scriptsize,at={(1.0,-0.55)},anchor=north,draw=none,legend columns=2,column sep=4pt,inner sep=1pt}]
\draw[black!45] (axis cs:8,0) -- (axis cs:125,0);
\addplot[cPos,mark=square*,mark size=1.5pt,thick,error bars/.cd,y dir=both,y explicit,error bar style={cPos,thick}] coordinates {(9.300,0.0994) += (0,0.0642) -= (0,0.0544) (18.600,0.0027) += (0,0.0192) -= (0,0.0069) (27.900,0.0006) += (0,0.0070) -= (0,0.0024) (46.500,0.0000) += (0,0.0122) -= (0,0.0144) (93.000,-0.0017) += (0,0.0076) -= (0,0.0108)};
\addlegendentry{sparse + final}
\addplot[cNeg,mark=*,mark size=1.5pt,thick,error bars/.cd,y dir=both,y explicit,error bar style={cNeg,thick}] coordinates {(10.700,0.0994) += (0,0.0642) -= (0,0.0544) (21.400,0.0133) += (0,0.0681) -= (0,0.0447) (32.100,0.0278) += (0,0.0537) -= (0,0.0489) (53.500,0.0316) += (0,0.0469) -= (0,0.0368) (107.000,-0.0015) += (0,0.0074) -= (0,0.0110)};
\addlegendentry{dense}
\end{axis}
\begin{axis}[name=uB,at={(uA.east)},anchor=west,xshift=0.25cm,width=0.52\columnwidth,height=3.2cm,xmode=log,xmin=8,xmax=125,xtick={10,20,30,50,100},xticklabels={10,20,30,50,100},ymin=-0.06,ymax=0.31,ytick={0,0.1,0.2,0.3},yticklabels={0,10,20,30},yticklabel style={/pgf/number format/fixed},tick label style={font=\scriptsize},xlabel={step limit},xlabel style={font=\scriptsize,yshift=3pt},ylabel style={font=\scriptsize,yshift=-3pt},title style={yshift=-4pt,font=\scriptsize},axis line style={gray!60},ymajorgrids,grid style={very thin,gray!20},yticklabels={},title={(b) \texttt{mini-swe-agent}}]
\draw[black!45] (axis cs:8,0) -- (axis cs:125,0);
\addplot[cPos,mark=square*,mark size=1.5pt,thick,error bars/.cd,y dir=both,y explicit,error bar style={cPos,thick}] coordinates {(9.300,0.2033) += (0,0.0702) -= (0,0.0715) (18.600,-0.0000) += (0,0.0000) -= (0,0.0000) (27.900,-0.0000) += (0,0.0000) -= (0,0.0000) (46.500,0.0063) += (0,0.0314) -= (0,0.0077) (93.000,0.0047) += (0,0.0428) -= (0,0.0265)};
\addplot[cNeg,mark=*,mark size=1.5pt,thick,error bars/.cd,y dir=both,y explicit,error bar style={cNeg,thick}] coordinates {(10.700,0.2033) += (0,0.0702) -= (0,0.0715) (21.400,-0.0100) += (0,0.0100) -= (0,0.0272) (32.100,-0.0151) += (0,0.0620) -= (0,0.0236) (53.500,0.0917) += (0,0.0787) -= (0,0.0968) (107.000,0.0047) += (0,0.0428) -= (0,0.0265)};
\end{axis}
\coordinate (cpos) at ([yshift=-2.1cm]uA.south west);
\begin{axis}[at={(cpos)},anchor=north west,xshift=0.3cm,width=0.92\columnwidth,height=2.8cm,ybar,bar width=8pt,bar shift=0pt,
  symbolic x coords={H1 sparse,H1 dense,H2 final,H2 4 limits,H2 all limits},xtick={H1 sparse,H1 dense,H2 final,H2 4 limits,H2 all limits},xticklabels={sparse,dense,final,4 limits,all limits},x tick label style={font=\scriptsize,align=center},
  ymin=0,ymax=2.5,ytick={0,0.5,1,1.5,2},tick label style={font=\scriptsize},ylabel={grading calls / rollout},
  ylabel style={font=\scriptsize,yshift=-3pt},title={(c) grading cost per rollout},title style={yshift=-4pt,font=\scriptsize},
  axis line style={gray!60},ymajorgrids,grid style={very thin,gray!20}]
\addplot[fill=cPos,draw=none] coordinates {(H1 sparse,0.571)};
\addplot[fill=cNeg,draw=none] coordinates {(H1 dense,1.254)};
\addplot[fill=black!35,draw=none] coordinates {(H2 final,0.050)};
\addplot[fill=cPos!55,draw=none] coordinates {(H2 4 limits,1.000)};
\addplot[fill=cNeg!55,draw=none] coordinates {(H2 all limits,1.680)};
\node[font=\scriptsize,anchor=south] at (axis cs:H1 sparse,0.571) {0.57};
\node[font=\scriptsize,anchor=south] at (axis cs:H1 dense,1.254) {1.25};
\node[font=\scriptsize,anchor=south] at (axis cs:H2 final,0.050) {0.05};
\node[font=\scriptsize,anchor=south] at (axis cs:H2 4 limits,1.000) {1.00};
\node[font=\scriptsize,anchor=south] at (axis cs:H2 all limits,1.680) {1.68};
\end{axis}
\end{tikzpicture}
\caption{What extra grading buys. (a, b) Held-out selection gain over completion-only at each step limit for the sparse (steps
\CapTen{} and \CapHundred{} plus final grades) and dense (five limits) schedules, with 95\% intervals, on \hA{}
(150 tasks) and \hB{} (\HTwoSelTasks{} tasks, the fresh tasks with a run for every model); both exploratory. The gain sits at step \CapTen. (c) Distinct grading calls
per rollout after caching for each schedule: the first two bars are \hA{}, the last three \hB{}.}
\label{fig:utilcost}
\end{figure}
\paragraph{Budget-aware model selection.}\label{sec:select}
A router learns which model to run within a budget from labels of the form ``model $m$ solves task $t$ within
budget $b$''. Completion-only labels mark a run as failed whenever it has not yet submitted, so they favour models that
submit early over models that keep checking a fix (Figure~\ref{fig:teaser}). In an exploratory analysis on \hB{},
choosing a model on half of \HTwoSelTasks{} tasks and scoring it on the other half, stopped-state grades raise the chosen model's
score at \CapTen{} calls by \HTwoSelTen{} over completion-only labels (Luna instead of GPT-mini; Figure~\ref{fig:utilcost}b); at longer limits both readings choose alike. On \hA{} the gain at step
\CapTen{} is \UCTenGain{} (Figure~\ref{fig:utilcost}a), and grading only steps \CapTen{} and \CapHundred{} plus final
grades captures most of it at \UCSparseCalls{} grading calls per rollout (Figure~\ref{fig:utilcost}c).

\paragraph{Telling the agent its limit.} With a 30-step reminder on the discovery tasks (Appendix~\ref{sec:aware}),
confirmed completion rose detectably for \AwareDeclSigModels{} but not for GPT-mini or DeepSeek, and \UnconfAware{}
reminded runs (against \UnconfBlind) ended on an unconfirmed completion call. A reminder changes the deployment; it does
not make the two scores agree.

\paragraph{Recommendations for evaluators.}\label{sec:recommend}
Grade the state where each run stops; report scores at several limits with a task-clustered interval for each pairwise
comparison; and name each budget's unit, pricing basis and stopping rule. Capture live snapshots for new evaluations,
replay existing logs only after validating replay on a sample, keep one grade cache per task image and verifier, and
report missing grades as outcomes. Where serving may change between collections, check a long run against one real
limit, as our MiniMax comparison across collections shows (\S\ref{sec:rq3}).

\paragraph{Scope.}\label{sec:limits}
The confirmed reversal is one pre-registered pair on one benchmark, in two harnesses, during weeks 7--9
(the real-limit test ran in week 12), at provider-default reasoning settings (Appendix~\ref{sec:models}); it compares deployments as served,
which is what a user chooses between. It is a short-limit result: the order flips between \CapTwenty{} and
\CapThirty{} steps on \hA{} and between \SHCrossLo{} and \SHCrossHi{} on \hB{} (\S\ref{sec:rq3}). SWE-bench Multilingual and \hB{} on the discovery tasks are
reported descriptively (Appendix~\ref{sec:grids}); their replay fell just short of the registered fidelity gate, which
live snapshots remove. Some agents fetched upstream code; \S\ref{sec:robust} reports how often and shows the findings hold without it. Token and dollar curves are
retrospective, scoring the state a run had reached within a budget.

\section{Conclusion}
Step-limit charts score a coding agent's run only if it submitted in time, yet the code a cut-off run leaves often
already passes: \ExPass{} of the \ExNotSub{} MiniMax-M3 runs that a real 30-step limit stopped on \hB{} did. In our
pre-registered test the two scores name opposite winners: completion-only puts GPT-5.4-mini ahead by \MFiveDCompOne{}
and \MFiveDCompTwo{} points, the code the runs left puts MiniMax-M3 ahead by \MFiveDStopOne{} and \MFiveDStopTwo{}, and
the flip survives, post hoc, on the tasks without outside code. Read off long runs, completion-only understates every
model at 10 steps by up to \MDecBiasMaxPts{} points, and the step limit itself reorders the registered pair.

The implication is practical: a ranking built on completion-only scores can pick the wrong model for a step budget. Choosing on stopped-state grades picked a model about \HTwoSelTenRound{} points better
at a 10-call limit in an exploratory test. CURVE makes this cheap: one limit-blind long run with live snapshots
gives the stopped-state score at every smaller limit for an extra third of the agents' container time. Evaluations that report
step-limit results should grade where runs stop.

\bibliographystyle{aaai2027}
\bibliography{refs}

\appendix

\paragraph{Reading the appendix.} Names follow the main text (Table~\ref{tab:studies}); Appendix~\ref{sec:names}
maps them to the identifiers in the artifact's pre-registrations. $c$ is a step limit, as in \S\ref{sec:method}; ``cap'' means the same. Tables
carried over from the analysis scripts give scores and differences as fractions, so $0.10$ is 10 points.

\section{Serving host and upstream access}\label{sec:m54}
An open-network run (week 12) with real limits of 10, 30 and 150 steps on the fresh tasks (both harnesses, GPT-mini and MiniMax, 3{,}000
runs) pinned MiniMax to its first-party OpenRouter host to hold serving fixed. On that host MiniMax issued
commands targeting the task's own fix (a commit, pull request or patch of the task repository, or a newer release of the
task package) in \MFourFetchTasksOne{} of 150 tasks on \texttt{terminus-2} and \MFourFetchTasksTwo{} on
\texttt{mini-swe-agent}, usually within its first ten steps, and most of these requests returned content; GPT-mini did so on
at most two tasks. The same model string served by other hosts in the earlier studies rarely did this
(\S\ref{sec:robust}). Since an upstream fix measures retrieval rather than problem solving, we report that run's
model comparisons only through the 30-step arm repeated with code hosts blocked inside each container
(\S\ref{sec:rq-missing}). Both runs' pre-registrations, network audits and independent verifications are in the artifact.

\section{Further results}\label{sec:further}
\begin{figure}[t]
\centering
\input{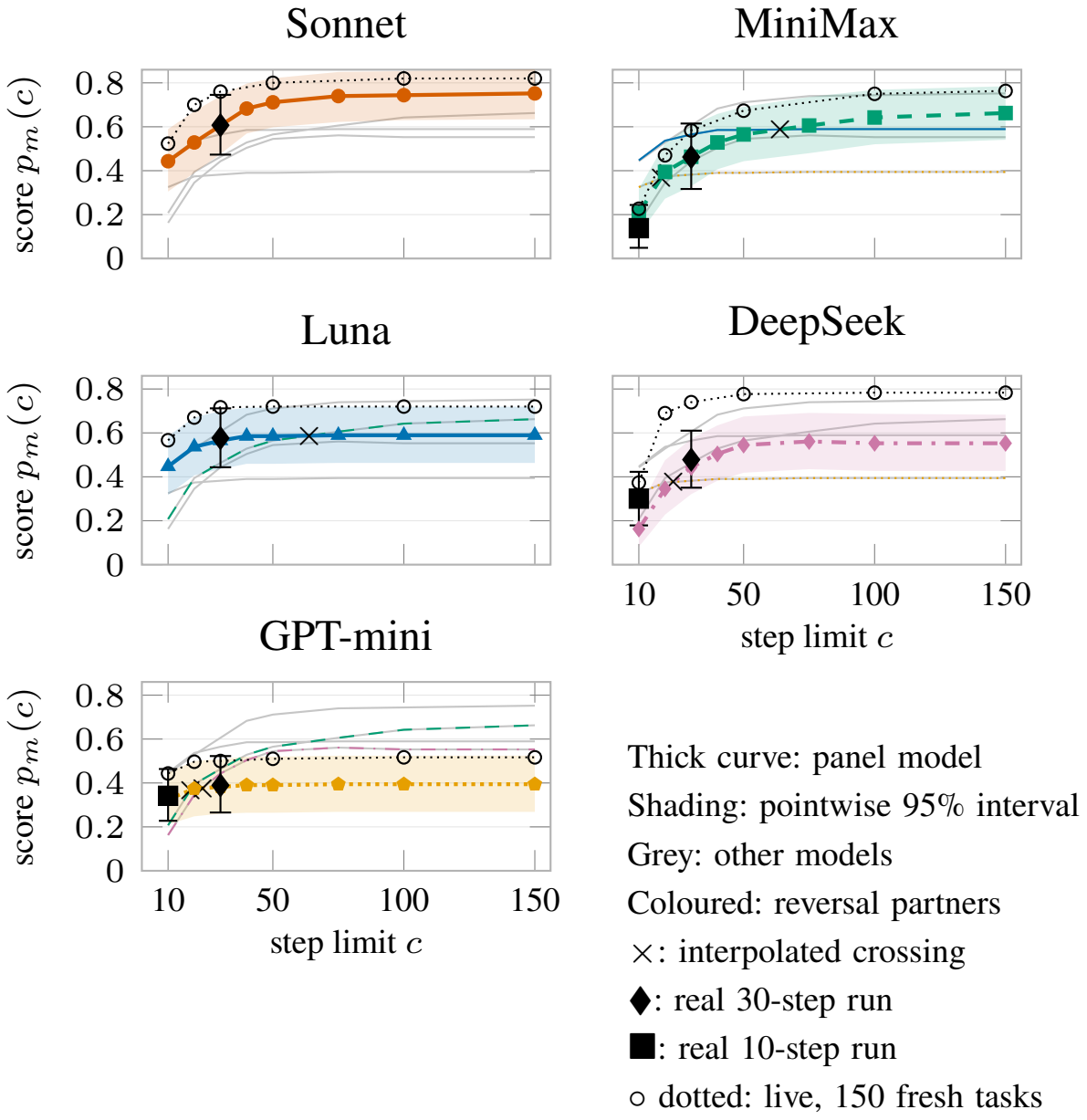}
\caption{Score curves $\hat p_m(c)$ by replay on the \nTasks{} Verified discovery tasks (limit-blind
\texttt{terminus-2}, \nRepeats{} repeats per model--task cell, \nPerModel{} rollouts per model, week 1). Missing
grades count as failures, and bands are pointwise \CILevel{} task-bootstrap intervals. Black markers show independent
week-7 runs with task-clustered intervals: the emulation check at 30 steps (diamonds, \EThreeStarted{} started rollouts) and
the emulation check at 10 steps (squares, \MFortyFiveRollouts{} rollouts, \nCapTenModels{} models). Dotted lines with open
circles show the panel model's live-checkpoint curve on the \MFortySevenFresh{} fresh tasks (weeks 7--8), which form a different
task population and have no band.}
\label{fig:curves}
\end{figure}
\subsection{How rollouts end and what stopped runs earn}\label{sec:rq1}
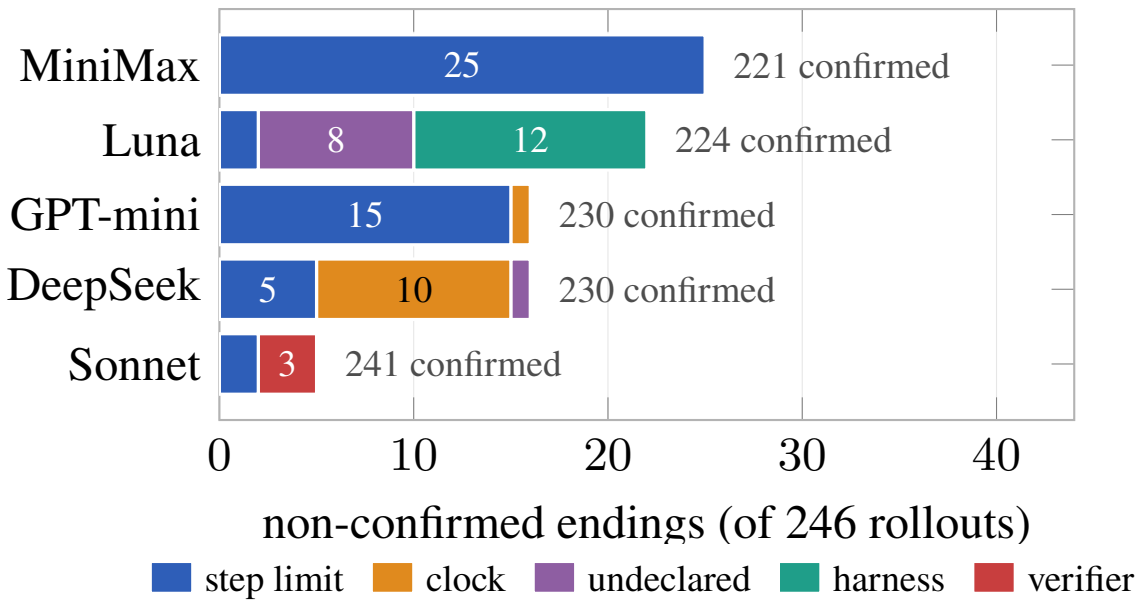
\begin{figure}[t]
\centering
\definecolor{mSonnet}{HTML}{D55E00}
\definecolor{mMinimax}{HTML}{009E73}
\definecolor{mLuna}{HTML}{0072B2}
\definecolor{mDeepseek}{HTML}{CC79A7}
\definecolor{mMini}{HTML}{E69F00}
\definecolor{cPos}{HTML}{0072B2}\definecolor{cNeg}{HTML}{D55E00}
\begin{tikzpicture}
\definecolor{chstepcap}{HTML}{2E5EB8}\definecolor{chwallclock}{HTML}{E08A1E}\definecolor{chundeclared}{HTML}{8E5EA2}\definecolor{chharness}{HTML}{1F9E89}\definecolor{chverifier}{HTML}{C83E3E}
\begin{axis}[width=0.86\columnwidth,height=4.3cm,xbar stacked,xmin=0,xmax=44,ymin=-0.75,ymax=4.75,ytick={0,1,2,3,4},
  yticklabels={{Sonnet},{DeepSeek},{GPT-mini},{Luna},{MiniMax}},tick label style={font=\footnotesize},
  xlabel={non-confirmed endings (of \nPerModel{} rollouts)},xlabel style={font=\footnotesize},xtick={0,10,20,30,40},
  legend style={at={(0.50,-0.30)},anchor=north,font=\scriptsize,draw=none,legend columns=5,/tikz/every even column/.append style={column sep=0.10cm}},
  legend cell align=left,axis line style={gray!60},xmajorgrids,grid style={very thin,gray!20},reverse legend=false]
\addplot[xbar stacked,fill=chstepcap,draw=white,line width=0.6pt,bar width=0.40cm,nodes near coords,nodes near coords style={font=\scriptsize,text=white,anchor=center},point meta=explicit symbolic] coordinates {(2,0) [ ] (5,1) [5] (15,2) [15] (2,3) [ ] (25,4) [25]};
\addlegendentry{step limit}
\addplot[xbar stacked,fill=chwallclock,draw=white,line width=0.6pt,bar width=0.40cm,nodes near coords,nodes near coords style={font=\scriptsize,text=black,anchor=center},point meta=explicit symbolic] coordinates {(0,0) [ ] (10,1) [10] (1,2) [ ] (0,3) [ ] (0,4) [ ]};
\addlegendentry{clock}
\addplot[xbar stacked,fill=chundeclared,draw=white,line width=0.6pt,bar width=0.40cm,nodes near coords,nodes near coords style={font=\scriptsize,text=white,anchor=center},point meta=explicit symbolic] coordinates {(0,0) [ ] (1,1) [ ] (0,2) [ ] (8,3) [8] (0,4) [ ]};
\addlegendentry{undeclared}
\addplot[xbar stacked,fill=chharness,draw=white,line width=0.6pt,bar width=0.40cm,nodes near coords,nodes near coords style={font=\scriptsize,text=white,anchor=center},point meta=explicit symbolic] coordinates {(0,0) [ ] (0,1) [ ] (0,2) [ ] (12,3) [12] (0,4) [ ]};
\addlegendentry{harness}
\addplot[xbar stacked,fill=chverifier,draw=white,line width=0.6pt,bar width=0.40cm,nodes near coords,nodes near coords style={font=\scriptsize,text=white,anchor=center},point meta=explicit symbolic] coordinates {(3,0) [3] (0,1) [ ] (0,2) [ ] (0,3) [ ] (0,4) [ ]};
\addlegendentry{verifier}
\node[anchor=west,font=\scriptsize,text=black!70] at (axis cs:5.5,0) {241 confirmed};
\node[anchor=west,font=\scriptsize,text=black!70] at (axis cs:16.5,1) {230 confirmed};
\node[anchor=west,font=\scriptsize,text=black!70] at (axis cs:16.5,2) {230 confirmed};
\node[anchor=west,font=\scriptsize,text=black!70] at (axis cs:22.5,3) {224 confirmed};
\node[anchor=west,font=\scriptsize,text=black!70] at (axis cs:25.5,4) {221 confirmed};
\end{axis}
\end{tikzpicture}
\caption{Non-confirmed endings in the \nRollouts{} discovery rollouts, which cover \nTasks{} Verified tasks
with \nRepeats{} repeats per model--task cell at cap \CapLong{} under limit-blind \texttt{terminus-2}.
Each bar stacks the model's non-natural endings by channel, with one colour per
channel, and the annotation gives its confirmed completions. Each model has \nPerModel{} rollouts.}
\label{fig:channels}
\end{figure}

\textbf{Finding: a stopped run can already be a solved run, and models differ in how their runs end.}
We label each of the \nRollouts{} discovery rollouts by its ending: \emph{natural} (confirmed completion at step $T$), \emph{step limit} (all $c_0$
steps used, including a first, unconfirmed completion call on the last step), \emph{clock}, \emph{undeclared} (no
declaration, no error, fewer than $c_0$ steps), \emph{harness} (an error mid-rollout), or \emph{verifier} (no grade
written). The first four are graded on the final state. Appendix Figure~\ref{fig:channels} shows that the channels are model-specific: \NonNaturalMaxModel{} exhausts the
cap in \nStepCapMinimax{} rollouts, DeepSeek reaches the wall-clock limit in \nWallClockDeepseek, all
\nHarness{} harness errors belong to Luna (tmux key-send failures after \harnessStepsMin{} to
\harnessStepsMax{} agent steps, so the missingness need not be ignorable), and all \nVerifier{} verifier failures
are Sonnet on one task. Each model's score therefore mixes a different
set of measurements.

Sonnet has the highest pass rate among stopped rollouts in the emulation check at 30 steps. Luna's apparent advantage on the
completion-only curve does not translate into a detectable advantage in real cap-\CapThirty{} scores, and the
registered criterion for a Luna lead was not met (Appendix~\ref{sec:e3}).
Denominators also matter: Luna scores \PLuna{} over graded rollouts and \PAllLuna{} over all launched rollouts.

\subsection{Showing the limit}\label{sec:rq4}
Limit reminders violate the limit-blind assumption. At cap \CapThirty{}, \UnconfAware{} reminded rollouts made a first,
unconfirmed completion call on the final turn, versus \UnconfBlind{} without a reminder. Confirmed completion rises
detectably for \AwareDeclSigModels{} but not for DeepSeek or GPT-mini, so DeepSeek's increase is unresolved under the registered test, and its interval still permits a meaningful increase. The registered change in completion-only success $F_m$
holds for \PNineSig{} of \nModels{} models, and scores rise detectably for \AwareScoreSigModels{}
(Figure~\ref{fig:aware} in Appendix~\ref{sec:aware}).

\subsection{Generalisation across harness and benchmark}\label{sec:rq5}
Two exploratory replay grids, a \texttt{mini-swe-agent} run on the discovery tasks and \MLTasks{} Multilingual tasks,
fall short of their registered fidelity gates (\MiniFidAgree/\MiniFidN{} and \MLFidAgree/\MLFidN), so they stay
descriptive, with intermediate-cap replay errors unbounded (Appendix~\ref{sec:grids}). Generalisation across harnesses
rests instead on the pre-registered \hB{} long runs (\S\ref{sec:rq2}, Figure~\ref{fig:evidence}).

\subsection{Serving period and grading reliability}\label{sec:rq6}
\paragraph{Period changes.} API models can change behind an unchanged name, so every score is tied to when it was
measured (Appendix Table~\ref{tab:runs}). When the emulation check at 30 steps is repeated within one week, DeepSeek's score increases
detectably, including after network-task exclusion (\WeekDriftDeepseekNoNet{}), whereas MiniMax's does not. Replay at
\CapTen{} finds a DeepSeek increase of \DriftDeepseek{} from week 1 to week 7 (exploratory), again with no detectable
MiniMax change.
The request string never changed, and because OpenRouter does not report the upstream host, the cause (a model
update, a different host or precision) remains open.
On the \MFortySevenAnchors{} anchor tasks of the \hA{} long runs, all live-minus-week-1 replay intervals at caps \LCAnchorCaps{} include zero. DeepSeek at \CapTen{} has a positive point estimate (\LCAnchorDeepseekTen), with its lower bound exactly zero.

\paragraph{Grading failures.} Web-service outages on \nNetworkTasks{} tasks motivate the post hoc network
exclusion; \nVerifier{} Sonnet rollouts on one task were left ungraded by an agent-created file.

\begin{figure}[t]
\centering
\input{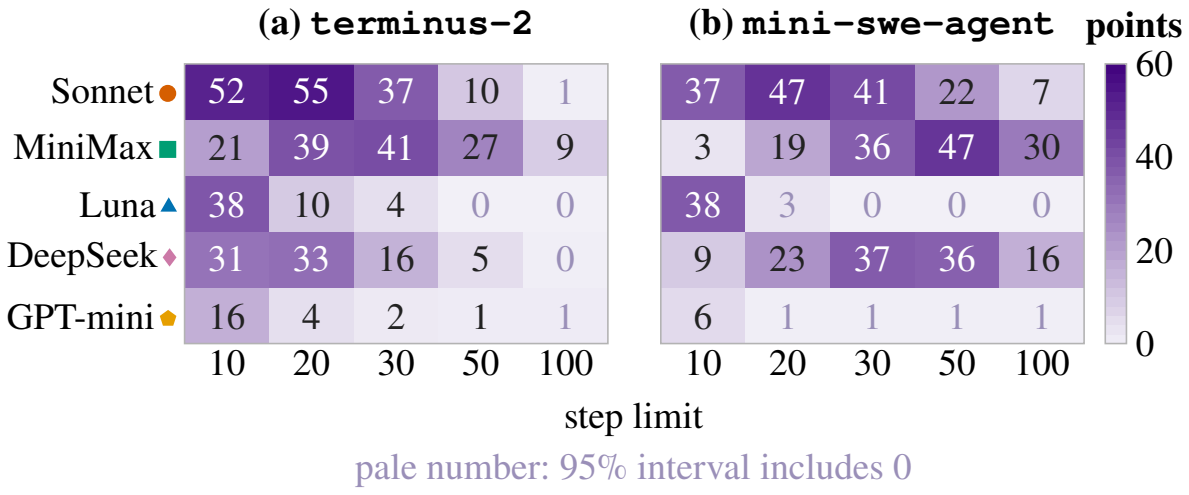}
\caption{Shortfall of every model: stopped-state score minus completion-only score, in points, per model (rows) and step
limit (columns), in the long runs on \hA{} and \hB{} (150 fresh tasks; limits in model calls on \hB), on one shared
scale. Pale numbers mark cells whose 95\% task-clustered interval includes zero.}
\label{fig:completionheat}
\end{figure}
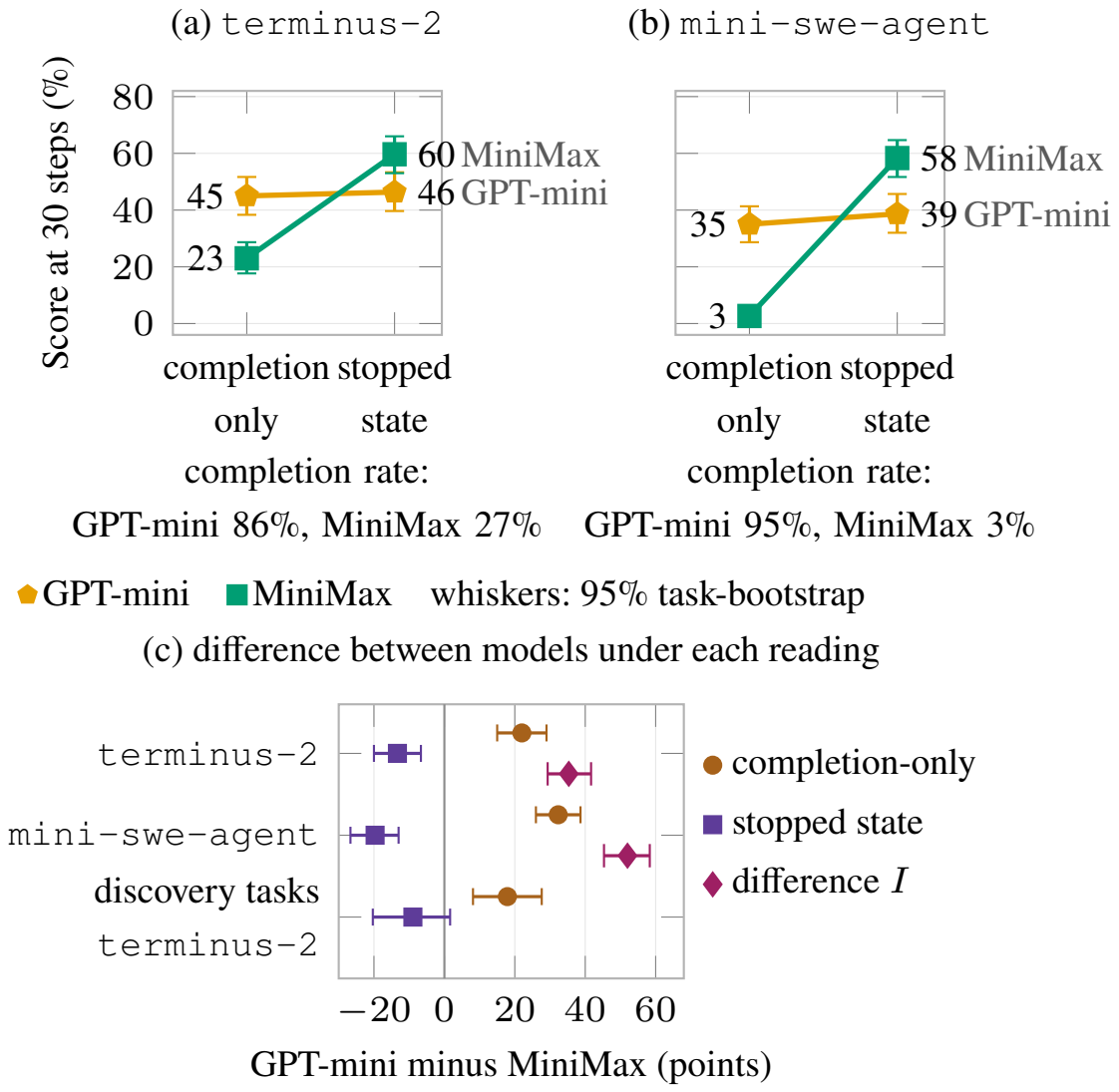
\begin{figure}[t]
\centering
\definecolor{mMini}{HTML}{E69F00}\definecolor{pPur}{HTML}{5E3C99}\definecolor{pBrn}{HTML}{A6611A}\definecolor{pMag}{HTML}{9E1F63}\definecolor{pLo}{HTML}{F2F0F7}\definecolor{pHi}{HTML}{3F007D}\definecolor{pLav}{HTML}{CBC3E3}\definecolor{pNs}{HTML}{9A8FB8}\definecolor{pTx}{HTML}{222222}\definecolor{mMinimax}{HTML}{009E73}\providecommand{\mkM}[2]{\tikz[baseline=-0.6ex]\draw[#1,fill=#1] plot[mark=#2,mark size=1.8pt] coordinates{(0,0)};}
\begin{tikzpicture}
\begin{groupplot}[group style={group size=2 by 1,horizontal sep=1.55cm,y descriptions at=edge left,group name=g},width=0.40\columnwidth,height=3.2cm,
  ymin=-4,ymax=82,ytick={0,20,40,60,80},ylabel={Score at 30 steps (\%)},xmin=-0.5,xmax=1.32,xtick={0,1},xticklabels={completion\\only,stopped\\state},
  x tick label style={font=\scriptsize,align=center},title style={font=\scriptsize},tick label style={font=\scriptsize},clip=false,
  label style={font=\scriptsize},axis line style={gray!60},ymajorgrids,grid style={very thin,gray!20}]
\nextgroupplot[title={(a) \texttt{terminus-2}}]
\addplot[mMini,mark=pentagon*,mark size=1.8pt,line width=1pt,error bars/.cd,y dir=both,y explicit,error bar style={mMini,line width=.6pt}] coordinates {(0,45.00) += (0,6.67) -= (0,6.67) (1,46.33) += (0,7.00) -= (0,6.67)};
\node[font=\scriptsize,anchor=east,inner sep=4pt] at (axis cs:0,45.00) {45};
\node[font=\scriptsize,anchor=west,inner sep=2pt,align=left] at (axis cs:1.08,46.33) {46\,{\color{black!65}GPT-mini}};
\addplot[mMinimax,mark=square*,mark size=1.8pt,line width=1pt,error bars/.cd,y dir=both,y explicit,error bar style={mMinimax,line width=.6pt}] coordinates {(0,23.00) += (0,5.67) -= (0,5.33) (1,59.67) += (0,6.33) -= (0,6.67)};
\node[font=\scriptsize,anchor=east,inner sep=4pt] at (axis cs:0,23.00) {23};
\node[font=\scriptsize,anchor=west,inner sep=2pt,align=left] at (axis cs:1.08,59.67) {60\,{\color{black!65}MiniMax}};
\node[font=\scriptsize,anchor=north,align=center,text width=3.3cm,inner sep=0pt] at (rel axis cs:0.5,-0.5) {completion rate:\\GPT-mini 86\%, MiniMax 27\%};
\nextgroupplot[title={(b) \texttt{mini-swe-agent}}]
\addplot[mMini,mark=pentagon*,mark size=1.8pt,line width=1pt,error bars/.cd,y dir=both,y explicit,error bar style={mMini,line width=.6pt}] coordinates {(0,35.00) += (0,6.33) -= (0,6.33) (1,38.67) += (0,7.00) -= (0,6.67)};
\node[font=\scriptsize,anchor=east,inner sep=4pt] at (axis cs:0,35.00) {35};
\node[font=\scriptsize,anchor=west,inner sep=2pt,align=left] at (axis cs:1.08,38.67) {39\,{\color{black!65}GPT-mini}};
\addplot[mMinimax,mark=square*,mark size=1.8pt,line width=1pt,error bars/.cd,y dir=both,y explicit,error bar style={mMinimax,line width=.6pt}] coordinates {(0,2.67) += (0,2.33) -= (0,2.00) (1,58.33) += (0,6.33) -= (0,6.67)};
\node[font=\scriptsize,anchor=east,inner sep=4pt] at (axis cs:0,2.67) {3};
\node[font=\scriptsize,anchor=west,inner sep=2pt,align=left] at (axis cs:1.08,58.33) {58\,{\color{black!65}MiniMax}};
\node[font=\scriptsize,anchor=north,align=center,text width=3.3cm,inner sep=0pt] at (rel axis cs:0.5,-0.5) {completion rate:\\GPT-mini 95\%, MiniMax 3\%};

\end{groupplot}
\node[font=\scriptsize,anchor=north] at ([yshift=-1.5cm]g c1r1.south east) {\mkM{mMini}{pentagon*}\,GPT-mini\quad\mkM{mMinimax}{square*}\,MiniMax\quad{\scriptsize whiskers: 95\% task-bootstrap}};
\coordinate (cpos) at ([yshift=-2.45cm]g c1r1.south west);
\begin{axis}[at={(cpos)},anchor=north west,xshift=1.1cm,width=0.46\columnwidth,height=3.4cm,xmin=-30,xmax=68,ymin=-.75,ymax=2.6,
  ytick={0,1,2},yticklabels={{discovery tasks\\\texttt{terminus-2}},\texttt{mini-swe-agent},\texttt{terminus-2}},y tick label style={font=\scriptsize,align=right},
  xtick={-20,0,20,40,60},tick label style={font=\scriptsize},xlabel={GPT-mini minus MiniMax (points)},label style={font=\scriptsize},
  title={\scriptsize (c) difference between models under each reading},title style={yshift=-3pt},xlabel style={yshift=2pt},
  axis line style={gray!60},xmajorgrids,grid style={very thin,gray!20},clip=false,legend style={font=\scriptsize,at={(1.04,0.9)},anchor=north west,draw=none,inner sep=1pt,row sep=1pt,legend cell align=left,nodes={anchor=west}},legend image post style={xscale=1}]
\draw[black!45] (axis cs:0,-.75) -- (axis cs:0,2.6);
\addplot[only marks,mark=*,mark size=1.6pt,pBrn,forget plot,error bars/.cd,x dir=both,x explicit,error bar style={pBrn,line width=.6pt}] coordinates {(22.00,2.25) += (7.00,0) -= (7.00,0)};
\addplot[only marks,mark=square*,mark size=1.6pt,pPur,forget plot,error bars/.cd,x dir=both,x explicit,error bar style={pPur,line width=.6pt}] coordinates {(-13.33,2.00) += (6.67,0) -= (6.67,0)};
\addplot[only marks,mark=diamond*,mark size=2.2pt,pMag,forget plot,error bars/.cd,x dir=both,x explicit,error bar style={pMag,line width=.6pt}] coordinates {(35.33,1.75) += (6.33,0) -= (6.00,0)};
\addplot[only marks,mark=*,mark size=1.6pt,pBrn,forget plot,error bars/.cd,x dir=both,x explicit,error bar style={pBrn,line width=.6pt}] coordinates {(32.33,1.25) += (6.33,0) -= (6.33,0)};
\addplot[only marks,mark=square*,mark size=1.6pt,pPur,forget plot,error bars/.cd,x dir=both,x explicit,error bar style={pPur,line width=.6pt}] coordinates {(-19.67,1.00) += (6.67,0) -= (7.00,0)};
\addplot[only marks,mark=diamond*,mark size=2.2pt,pMag,forget plot,error bars/.cd,x dir=both,x explicit,error bar style={pMag,line width=.6pt}] coordinates {(52.00,0.75) += (6.33,0) -= (6.67,0)};
\addplot[only marks,mark=*,mark size=1.6pt,pBrn,forget plot,error bars/.cd,x dir=both,x explicit,error bar style={pBrn,line width=.6pt}] coordinates {(17.89,0.25) += (9.76,0) -= (9.76,0)};
\addplot[only marks,mark=square*,mark size=1.6pt,pPur,forget plot,error bars/.cd,x dir=both,x explicit,error bar style={pPur,line width=.6pt}] coordinates {(-8.94,0.00) += (10.57,0) -= (11.38,0)};

\addlegendimage{only marks,mark=*,mark size=1.6pt,pBrn}\addlegendentry{completion-only}
\addlegendimage{only marks,mark=square*,mark size=1.6pt,pPur}\addlegendentry{stopped state}
\addlegendimage{only marks,mark=diamond*,mark size=2.2pt,pMag}\addlegendentry{difference $I$}
\end{axis}
\end{tikzpicture}
\caption{The same runs, two readings. Fresh tasks (150, two repeats per model), runs stopped by a real 30-step limit,
upstream code hosts blocked during the agent's run. (a, b) For each harness, each line joins a model's completion-only
score (a run counts only if it submitted within 30 steps and passed) to its stopped-state score (the
repository each run left is graded), with 95\% task-bootstrap intervals; the lines cross, so the two readings rank GPT-mini
and MiniMax in opposite order. Below each panel: the share of runs that submitted. (c) GPT-mini minus MiniMax
under each reading and their difference $I$ (completion-only minus stopped state; point labels in (a, b) are rounded separately), with 95\% intervals (the pre-registered test, Holm-adjusted). The
emulation check (41 discovery tasks, three repeats, real limit 30) has no joint interval for $I$, so only its two differences are
shown.}
\label{fig:m55}
\end{figure}
\section{Measurement checks in detail}\label{sec:checks}
This section gives the detail behind the checks summarised in \S\ref{sec:rq3} and the budget-unit result of
\S\ref{sec:rq2}.

\paragraph{Replay versus live snapshots.} Rollouts that ended before a cap carry their final grade and agree by
construction. Among rollouts still running, replay and live grades agree in \InfAgreeMin{}--\InfAgreeMax{} of cases,
with replay slightly pessimistic where they differ, and \InfOutBand{} of \InfCells{} model--limit intervals on this subset (the 25th cell has no rollout still running)
are wider than $\pm\EquivMargin$ because few rollouts remain at later caps.

\paragraph{State identity.} In \SHTrivial{} of the identical \hB{} rollout--step pairs both runs had already ended, so they
add no prefix evidence; without them the grade-level test is inconclusive from step \SHTrivialFrom{}, where some model
has no running rollout left.

\paragraph{Against real limits.} The cap-\CapThirty{} replay-minus-real differences count only runs whose agent
started; Table~\ref{tab:e3} gives the components. Counting only such runs, the stopped-state difference between GPT-mini
and MiniMax is \RealThirtyStoppedStarted. At \CapTen{}, replay from week 1 differs from real week-7 runs for MiniMax and
DeepSeek. Replaying runs from the same week brings MiniMax within its registered consistency rule, and DeepSeek too
once network tasks are excluded, which points to a serving change between weeks (Appendix~\ref{sec:rq6}); these rules
do not establish equivalence. For GPT-mini the same-week gap is \SHMiniGap{}, too wide to call equivalent within
$\pm\EquivMargin$, so its 10-step emulation is not confirmed.

\paragraph{The budget unit.} For a budget $B$ in tokens or dollars, a run's stop state under a hard limit is
the repository after the last completed model call whose cumulative charge does not exceed $B$, and a soft limit also
lets the call that crosses $B$ finish. Both are retrospective: they score the state a run had reached, charged up to
that call, not what an online controller that enforces $B$ would do. \hA{}'s registered test used the last
graded checkpoint within $B$, and soft-limit states there are bracketed between neighbouring graded checkpoints rather
than graded exactly.

On \hA{}, graded at the exact state where each low budget stops a run, the reversal is
\MExTotVerdict{} in total tokens. In dollars, at logged list prices with the registered rule that keeps the last saved
state, it is \MCUsdVerdict{}; at billed prices it is \MExBillHardVerdict{} if the call that crosses the budget is cut
off and \MExBillSoftVerdict{} if it may finish (further detail in Appendix~\ref{sec:m47-verdicts}). On \hB{}, graded at
the exact call where each budget stops a run, GPT-mini minus MiniMax is \SHTokLow{} and \SHTokHigh{} in tokens and
\SHUsdLow{} and \SHUsdHigh{} in dollars at the lowest and highest budgets, with the dollar lower bound close to zero.

\section{Measurement-system details}\label{sec:sysdetails}
\paragraph{Failure handling.} Grading errors are retried before the missing-grade rule applies. On \hB{} \SHReplayRetried{} replays timed out in grading, and the \SHReplayFail{} that stayed ungraded after a longer retry enter only the adverse sensitivities. The verifier repeat saw \SYDblTimeouts{} timeouts in \SYDblCalls{} grading calls. In the \texttt{terminus-2} regrade of the same-week GPT-mini runs (\SYNetErrCells{} states),
\SYNetErr{} network errors all recovered on retry. Missing grades count as failures, and
logging retry counts in every grading stage is a step for the released tooling.

\section{Scores at every cap with intervals}\label{sec:scoretable}
\begin{figure}[t]
\centering
\resizebox{\columnwidth}{!}{\input{figures/fig_revmap}}
\caption{Pairwise score differences (first minus second model of each row) at each step limit (columns) on the \nTasks{}-task discovery set (\nRepeats{} repeats
per cell, limit-blind \texttt{terminus-2}). Bold
values mark pointwise \CILevel{} task-clustered intervals that exclude zero, bold row labels mark pairs that reverse under the
pre-registered reversal rule, and black frames mark intervals that exclude zero at $\alpha=\FamilyAlpha$ within the registered
cap family $\{\EarlyCaps,\CapLong\}$.}
\label{fig:revmap}
\end{figure}
\begin{figure}[t]
\centering
\definecolor{mSonnet}{HTML}{D55E00}
\definecolor{mMinimax}{HTML}{009E73}
\definecolor{mLuna}{HTML}{0072B2}
\definecolor{mDeepseek}{HTML}{CC79A7}
\definecolor{mMini}{HTML}{E69F00}
\definecolor{cPos}{HTML}{0072B2}\definecolor{cNeg}{HTML}{D55E00}
\begin{tikzpicture}[x=1cm,y=1cm]
\definecolor{sHue}{HTML}{1F5F9E}\definecolor{sMid}{HTML}{F4F3F0}
\node[font=\scriptsize,anchor=south] at (2.96,0.49) {step limit $c$};
\node[font=\scriptsize,anchor=south] at (0.37,0.26) {10};
\node[font=\scriptsize,anchor=south] at (1.11,0.26) {20};
\node[font=\scriptsize,anchor=south] at (1.85,0.26) {30};
\node[font=\scriptsize,anchor=south] at (2.59,0.26) {40};
\node[font=\scriptsize,anchor=south] at (3.33,0.26) {50};
\node[font=\scriptsize,anchor=south] at (4.07,0.26) {75};
\node[font=\scriptsize,anchor=south] at (4.81,0.26) {100};
\node[font=\scriptsize,anchor=south] at (5.55,0.26) {150};
\node[anchor=east,font=\scriptsize] at (-0.08,0.00) {Sonnet};
\fill[sHue!50!sMid,draw=white,line width=0.4pt] (0.00,-0.23) rectangle (0.74,0.23);
\node[font=\scriptsize,text=black] at (0.37,0.00) {0.443};
\fill[sHue!59!sMid,draw=white,line width=0.4pt] (0.74,-0.23) rectangle (1.48,0.23);
\node[font=\scriptsize,text=white] at (1.11,0.00) {0.528};
\fill[sHue!67!sMid,draw=white,line width=0.4pt] (1.48,-0.23) rectangle (2.22,0.23);
\node[font=\scriptsize,text=white] at (1.85,0.00) {\textbf{0.606}};
\fill[sHue!74!sMid,draw=white,line width=0.4pt] (2.22,-0.23) rectangle (2.96,0.23);
\node[font=\scriptsize,text=white] at (2.59,0.00) {\textbf{0.683}};
\fill[sHue!77!sMid,draw=white,line width=0.4pt] (2.96,-0.23) rectangle (3.70,0.23);
\node[font=\scriptsize,text=white] at (3.33,0.00) {\textbf{0.711}};
\fill[sHue!80!sMid,draw=white,line width=0.4pt] (3.70,-0.23) rectangle (4.44,0.23);
\node[font=\scriptsize,text=white] at (4.07,0.00) {\textbf{0.740}};
\fill[sHue!80!sMid,draw=white,line width=0.4pt] (4.44,-0.23) rectangle (5.18,0.23);
\node[font=\scriptsize,text=white] at (4.81,0.00) {\textbf{0.744}};
\fill[sHue!81!sMid,draw=white,line width=0.4pt] (5.18,-0.23) rectangle (5.92,0.23);
\node[font=\scriptsize,text=white] at (5.55,0.00) {\textbf{0.752}};
\node[anchor=east,font=\scriptsize] at (-0.08,-0.46) {MiniMax};
\fill[sHue!27!sMid,draw=white,line width=0.4pt] (0.00,-0.69) rectangle (0.74,-0.23);
\node[font=\scriptsize,text=black] at (0.37,-0.46) {0.207};
\fill[sHue!45!sMid,draw=white,line width=0.4pt] (0.74,-0.69) rectangle (1.48,-0.23);
\node[font=\scriptsize,text=black] at (1.11,-0.46) {0.394};
\fill[sHue!52!sMid,draw=white,line width=0.4pt] (1.48,-0.69) rectangle (2.22,-0.23);
\node[font=\scriptsize,text=black] at (1.85,-0.46) {0.463};
\fill[sHue!59!sMid,draw=white,line width=0.4pt] (2.22,-0.69) rectangle (2.96,-0.23);
\node[font=\scriptsize,text=white] at (2.59,-0.46) {0.528};
\fill[sHue!63!sMid,draw=white,line width=0.4pt] (2.96,-0.69) rectangle (3.70,-0.23);
\node[font=\scriptsize,text=white] at (3.33,-0.46) {0.565};
\fill[sHue!67!sMid,draw=white,line width=0.4pt] (3.70,-0.69) rectangle (4.44,-0.23);
\node[font=\scriptsize,text=white] at (4.07,-0.46) {0.606};
\fill[sHue!70!sMid,draw=white,line width=0.4pt] (4.44,-0.69) rectangle (5.18,-0.23);
\node[font=\scriptsize,text=white] at (4.81,-0.46) {0.642};
\fill[sHue!72!sMid,draw=white,line width=0.4pt] (5.18,-0.69) rectangle (5.92,-0.23);
\node[font=\scriptsize,text=white] at (5.55,-0.46) {0.663};
\node[anchor=east,font=\scriptsize] at (-0.08,-0.92) {Luna};
\fill[sHue!51!sMid,draw=white,line width=0.4pt] (0.00,-1.15) rectangle (0.74,-0.69);
\node[font=\scriptsize,text=black] at (0.37,-0.92) {\textbf{0.447}};
\fill[sHue!60!sMid,draw=white,line width=0.4pt] (0.74,-1.15) rectangle (1.48,-0.69);
\node[font=\scriptsize,text=white] at (1.11,-0.92) {\textbf{0.537}};
\fill[sHue!63!sMid,draw=white,line width=0.4pt] (1.48,-1.15) rectangle (2.22,-0.69);
\node[font=\scriptsize,text=white] at (1.85,-0.92) {0.565};
\fill[sHue!65!sMid,draw=white,line width=0.4pt] (2.22,-1.15) rectangle (2.96,-0.69);
\node[font=\scriptsize,text=white] at (2.59,-0.92) {0.585};
\fill[sHue!65!sMid,draw=white,line width=0.4pt] (2.96,-1.15) rectangle (3.70,-0.69);
\node[font=\scriptsize,text=white] at (3.33,-0.92) {0.585};
\fill[sHue!65!sMid,draw=white,line width=0.4pt] (3.70,-1.15) rectangle (4.44,-0.69);
\node[font=\scriptsize,text=white] at (4.07,-0.92) {0.589};
\fill[sHue!65!sMid,draw=white,line width=0.4pt] (4.44,-1.15) rectangle (5.18,-0.69);
\node[font=\scriptsize,text=white] at (4.81,-0.92) {0.589};
\fill[sHue!65!sMid,draw=white,line width=0.4pt] (5.18,-1.15) rectangle (5.92,-0.69);
\node[font=\scriptsize,text=white] at (5.55,-0.92) {0.589};
\node[anchor=east,font=\scriptsize] at (-0.08,-1.38) {DeepSeek};
\fill[sHue!22!sMid,draw=white,line width=0.4pt] (0.00,-1.61) rectangle (0.74,-1.15);
\node[font=\scriptsize,text=black] at (0.37,-1.38) {0.163};
\fill[sHue!41!sMid,draw=white,line width=0.4pt] (0.74,-1.61) rectangle (1.48,-1.15);
\node[font=\scriptsize,text=black] at (1.11,-1.38) {0.346};
\fill[sHue!50!sMid,draw=white,line width=0.4pt] (1.48,-1.61) rectangle (2.22,-1.15);
\node[font=\scriptsize,text=black] at (1.85,-1.38) {0.443};
\fill[sHue!56!sMid,draw=white,line width=0.4pt] (2.22,-1.61) rectangle (2.96,-1.15);
\node[font=\scriptsize,text=white] at (2.59,-1.38) {0.504};
\fill[sHue!60!sMid,draw=white,line width=0.4pt] (2.96,-1.61) rectangle (3.70,-1.15);
\node[font=\scriptsize,text=white] at (3.33,-1.38) {0.545};
\fill[sHue!62!sMid,draw=white,line width=0.4pt] (3.70,-1.61) rectangle (4.44,-1.15);
\node[font=\scriptsize,text=white] at (4.07,-1.38) {0.561};
\fill[sHue!61!sMid,draw=white,line width=0.4pt] (4.44,-1.61) rectangle (5.18,-1.15);
\node[font=\scriptsize,text=white] at (4.81,-1.38) {0.553};
\fill[sHue!61!sMid,draw=white,line width=0.4pt] (5.18,-1.61) rectangle (5.92,-1.15);
\node[font=\scriptsize,text=white] at (5.55,-1.38) {0.553};
\node[anchor=east,font=\scriptsize] at (-0.08,-1.84) {GPT-mini};
\fill[sHue!39!sMid,draw=white,line width=0.4pt] (0.00,-2.07) rectangle (0.74,-1.61);
\node[font=\scriptsize,text=black] at (0.37,-1.84) {0.325};
\fill[sHue!43!sMid,draw=white,line width=0.4pt] (0.74,-2.07) rectangle (1.48,-1.61);
\node[font=\scriptsize,text=black] at (1.11,-1.84) {0.374};
\fill[sHue!44!sMid,draw=white,line width=0.4pt] (1.48,-2.07) rectangle (2.22,-1.61);
\node[font=\scriptsize,text=black] at (1.85,-1.84) {0.382};
\fill[sHue!45!sMid,draw=white,line width=0.4pt] (2.22,-2.07) rectangle (2.96,-1.61);
\node[font=\scriptsize,text=black] at (2.59,-1.84) {0.390};
\fill[sHue!45!sMid,draw=white,line width=0.4pt] (2.96,-2.07) rectangle (3.70,-1.61);
\node[font=\scriptsize,text=black] at (3.33,-1.84) {0.390};
\fill[sHue!45!sMid,draw=white,line width=0.4pt] (3.70,-2.07) rectangle (4.44,-1.61);
\node[font=\scriptsize,text=black] at (4.07,-1.84) {0.394};
\fill[sHue!45!sMid,draw=white,line width=0.4pt] (4.44,-2.07) rectangle (5.18,-1.61);
\node[font=\scriptsize,text=black] at (4.81,-1.84) {0.394};
\fill[sHue!45!sMid,draw=white,line width=0.4pt] (5.18,-2.07) rectangle (5.92,-1.61);
\node[font=\scriptsize,text=black] at (5.55,-1.84) {0.394};
\end{tikzpicture}
\caption{Point estimates of $\hat p_m(c)$ at every measured limit, the same population as Figure~\ref{fig:curves}.
Shade follows the score, and bold marks the highest estimate at that cap. Intervals appear in Table~\ref{tab:realscore}
and Figure~\ref{fig:curves}, and pairwise differences that exclude zero in Figure~\ref{fig:revmap}.}
\label{fig:scorematrix}
\end{figure}
\begin{table*}[t]
\centering\small
\caption{Replay-graded scores $\hat p_m(c)$ at the measured caps on the same \nTasks{} Verified tasks, limit-blind
\texttt{terminus-2}, \nRepeats{} repeats per model--task cell (\nPerModel{} rollouts per model). Each estimate is
followed by its \CILevel{} task-bootstrap interval, and missing grades count as failures. Marginal intervals do not
test pairwise differences (Figure~\ref{fig:revmap}).}
\label{tab:realscore}
\setlength{\tabcolsep}{8pt}\renewcommand{\arraystretch}{1.1}\begin{tabular}{rccccc}\toprule
limit $c$ & Sonnet & MiniMax & Luna & DeepSeek & GPT-mini\\\midrule
10 & 0.443 & 0.207 & 0.447 & 0.163 & 0.325\\
 & [0.305, 0.589] & [0.110, 0.317] & [0.317, 0.585] & [0.081, 0.256] & [0.211, 0.447]\\[2pt]
20 & 0.528 & 0.394 & 0.537 & 0.346 & 0.374\\
 & [0.390, 0.671] & [0.272, 0.524] & [0.407, 0.671] & [0.228, 0.476] & [0.248, 0.500]\\[2pt]
30 & 0.606 & 0.463 & 0.565 & 0.443 & 0.382\\
 & [0.476, 0.740] & [0.329, 0.606] & [0.435, 0.699] & [0.321, 0.573] & [0.260, 0.508]\\[2pt]
40 & 0.683 & 0.528 & 0.585 & 0.504 & 0.390\\
 & [0.569, 0.797] & [0.407, 0.659] & [0.459, 0.715] & [0.382, 0.634] & [0.264, 0.520]\\[2pt]
50 & 0.711 & 0.565 & 0.585 & 0.545 & 0.390\\
 & [0.598, 0.821] & [0.443, 0.691] & [0.459, 0.715] & [0.419, 0.675] & [0.264, 0.520]\\[2pt]
75 & 0.740 & 0.606 & 0.589 & 0.561 & 0.394\\
 & [0.622, 0.850] & [0.480, 0.736] & [0.463, 0.720] & [0.435, 0.691] & [0.268, 0.524]\\[2pt]
100 & 0.744 & 0.642 & 0.589 & 0.553 & 0.394\\
 & [0.630, 0.854] & [0.520, 0.768] & [0.463, 0.720] & [0.427, 0.687] & [0.268, 0.524]\\[2pt]
150 & 0.752 & 0.663 & 0.589 & 0.553 & 0.394\\
 & [0.634, 0.862] & [0.541, 0.785] & [0.463, 0.720] & [0.427, 0.683] & [0.268, 0.524]\\[2pt]
\bottomrule\end{tabular}

\end{table*}

Table~\ref{tab:realscore} lists the point estimates of Figure~\ref{fig:scorematrix} with their intervals.

\paragraph{Beyond the run limit.} On \hA{}'s fresh tasks, only MiniMax and GPT-mini reach cap \CapLong{}. The one ordering that could still change, MiniMax overtaking DeepSeek, needs \MBndNeed{} of \MBndOf{} capped, unresolved MiniMax runs to
succeed, about a \MBndPflip{} chance over 100 more steps at the late success rate between steps \CapHundred{} and
\CapLong{} (\MHazMinimax), and \MBndPflipHi{} at the rate's upper bound. This is an extrapolation, not a measurement.

\section{Model configuration}\label{sec:models}
No generation-parameter overrides were supplied, so each request carried only the model name and every model ran at its provider's
default (Table~\ref{tab:models}). Those defaults differ. By documentation, GPT-mini runs without reasoning, Luna at
medium effort, and Sonnet with adaptive thinking at high effort, while the OpenRouter models run at whatever their serving
host applies. The logs agree for GPT-mini (no hidden reasoning, \ModRatioMini{} output tokens per 100 visible characters),
Sonnet (\ModRatioSonnet) and DeepSeek (reasoning text on \ModReasonDeepSeek{} of steps), but not clearly for Luna
(\ModRatioLuna) or MiniMax (reasoning text on \ModReasonMiniMax{} of steps). The curves in this paper are therefore
curves of these default deployments. A different effort setting is a different protocol and may move them.
The \hB{} long runs pinned its version \SHHarnessVersion{}, \texttt{litellm} \SHLitellmVersion{}
and \texttt{mcp} \SHMcpVersion, because these dependencies drifted between installs made minutes apart.
\begin{table*}[t]\centering\small\setlength{\tabcolsep}{4pt}
\caption{Model configuration. Every request sent only the model name (plus OpenRouter usage accounting): no reasoning effort, temperature or output limit was set, so each model ran at its provider's default (litellm 1.95.0, chat completions). Documented defaults are from the providers' current model pages (re-checked 2026-10-15); OpenRouter forwards no effort and the serving host applies its own default. Measured columns come from the discovery-study trajectories (1{,}230 rollouts): output tokens per agent step, output tokens per 100 visible characters (about 25 for visible text only; higher values indicate hidden reasoning), and the share of steps that returned reasoning text.}\label{tab:models}
\begin{tabular}{lllllrrrrr}\toprule
& & \multicolumn{3}{c}{documented default} & \multicolumn{5}{c}{measured (discovery study)}\\\cmidrule(lr){3-5}\cmidrule(lr){6-10}
Model & Endpoint & thinking & effort & temperature & tok/step & tok/100 chars & reasoning text & steps/run & \$/run\\\midrule
Sonnet & Anthropic API & adaptive, on & high & doc. (fixed) & 278 & 49 & 0\% & 36 & 0.53\\
Luna & OpenAI API & on & medium & not doc. & 393 & 27 & 0\% & 16 & 0.03\\
GPT-mini & OpenAI API & off & none & not doc. & 345 & 23 & 0\% & 11 & 0.14\\
DeepSeek & OpenRouter & on (host) & high (hint) & host & 428 & 60 & 93\% & 42 & 0.06\\
MiniMax & OpenRouter & on (host) & n/a & host & 131 & 28 & 8\% & 52 & 0.18\\
\bottomrule\end{tabular}\end{table*}

\section{Step limits on the public leaderboard}\label{sec:limitsaudit}
We read the submission files of 20 SWE-bench Verified entries in the official submissions repository (the 10 most
recent and 10 spread over earlier dates, including SWE-agent, OpenHands, \hB{} and Agentless). A limit was
found for 13: 11 use 250 steps with a \$3 per-task cost budget (the \hB{} configuration, including the
leaderboard's bash-only runs), one SWE-agent run uses 150 calls with a \$3 cap, and one OpenHands run uses 100
iterations. Only one states its limit in its description, while the others record it in trajectory or configuration
files. For 7 no limit was found (two are pipelines without an open agent loop). The leaderboard table reports the
resolved rate and average cost, not the limit. Its resolved-versus-step-limit charts count a task at limit $c$ only if the run was resolved and
used at most $c$ calls \citep{swebenchsite2026}, which is the completion-only reading. The chart definition is documented in the cited website source, and the remaining submissions were not sampled.

\section{Run-to-run variation and the cost of reconstruction}\label{sec:cost}
\begin{figure}[t]
\centering
\definecolor{mSonnet}{HTML}{D55E00}\definecolor{mMinimax}{HTML}{009E73}\definecolor{mLuna}{HTML}{0072B2}
\definecolor{mDeepseek}{HTML}{CC79A7}\definecolor{mMini}{HTML}{E69F00}
\definecolor{cPos}{HTML}{0072B2}\definecolor{cNeg}{HTML}{D55E00}
\par\scriptsize\textbf{(a) cost--score frontier}\par
\begin{tikzpicture}
\begin{axis}[width=\columnwidth,height=4.0cm,xmode=log,xmin=0.004,xmax=0.65,ymin=0,ymax=1,
  xtick={0.01,0.03,0.1,0.3},xticklabels={\$0.01,\$0.03,\$0.1,\$0.3},ytick={0,0.5,1.0},
  tick label style={font=\scriptsize},xlabel={logged cost per rollout},ylabel={score at limit},
  xlabel style={font=\scriptsize,yshift=2pt},ylabel style={font=\scriptsize},
  axis line style={gray!60},xmajorgrids,ymajorgrids,grid style={very thin,gray!20},
  legend style={at={(0.99,0.03)},anchor=south east,font=\scriptsize,draw=black!30,fill=white,fill opacity=0.92,
    text opacity=1,row sep=-2pt,inner sep=2pt},legend cell align=left]
\addplot[only marks,mark=*,mark size=1.5pt,mSonnet,mark options={solid}] coordinates {(0.090321,0.4431) (0.193073,0.5285) (0.284887,0.6057) (0.408470,0.7114) (0.514166,0.7439) (0.528232,0.7520)};
\addlegendentry{Sonnet}
\addplot[only marks,mark=square*,mark size=1.5pt,mMinimax,mark options={solid}] coordinates {(0.008267,0.2073) (0.020592,0.3943) (0.035411,0.4634) (0.067078,0.5650) (0.136093,0.6423) (0.182375,0.6626)};
\addlegendentry{MiniMax}
\addplot[only marks,mark=triangle*,mark size=1.5pt,mLuna,mark options={solid}] coordinates {(0.010553,0.4472) (0.017146,0.5366) (0.021183,0.5650) (0.024818,0.5854) (0.026538,0.5894) (0.028178,0.5894)};
\addlegendentry{Luna}
\addplot[only marks,mark=diamond*,mark size=1.5pt,mDeepseek,mark options={solid}] coordinates {(0.004711,0.1626) (0.012059,0.3455) (0.020398,0.4431) (0.036821,0.5447) (0.059743,0.5528) (0.065300,0.5528)};
\addlegendentry{DeepSeek}
\addplot[only marks,mark=pentagon*,mark size=1.5pt,mMini,mark options={solid}] coordinates {(0.034364,0.3252) (0.050906,0.3740) (0.061693,0.3821) (0.076644,0.3902) (0.109377,0.3943) (0.138819,0.3943)};
\addlegendentry{GPT-mini}
\end{axis}
\end{tikzpicture}
\par\scriptsize\textbf{(b) is the curve worth its grading?}\par
\begin{tikzpicture}
\begin{axis}[width=\columnwidth,height=4.0cm,xmin=-0.08,xmax=1.38,ymin=-0.06,ymax=0.22,
  xtick={0,0.571,1.254},xticklabels={completion\\0.00,sparse+final\\0.57,dense (5 limits)\\1.25},
  x tick label style={font=\scriptsize,align=center},y tick label style={font=\scriptsize},
  xlabel={additional grading calls / rollout},ylabel={selection gain over completion-only},
  xlabel style={font=\scriptsize,yshift=-2pt},ylabel style={font=\scriptsize},
  axis line style={gray!60},ymajorgrids,grid style={very thin,gray!20},
  legend style={at={(0.03,0.97)},anchor=north west,font=\scriptsize,draw=black!30,fill=white,row sep=-2pt,inner sep=2pt},
  legend cell align=left]
\draw[black!45] (axis cs:-0.08,0) -- (axis cs:1.38,0);
\fill[black] (axis cs:0,0) circle (0.9pt);
\addplot[only marks,mark=square*,mark size=1.6pt,cPos,forget plot,error bars/.cd,y dir=both,y explicit,error bar style={cPos,thick}] coordinates {(0.571,0.0994) += (0,0.0642) -= (0,0.0544)};
\addplot[only marks,mark=square*,mark size=1.6pt,cPos,error bars/.cd,y dir=both,y explicit,error bar style={cPos,thick}] coordinates {(1.254,0.0994) += (0,0.0642) -= (0,0.0544)};
\addlegendentry{limit 10}
\addplot[only marks,mark=*,mark size=1.6pt,cNeg,forget plot,error bars/.cd,y dir=both,y explicit,error bar style={cNeg,thick}] coordinates {(0.571,0.0000) += (0,0.0122) -= (0,0.0144)};
\addplot[only marks,mark=*,mark size=1.6pt,cNeg,error bars/.cd,y dir=both,y explicit,error bar style={cNeg,thick}] coordinates {(1.254,0.0316) += (0,0.0469) -= (0,0.0368)};
\addlegendentry{limit 50}
\end{axis}
\end{tikzpicture}
\caption{(a) Score against logged cost per rollout across limits, per model (\hA{}). (b) Held-out selection
gain against distinct grading calls per rollout for completion-only, sparse (steps \CapTen{} and \CapHundred{} plus
final grades) and dense (five limits) schedules, each relative to completion-only, with 95\% intervals (\hA{},
exploratory). At limit \CapTen{} the sparse and dense schedules grade the same step and so give the same gain.}
\label{fig:cost}
\end{figure}
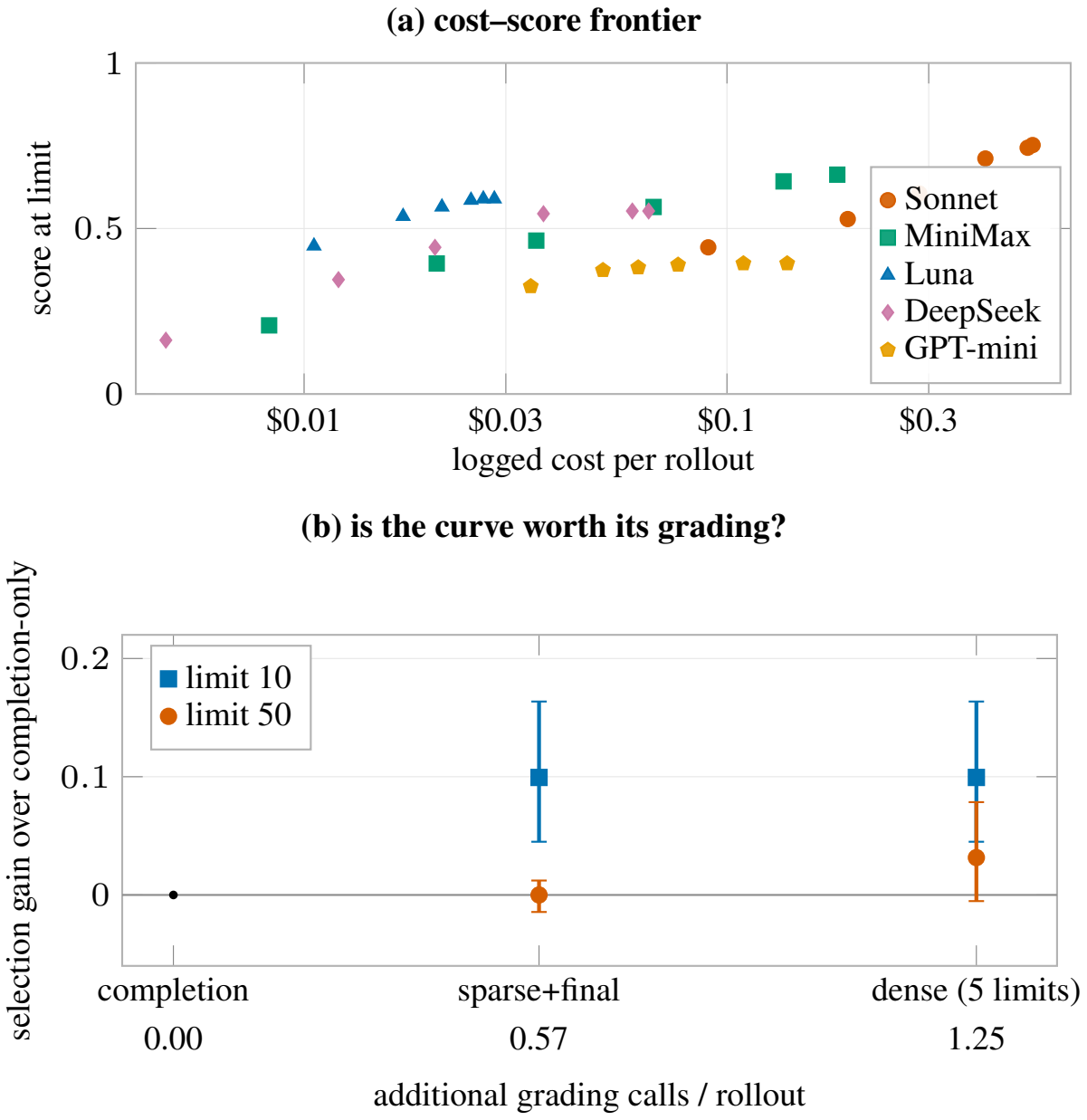

\paragraph{Is the full curve worth its grading?} On \hA{} (\UCRollouts{} fresh-task rollouts, exploratory), choosing a model on half the tasks and scoring it on the other half,
grading steps \CapTen{} and \CapHundred{} plus the final grades of finished runs costs \UCSparseCalls{} distinct grading
calls per rollout and improves held-out selection at step \CapTen{} by \UCTenGain{} over the completion-only shortcut,
which requires no additional grading. Grading every limit costs \UCDenseCalls{} calls, \UCDenseOverSparse{} times as many, with an estimated additional gain over the sparse schedule of \UCFiftyGain{} at limit \CapFifty{}, an interval that only just excludes zero (Figures~\ref{fig:utilcost} and~\ref{fig:cost}b). So when the limit is known, grading that one step suffices; the full curve is needed to find where orderings cross
between caps.

\paragraph{Run-to-run variation.} On \hA{} every curve point averages repeated large-limit runs of each task.
The probability that two runs of the same task disagree at a given cap is \MRunFreshDisMin{}--\MRunFreshDisMax{}
on the fresh tasks (two runs, live grades) and \MRunDiscDisMin{}--\MRunDiscDisMax{} on the discovery set (six runs,
replay grades, averaged over pairs of runs), across models and caps. Run-to-run differences account for \MRunFreshWithinMin{}--\MRunFreshWithinMax{} and
\MRunDiscWithinMin{}--\MRunDiscWithinMax{} of the score variance. A single run per task would therefore give a noisy
curve. Our intervals resample tasks together with all their runs, so they include this variation. Two runs per task
support the population comparisons we report, not statements about individual tasks.

\paragraph{Selection utility.} Over \MSelSplits{} random halvings of the fresh tasks, the model chosen on one half
is scored on the other with live grades, and regret is the held-out gap to the best model (500 fixed halvings; the
gain in Figure~\ref{fig:utilcost} uses its own bootstrap halvings, so the two differ slightly). At step \CapTen{} the
completion-only shortcut loses \MSelCompTen{} against \MSelCurveTen{} for reconstruction and picks a worse model in
\MSelCompTenWorse{} of splits. At caps \CapTwenty{} and \CapThirty{} the difference has the same sign but its interval
includes zero, so the registered prediction is inconclusive (``exceeds'' requires the 95\% interval of the
per-split regret difference to exclude zero). Grading only caps \CapTen{} and \CapHundred{} and carrying them forward
loses \MSelSparseThirty{} and \MSelSparseFifty{} at caps \CapThirty{} and \CapFifty{}, against \MSelCurveThirty{} and
\MSelCurveFifty{}, by point estimate, although under the same rule neither gap is resolved. A fairer sparse arm that also uses
the final grades of finished runs, with a task-level bootstrap of the mean regret difference (pre-registered), gives
\MSpThirty{} and \MSpFifty{} against \MSpCurveThirty{} and \MSpCurveFifty{} for reconstruction: the intermediate
states help by point estimate at caps \CapThirty{} and \CapFifty{}. The registered bootstrap drew different halvings
per arm and let duplicated tasks fall in both halves. After the repair, which uses shared halvings of unique tasks, the cap-\CapFifty{}
difference is \MSpCorrFifty{} with 10,000 resamples, an interval that only just excludes zero (the original 200
resamples gave one that included zero). The two schedules grade the same step at cap \CapTen{}, so their cap-\CapTen{} estimates coincide, and their graded
states differ in \MSpDiffHundred{} rollouts at \CapHundred{}.

\paragraph{Cost.} Replay needs no model calls but is not free in compute. Reconstructing the fresh-task curves (full
replay of every rollout plus grading) took \MCostReplayH{} container-hours, \MCostRatio{} times the \MCostAgentH{}
container-hours of the original agent runs, partly because replay waits out the recorded gaps between steps (at
most 30\,s) so that commands finish as they did originally, and partly because every run is re-executed in a fresh
container. Hashing identical diffs saved \MCostDedupe{} of gradings, and the
diffs occupy \MCostDiffMB{}\,MB. The original runs cost \MCostApiLogged{} in logged API charges
(\MCostApiBilled{} at billed prices). Grading checkpoints recorded during the run took \MCostLiveH{} container-hours
(\MCostLiveRatio{} of the agent runs): an evaluator who can instrument the harness should record checkpoints live,
and replay is the tool for logs that already exist. Full replay used \MCostRatio{} times the original container time, above the registered target of under half, while live-checkpoint grading used \MCostLiveRatio{} of it.

\section{Pre-registered predictions and their verdicts}\label{sec:m47-verdicts}
\paragraph{The real-limit test's registration.} It was registered in week 12 before any of its data existed, after the
open-network run of the same week had to be set aside because MiniMax fetched the task's fix (Appendix~\ref{sec:m54}).
It fixed the 150 fresh tasks, GPT-mini and MiniMax (MiniMax pinned to its first-party host, as in the open-network
run), both harnesses, a real limit of 30 steps, two repeats, and blocking of upstream code hosts inside each container.
One hypothesis: $I(30)\neq0$, confirmed on a harness if its 95\% task-bootstrap interval excludes zero positively,
Holm-adjusted over the two harnesses, with missing grades counted as failures. The blocking method was fixed in a
registered amendment after a smoke test and before the main data. Rollouts that obtained the fix were to be excluded in a
sensitivity analysis (\S\ref{sec:robust}). The broader task-level rule of \S\ref{sec:robust} was not registered.

\paragraph{Budget-unit details.} On \hA{} the long runs repeated the comparison at common budgets set at
quantiles of pooled spend. A token or dollar budget stops a run between saved states, so we replayed every rollout
through step 9 and, for GPT-mini and MiniMax, to the exact step at which each low budget runs out. The registered rule,
which carries the last saved state forward, had confirmed the total-token reversal. On output tokens it is
\MCOutVerdict{} under the registered rule and was not followed up. At billed prices the hard-limit difference is
\MExBillHardLow{} and the crossing-step difference \MExBillSoftLow. A budget rule that forecasts the next step's cost from past
spend, and so can overshoot by one step, leaves both inconclusive. Adverse errors in the pre-step-\CapTen{} replays
change no verdict at the observed rate (\MEarlyRate). At three times that rate they can confirm the token reversal or
refute the billed-dollar one, while the logged-dollar refutation does not move. In both harnesses these are
retrospective budget curves.

Tables~\ref{tab:m47verdicts} and~\ref{tab:m47verdictsb} list the predictions registered for the \hA{} long runs, the
partial-credit analysis, the follow-up analyses (decision value, worst case, steps 1--9, verifier repeat) and the
\hB{} long runs with their verdict. Two registered parts of the follow-up were not run: regrading final states and replay on a grid of
every fifth step beyond step 9. The verifier repeat is reported by source rather than per model, and of the \LCPredictions{} rows \LCNotRun{} was never run and \SHRowsNoResult{} have no result by design or because the quantity was not testable.
Table~\ref{tab:m47p3} gives the replay-minus-live differences behind the replay-validity verdict.
\begin{table*}[t]
\centering\footnotesize
\caption{Registered predictions and verdicts, by name. Appendix~\ref{sec:names} gives the registered
identifiers. This part lists the \hA{} long runs and their registered follow-ups (\LCRowsReplication{} rows), and
Table~\ref{tab:m47verdictsb} the partial-credit analysis (\LCRowsPartial) and the \hB{} long runs (\LCRowsSecond). ``Not run'' rows are registered analyses with no result.}
\label{tab:m47verdicts}
\begin{tabular}{@{}p{0.30\textwidth}@{\hskip 4pt}p{0.40\textwidth}@{\hskip 4pt}p{0.24\textwidth}@{}}\toprule
name & prediction & verdict\\\midrule
{\raggedright reversal prediction\par} & {\raggedright GPT-mini--MiniMax reverses on fresh tasks (steps; $\alpha=\LCFamilyAlpha$)\par} & {\raggedright \textbf{confirmed}\par}\\
{\raggedright per-dollar prediction\par} & {\raggedright per-dollar winner $\neq$ per-score winner at $c\geq 50$\par} & {\raggedright holds (point ranking; no intervals)\par}\\
{\raggedright replay validity\par} & {\raggedright replay$\,=\,$live within $\pm\EquivMargin$ at $c\in\{\LCValidCaps\}$\par} & {\raggedright valid at every limit\par}\\
{\raggedright verifier repeat\par} & {\raggedright second grading of a 10\% sample flips $<2\%$\par} & {\raggedright holds (\MDFlips/\MDN)\par}\\
{\raggedright diff sufficiency\par} & {\raggedright diff grade $=$ full-container clone grade\par} & {\raggedright \LCCloneAgree/\LCCloneN{} agree\par}\\
{\raggedright pairwise change\par} & {\raggedright pairwise differences change between 10 and 150\par} & {\raggedright \LCPFiveSig/\LCPFivePairs{} pairs\par}\\
{\raggedright budget unit\par} & {\raggedright reversal on output tokens\par} & {\raggedright \LCPSixOutVerdict; with steps 1--9: \MCOutVerdict\par}\\
{\raggedright budget unit\par} & {\raggedright reversal on total tokens\par} & {\raggedright \LCPSixTotVerdict; with steps 1--9: \MCTotVerdict{} (superseded: \MExTotVerdict{} at exact stop states)\par}\\
{\raggedright budget unit\par} & {\raggedright reversal on logged dollars\par} & {\raggedright \textbf{\LCPSixUsdVerdict}; with steps 1--9: \MCUsdVerdict\par}\\
{\raggedright budget unit\par} & {\raggedright reversal on dollars, OpenRouter $\times\ORMult$\par} & {\raggedright \LCPSixUsdOrVerdict; with steps 1--9: \MCUsdOrVerdict\par}\\
{\raggedright decision value\par} & {\raggedright completion-only changes $\geq 5$ of 50 decisions, all at $c\leq 30$\par} & {\raggedright partly (\MDecDiffer{} change, \MDecLate{} at $c>30$)\par}\\
{\raggedright worst case\par} & {\raggedright reversal survives adverse uncertain cells\par} & {\raggedright holds\par}\\
{\raggedright stopping rule\par} & {\raggedright total-token reversal at exact stop states\par} & {\raggedright \MExTotVerdict\par}\\
{\raggedright stopping rule\par} & {\raggedright billed-dollar reversal, hard / soft limit\par} & {\raggedright \MExBillHardVerdict{} / \MExBillSoftVerdict\par}\\
{\raggedright decision fidelity\par} & {\raggedright replay and live give the same pairwise decisions ($\leq 3$ of 50 differ)\par} & {\raggedright holds (\MFidDiffer{} differ)\par}\\
{\raggedright selection utility\par} & {\raggedright completion-only selection regret exceeds CURVE's at $c\leq 30$\par} & {\raggedright inconclusive (interval of the per-split difference excludes 0 at 10 only)\par}\\
{\raggedright sparse baseline\par} & {\raggedright selection regret, sparse checkpoints plus final grades vs CURVE\par} & {\raggedright descriptive (favours CURVE at 30--50; at 50 the interval just excludes zero)\par}\\
{\raggedright beyond-150 bound\par} & {\raggedright orderings that can change above 150 steps\par} & {\raggedright one (MiniMax over DeepSeek): unlikely, not excluded\par}\\
{\raggedright reconstruction cost\par} & {\raggedright replay and grading take $<50\%$ of the agent runs' container time\par} & {\raggedright \textbf{not met} (\MCostRatio$\times$)\par}\\
{\raggedright anchors\par} & {\raggedright live (weeks 7--8) vs.\ week-1 replay, 10 tasks\par} & {\raggedright descriptive; DeepSeek higher point estimate at 10\par}\\
\bottomrule\end{tabular}

\end{table*}
\begin{table*}[t]
\centering\footnotesize
\caption{Registered predictions and verdicts (continued): the partial-credit analysis and the
\hB{} long runs.}
\label{tab:m47verdictsb}
\begin{tabular}{@{}p{0.30\textwidth}@{\hskip 4pt}p{0.40\textwidth}@{\hskip 4pt}p{0.24\textwidth}@{}}\toprule
name & prediction & verdict\\\midrule
{\raggedright partial-credit curves\par} & {\raggedright score curves on the share of tests passed\par} & {\raggedright descriptive\par}\\
{\raggedright partial-credit reversal\par} & {\raggedright reversal survives on partial credit\par} & {\raggedright \LCQTwoVerdict\par}\\
{\raggedright early progress\par} & {\raggedright partial credit at 10 predicts final resolution\par} & {\raggedright no positive association (AUROC \LCQThreeAurocMin--\LCQThreeAurocMax)\par}\\
{\raggedright switching what-if\par} & {\raggedright offline switch-at-10 policy\par} & {\raggedright not run\par}\\
{\raggedright confirmation: reversal\par} & {\raggedright GPT-mini--MiniMax reverses under \texttt{mini-swe-agent} (steps; $\alpha=\LCFamilyAlpha$)\par} & {\raggedright \textbf{confirmed}\par}\\
{\raggedright confirmation: replay validity\par} & {\raggedright replay$\,=\,$live within $\pm\EquivMargin$ at $c=\SHValidCapMin$--$\SHValidCapMax$ (8 limits)\par} & {\raggedright valid at every limit (state identity); inconclusive from \SHTrivialFrom{} without ended runs\par}\\
{\raggedright confirmation: early steps\par} & {\raggedright the same at steps \SHValidStepMin--\SHValidStepMax\par} & {\raggedright valid at every step (state identity)\par}\\
{\raggedright confirmation: diff sufficiency\par} & {\raggedright diff grade $=$ clone grade\par} & {\raggedright not re-tested (by design)\par}\\
{\raggedright confirmation: billed cost\par} & {\raggedright provider-reported over logged cost vs.\ $\times\ORMult$\par} & {\raggedright not testable (logged cost is the provider's)\par}\\
{\raggedright confirmation: verifier repeat\par} & {\raggedright second grading of a \SHRegradeShare{} sample of final states flips $<\SHRegradeTarget$\par} & {\raggedright holds by point estimate (\SHRegradeFlips/\SHRegradeN); upper bound \SHRegradeHi\par}\\
{\raggedright confirmation: GPT-mini same-week check\par} & {\raggedright GPT-mini's replayed-at-\CapTen{} minus real limit-\CapTen{} score within $\pm\EquivMargin$\par} & {\raggedright not confirmed (\SHMiniGap)\par}\\
{\raggedright confirmation: budget unit\par} & {\raggedright reversal on total tokens, exact live stop states\par} & {\raggedright \textbf{confirmed}\par}\\
{\raggedright confirmation: budget unit\par} & {\raggedright reversal on dollars (GPT-mini's computed by the harness), exact live stop states\par} & {\raggedright \textbf{confirmed} (narrowly)\par}\\
{\raggedright confirmation: long limit\par} & {\raggedright an ordering changes between \CapLong{} and \SHCapRun{} steps (predicted: none)\par} & {\raggedright holds (0 of \SHLongPairs{} pairs; low power)\par}\\
\bottomrule\end{tabular}

\end{table*}
\begin{table*}[t]
\centering\small
\caption{Replay validity in the \hA{} long runs: replay minus live score per model and cap on the same rollouts (\MFortySevenFresh{} fresh and
\MFortySevenAnchors{} anchor tasks, \LCRollouts{} rollouts), with \EquivCILevel{} task-clustered intervals. The
registered rule deems replay valid at $c$ if every interval lies within $\pm\EquivMargin$. The last row counts
per-rollout agreements among rollouts still running at $c$.}
\label{tab:m47p3}
\resizebox{\textwidth}{!}{\begin{tabular}{lccccc}\toprule
model & $c=10$ & $c=20$ & $c=30$ & $c=50$ & $c=100$\\\midrule
Sonnet & +0.000 [\ensuremath{-}0.013, +0.013] & \ensuremath{-}0.003 [\ensuremath{-}0.009, +0.000] & +0.000 [+0.000, +0.000] & +0.000 [+0.000, +0.000] & +0.000 [+0.000, +0.000]\\
MiniMax & \ensuremath{-}0.003 [\ensuremath{-}0.009, +0.000] & \ensuremath{-}0.003 [\ensuremath{-}0.016, +0.006] & +0.003 [+0.000, +0.009] & \ensuremath{-}0.003 [\ensuremath{-}0.009, +0.000] & \ensuremath{-}0.006 [\ensuremath{-}0.016, +0.000]\\
Luna & \ensuremath{-}0.022 [\ensuremath{-}0.041, \ensuremath{-}0.006] & \ensuremath{-}0.003 [\ensuremath{-}0.009, +0.000] & +0.000 [+0.000, +0.000] & +0.000 [+0.000, +0.000] & +0.000 [+0.000, +0.000]\\
DeepSeek & \ensuremath{-}0.003 [\ensuremath{-}0.016, +0.006] & \ensuremath{-}0.013 [\ensuremath{-}0.022, \ensuremath{-}0.003] & \ensuremath{-}0.006 [\ensuremath{-}0.016, +0.000] & \ensuremath{-}0.003 [\ensuremath{-}0.009, +0.000] & +0.000 [+0.000, +0.000]\\
GPT-mini & \ensuremath{-}0.003 [\ensuremath{-}0.009, +0.000] & +0.000 [+0.000, +0.000] & +0.003 [+0.000, +0.009] & +0.000 [+0.000, +0.000] & \ensuremath{-}0.003 [\ensuremath{-}0.009, +0.000]\\
agreement & 1331/1349 & 876/885 & 585/589 & 282/284 & 85/88\\\bottomrule\end{tabular}

}
\end{table*}
\paragraph{Sample.} The sample comprises \LCRollouts{} rollouts, and \LCNeverStarted{} never-started trials were replaced by their
registered reruns. Diff--clone disagreements number \LCCloneDiffPassCloneFail{} diff-pass/clone-fail at \CapTen{} and
\LCCloneDiffFailClonePass{} diff-fail/clone-pass at \CapThirty{}, and \LCCloneSkipped{} clones had no matching rollout.
\paragraph{Budget axes.} Budgets are common to all models, set at the \LCPSixQuantiles{} quantiles of pooled
final spend. The registration's ``quantiles of each model's spend'' was read as common budgets, since a reversal
is tested at budgets shared by both models. A rollout's score at budget $B$ is the grade of its last checkpoint whose spend is
at most $B$, and zero if $B$ is below its step-\CapTen{} spend, the same rule for every model. For GPT-mini minus MiniMax
at the lowest and highest budget, with intervals at $\alpha=\LCFamilyAlpha$, the differences are \LCPSixOutLow{} and
\LCPSixOutHigh{} in output tokens (\LCPSixOutVerdict), \LCPSixTotLow{} and \LCPSixTotHigh{} in total tokens (\LCPSixTotVerdict),
\LCPSixUsdLow{} and \LCPSixUsdHigh{} in logged dollars (\LCPSixUsdVerdict), and \LCPSixUsdOrLow{} and \LCPSixUsdOrHigh{}
in dollars with OpenRouter costs $\times\ORMult$ (\LCPSixUsdOrVerdict). At the lowest dollar budget
(\LCPSixUsdLowBudget{} per task) GPT-mini scores \LCPSixUsdMiniLow{} against MiniMax's \LCPSixUsdMinimaxLow{}, and the
output-token budgets run from \LCPSixOutLowBudget{} to \LCPSixOutHighBudget{} tokens.
\emph{Steps 1--9.} The zero rule above left the lowest registered budgets mostly unobserved (\LCFloorUsdMini{} of
GPT-mini's rollouts at the lowest dollar budget had no state below step \CapTen{}). A registered follow-up replayed every
fresh-task rollout to step 9, graded each state (\MCMissing{} of the states could not be graded), and took the spend
at each step from the trajectory, which matches the live step-\CapTen{} record for every checked rollout. Rerunning
the registered test gives GPT-mini minus MiniMax at the lowest and highest budget of \MCOutLow{} and
\MCOutHigh{} in output tokens (\MCOutVerdict), \MCTotLow{} at \MCTotLowBudget{} tokens and \MCTotHigh{}
in total tokens (\MCTotVerdict), \MCUsdLow{} and \MCUsdHigh{} in logged dollars (\MCUsdVerdict), and \MCUsdOrLow{} and
\MCUsdOrHigh{} in billed dollars (\MCUsdOrVerdict). An unregistered sweep over \MCSweepN{} budgets (same alpha per budget, uncorrected across budgets) finds GPT-mini
never ahead in logged dollars (behind at \MCUsdBehind{}), and in billed dollars ahead from \MCBillAheadLo{} to
\MCBillAheadHi{} per task (largest \MCBillAheadIv{}) and behind at every budget from \MCBillBehindFrom{}. In output tokens, GPT-mini is ahead at the lowest swept budget. These use the registered rule, which carries a rollout's last saved state forward. A registered follow-up graded the exact state at which each budget stops a run, for GPT-mini and MiniMax at the low budgets (\MExCovered{} of \MExNeeded{} states): the total-token reversal becomes \MExTotVerdict{} (\MExTotLow{} at the lowest budget), the billed-dollar window disappears under a hard limit, and the billed-dollar endpoints are \MExBillHardVerdict{} under a hard limit (\MExBillHardLow{}) and \MExBillSoftVerdict{} if the step that crosses the budget may finish (\MExBillSoftLow{}). The analysis scripts are in the artifact.
\paragraph{Partial credit.} Cells without a test report, \LCNoReportMin{}--\LCNoReportMax{} per cap, count
zero. The early-progress analysis restricts to the \LCQThreeN{} rollouts not resolved by step \CapTen{}. In that subset, the within-model area under the receiver operating characteristic curve (AUROC) of partial
credit at \CapTen{} for final resolution is \LCQThreeAurocMin{}--\LCQThreeAurocMax{}, and only Sonnet's interval
lies below chance (\LCQThreeSonnet{}). These AUROCs pool rollouts across tasks and so carry task difficulty, and we
draw no conclusion about what an early edit means for a single rollout. The registered offline switching what-if
was not computed.

\section{Deviations in the \hB{} long runs}\label{sec:m53-dev}
The first job was stopped early because agent installation hit the container setup limit, and its \SHAbortTrials{}
trials with model calls are excluded. Its replacement raised that limit to \SHSetupTimeout{}\,s, which affects
installation only. The harness also stopped every run at a wall-clock limit of \SHClockOld{}\,s, which the
registration did not consider. It ended \SHClockMinimax{} MiniMax and \SHClockDeepseek{} DeepSeek runs after \SHClockStepLo{}
to \SHClockStepHi{} steps, before their step limit, so for long runs the clock rather than the step limit
decided where they stopped. We raised the limit to \SHClockNew{}\,s and reran every timed-out trial in full, keeping the
originals on disk and out of the analysis, and no later trial timed out. A rerun is an independent draw for the same
model and task, but choosing which draws to keep can bias a comparison, so we also set the kept replacements of all
\SHWorstTrials{} excluded GPT-mini and MiniMax trials (timed out, cancelled when a job was stopped, or never started)
against the reversal: GPT-mini minus MiniMax is then \SHWorstTen{} at step \CapTen{} and
\SHWorstLong{} at step \CapLong{}, still confirmed. This bound covers the registered pair, and Table~\ref{tab:m53grid} applies the same assignment to the other pairs. Live and replayed states must share an index unit: indexing live states by command and replayed states by model call makes replay look optimistic at early steps, so all reported score and reversal analyses index states by model call.

\paragraph{Other pairs (exploratory).} Applying the \hA{} long runs' reversal rule (early caps $\{\EarlyCaps\}$, long cap
\CapLong, $\alpha=\LCFamilyAlpha$) to all ten pairs on \hB{}, post hoc, finds the \SHGridN{} reversing pairs
of Table~\ref{tab:m53grid} in \S\ref{sec:rq2}. Under the adverse assignment of each pair's own excluded and rerun trials, \SHGridAdverse{}
still reverse. In every reversing pair the early leader is GPT-mini or Luna, the two models that submit early, which
describes the pattern without establishing its cause.
 \SHLunaMissing{} Luna cells never started on either attempt and are
missing from the sample. After one retry with a longer grading limit, \SHReplayFail{} of the \SHReplayRetried{}
replays that timed out in grading still fail, and they enter only the adverse sensitivity. Replay stores each
rollout's last model call as its final state, so \SHBoundary{} rollout--step pairs are matched through that state,
whose hash equals the live one in every case. The budget-unit test registered provider-billed dollars, but GPT-mini's
API returns no cost, so its dollars are the harness's own figure.

\section{Limit reminders}\label{sec:aware}
\begin{figure}[t]
\centering
\definecolor{mSonnet}{HTML}{D55E00}
\definecolor{mMinimax}{HTML}{009E73}
\definecolor{mLuna}{HTML}{0072B2}
\definecolor{mDeepseek}{HTML}{CC79A7}
\definecolor{mMini}{HTML}{E69F00}
\definecolor{cPos}{HTML}{0072B2}\definecolor{cNeg}{HTML}{D55E00}
\begin{tikzpicture}
\begin{groupplot}[group style={group size=2 by 1,horizontal sep=1.7cm},height=5.0cm,width=0.47\columnwidth,xmin=-0.12,xmax=1.12,clip=false,
  xtick={0,1},xticklabels={blind,aware},tick label style={font=\scriptsize},title style={font=\footnotesize,yshift=-2pt},
  ylabel style={font=\scriptsize},yticklabel style={/pgf/number format/fixed},axis line style={gray!60},ymajorgrids,grid style={very thin,gray!20}]
\nextgroupplot[title={confirmed completion by step \CapThirty},ymin=0.1,ymax=0.95,ytick={0.2,0.4,0.6,0.8}]
\draw[mSonnet,line width=1.1pt] (axis cs:0,0.4107) -- (axis cs:1,0.7154);
\addplot[only marks,mark=o,mark size=1.6pt,mSonnet,thick,forget plot] coordinates {(0,0.4107)};
\addplot[only marks,mark=*,mark size=1.6pt,mSonnet,forget plot] coordinates {(1,0.7154)};
\node[font=\scriptsize,text=mSonnet!85!black,anchor=west,inner sep=1pt] at (axis cs:1.08,0.7154) {Sonnet};
\draw[mMinimax,line width=1.1pt] (axis cs:0,0.2101) -- (axis cs:1,0.3659);
\addplot[only marks,mark=o,mark size=1.6pt,mMinimax,thick,forget plot] coordinates {(0,0.2101)};
\addplot[only marks,mark=*,mark size=1.6pt,mMinimax,forget plot] coordinates {(1,0.3659)};
\node[font=\scriptsize,text=mMinimax!85!black,anchor=west,inner sep=1pt] at (axis cs:1.08,0.3568) {MiniMax};
\draw[mLuna,line width=1.1pt] (axis cs:0,0.7203) -- (axis cs:1,0.8374);
\addplot[only marks,mark=o,mark size=1.6pt,mLuna,thick,forget plot] coordinates {(0,0.7203)};
\addplot[only marks,mark=*,mark size=1.6pt,mLuna,forget plot] coordinates {(1,0.8374)};
\node[font=\scriptsize,text=mLuna!85!black,anchor=west,inner sep=1pt] at (axis cs:1.08,0.8080) {Luna};
\draw[mDeepseek!55,thin,dashed] (axis cs:0,0.3739) -- (axis cs:1,0.4228);
\addplot[only marks,mark=o,mark size=1.6pt,mDeepseek,thick,forget plot] coordinates {(0,0.3739)};
\addplot[only marks,mark=*,mark size=1.6pt,mDeepseek,forget plot] coordinates {(1,0.4228)};
\node[font=\scriptsize,text=mDeepseek!85!black,anchor=west,inner sep=1pt] at (axis cs:1.08,0.4318) {DeepSeek};
\draw[mMini!55,thin,dashed] (axis cs:0,0.8584) -- (axis cs:1,0.8537);
\addplot[only marks,mark=o,mark size=1.6pt,mMini,thick,forget plot] coordinates {(0,0.8584)};
\addplot[only marks,mark=*,mark size=1.6pt,mMini,forget plot] coordinates {(1,0.8537)};
\node[font=\scriptsize,text=mMini!85!black,anchor=west,inner sep=1pt] at (axis cs:1.08,0.8830) {GPT-mini};
\nextgroupplot[title={score at limit \CapThirty},ymin=0.3,ymax=0.75,ytick={0.3,0.4,0.5,0.6,0.7}]
\draw[mSonnet,line width=1.1pt] (axis cs:0,0.6071) -- (axis cs:1,0.6829);
\addplot[only marks,mark=o,mark size=1.6pt,mSonnet,thick,forget plot] coordinates {(0,0.6071)};
\addplot[only marks,mark=*,mark size=1.6pt,mSonnet,forget plot] coordinates {(1,0.6829)};
\node[font=\scriptsize,text=mSonnet!85!black,anchor=west,inner sep=1pt] at (axis cs:1.08,0.6829) {Sonnet};
\draw[mMinimax!55,thin,dashed] (axis cs:0,0.4622) -- (axis cs:1,0.5528);
\addplot[only marks,mark=o,mark size=1.6pt,mMinimax,thick,forget plot] coordinates {(0,0.4622)};
\addplot[only marks,mark=*,mark size=1.6pt,mMinimax,forget plot] coordinates {(1,0.5528)};
\node[font=\scriptsize,text=mMinimax!85!black,anchor=west,inner sep=1pt] at (axis cs:1.08,0.5499) {MiniMax};
\draw[mLuna!55,thin,dashed] (axis cs:0,0.5763) -- (axis cs:1,0.5935);
\addplot[only marks,mark=o,mark size=1.6pt,mLuna,thick,forget plot] coordinates {(0,0.5763)};
\addplot[only marks,mark=*,mark size=1.6pt,mLuna,forget plot] coordinates {(1,0.5935)};
\node[font=\scriptsize,text=mLuna!85!black,anchor=west,inner sep=1pt] at (axis cs:1.08,0.5799) {Luna};
\draw[mDeepseek,line width=1.1pt] (axis cs:0,0.4783) -- (axis cs:1,0.5935);
\addplot[only marks,mark=o,mark size=1.6pt,mDeepseek,thick,forget plot] coordinates {(0,0.4783)};
\addplot[only marks,mark=*,mark size=1.6pt,mDeepseek,forget plot] coordinates {(1,0.5935)};
\node[font=\scriptsize,text=mDeepseek!85!black,anchor=west,inner sep=1pt] at (axis cs:1.08,0.6099) {DeepSeek};
\draw[mMini!55,thin,dashed] (axis cs:0,0.3894) -- (axis cs:1,0.4228);
\addplot[only marks,mark=o,mark size=1.6pt,mMini,thick,forget plot] coordinates {(0,0.3894)};
\addplot[only marks,mark=*,mark size=1.6pt,mMini,forget plot] coordinates {(1,0.4228)};
\node[font=\scriptsize,text=mMini!85!black,anchor=west,inner sep=1pt] at (axis cs:1.08,0.4228) {GPT-mini};
\end{groupplot}
\end{tikzpicture}
\caption{Limit-reminder run (aware, $n=\EFiveStarted{}$) against the emulation check at 30 steps (blind, $n=\EThreeStarted{}$)
at cap \CapThirty{} on the \nTasks{} discovery tasks, using started rollouts from consecutive days. Slopes join each model's
blind (open) and aware (filled) value. Solid slopes have a \CILevel{} task-clustered interval for the change that
excludes zero, and dashed ones do not. The left panel shows confirmed completion by step \CapThirty{}, the right success at the cap.}
\label{fig:aware}
\end{figure}
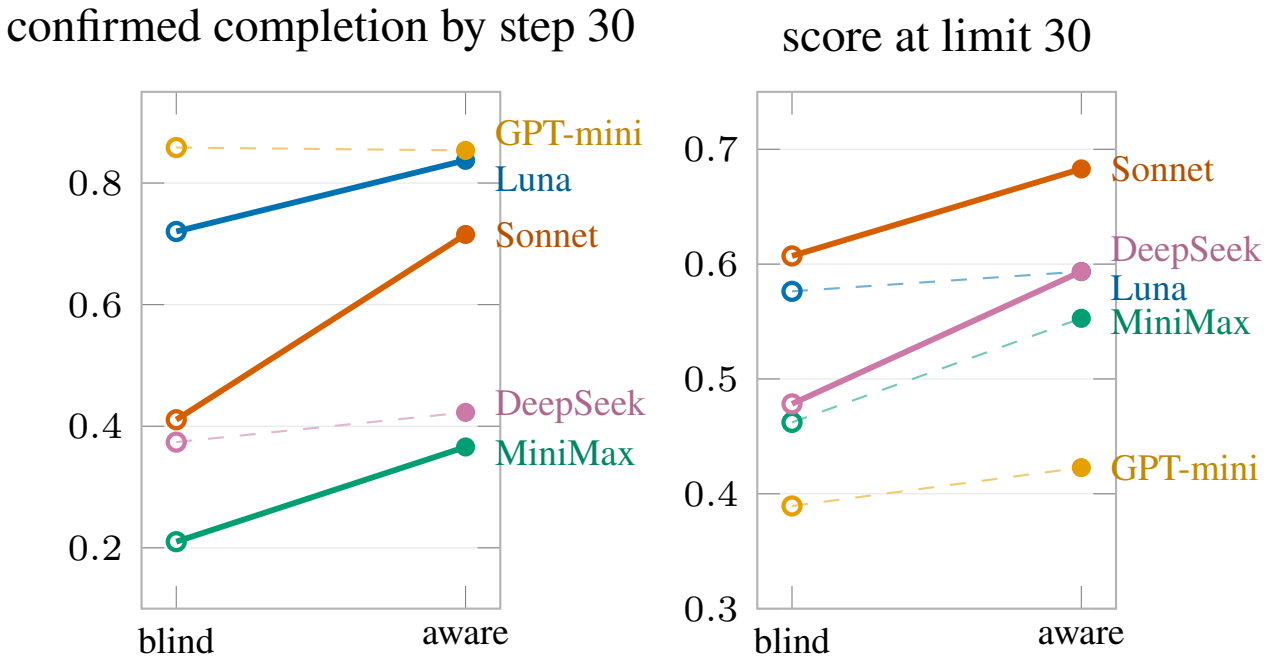

Figure~\ref{fig:aware} shows the limit-reminder comparison of \S\ref{sec:rq4}.

\section{Descriptive grids on the discovery tasks: \hB{} and a second benchmark}\label{sec:grids}
\paragraph{Harness.} At cap \CapLong{} on the discovery tasks, no model differs detectably between
\texttt{mini-swe-agent} and \texttt{terminus-2} on all tasks, although we had predicted that the harness would move at
least one model's score.
After post hoc network-task exclusion, DeepSeek's difference is \HarnessNoNetDeepseek{}.
Its point rank changes from \RankHarnDeepseekTerm{} to \RankHarnDeepseekMini{}, but harness and serving period
are confounded. GPT-mini's point ordering against MiniMax reverses between caps \CapTen{} and \CapLong{}, and
cap-stopped credit at \CapThirty{} differs by model (task-stratified permutation $p=\MiniPFifteenP$).
These replay results are descriptive because the grid fell short of its fidelity gate. Step counts are also
harness-specific: MiniMax's cap-\CapTen{} score is \HarnCurveMinimaxTen{} here versus \RealMinimaxTen{} under
\texttt{terminus-2}. The \hB{} long runs are a separate, pre-registered study with live states, and confirm the GPT-mini--MiniMax
reversal on the fresh tasks under the same harness (\S\ref{sec:rq2}).

\paragraph{Benchmark.} On \MLTasks{} Multilingual tasks (\MLRollouts{} rollouts), the pooled cap-\CapLong{}
score is \MLPooled{}, above the registered floor. Of \nPairs{} pairs, \MLPTwelveSig{} change their difference between caps \CapThirty{}
and \CapLong{} with uncorrected intervals excluding zero, but none reverses with both endpoints excluding zero.
Cap-stopped credit differs by model ($p=\MLPElevenP$). This grid also fell short of its fidelity gate, so these
patterns do not establish generalisation of the discovery reversals. In both grids every conclusion stated here
survives setting each final-state disagreement or missing grade against it, but replay errors at intermediate caps of
rollouts whose final state agreed are not bounded.

\section{Discovery task selection}\label{sec:selection}
The discovery-study pre-registration records an operationally screened pool of \InitialTaskPool{} tasks.
\NetworkExcluded{} could not run with internet disabled because the harness installed \texttt{tmux} over the
network, and another task failed its smoke test. The retained \nTasks{} tasks were therefore not a random sample of
Verified. The fresh tasks of the long runs use the separate screening and sampling procedure in
\S\ref{sec:m47}.

\section{The emulation check at \CapThirty{} steps in detail}\label{sec:e3}
\begin{table*}[t]
\centering\small
\caption{Real \CapThirty{}-step rerun against emulation. ``emulated'' is $F_m(\CapThirty)$ from the cap-150 study with its
task-bootstrap interval, and ``real $F$'' is the same quantity in the rerun. The column emulated $S(30)$ is the non-completion probability from the discovery study, and $g^{\mathrm{cap}}(30)$ is the success rate among rerun rollouts stopped by the step cap, ``real score'' counts every rerun rollout, and the last column is the emulated bound on the score. Real values count
rollouts that failed in setup as unsuccessful, whereas the emulated ones have no setup failures.}
\label{tab:e3}
\IfFileExists{tables/tab_e3.tex}{\begin{tabular}{lccccrccc}
\toprule
& \multicolumn{2}{c}{emulated $F(30)$} & real & & \multicolumn{2}{c}{stopped at limit} & real & emulated \\
model & value & 95\% CI & $F(30)$ & emulated $S(30)$ & $n$ & $g^{\mathrm{cap}}(30)$ & score & bound \\
\midrule
Sonnet & 0.341 & [0.224, 0.463] & 0.317 & 0.593 & 66 & 0.439 & 0.553 & [0.341, 0.935] \\
Luna & 0.504 & [0.370, 0.638] & 0.472 & 0.264 & 27 & 0.296 & 0.553 & [0.504, 0.768] \\
GPT-mini & 0.382 & [0.260, 0.508] & 0.358 & 0.159 & 15 & 0.000 & 0.358 & [0.382, 0.541] \\
MiniMax & 0.240 & [0.138, 0.350] & 0.179 & 0.732 & 94 & 0.351 & 0.447 & [0.240, 0.972] \\
DeepSeek & 0.244 & [0.138, 0.358] & 0.293 & 0.679 & 72 & 0.264 & 0.447 & [0.244, 0.923] \\
\bottomrule
\end{tabular}

}{\textcolor{red}{TBD}}
\end{table*}
\paragraph{The emulated curve is consistent with a real cap.} The rerun's \eThreeN{} rollouts ended as
\eThreeChNatural{} natural, \eThreeChCap{} at the cap, \eThreeChUndeclared{} undeclared, \eThreeChHarness{} harness
errors and \eThreeChSetupN{} setup failures. For all \nModels{} models the real $F_m(\CapThirty)$ lies inside the \CILevel{} interval
of the emulated value (\eThreeInsideCount{} of \nModels{}). A stricter two-sample task-clustered interval for real minus
emulated, added after the pre-registration, includes zero for four models and excludes it for MiniMax
(\eThreeDriftMinimax), whose real $F_m(\CapThirty)$ is lower than the emulated one. The intervals have
half-widths of \driftHalfWidthMin{} to \driftHalfWidthMax. The rerun came \eThreeDaysAfter{} days after the discovery study, and MiniMax is served through an unpinned router, so this is either a difference in serving conditions or a departure from the emulation assumptions for that model, and \S\ref{sec:rq6} returns to it.

\paragraph{The real cap-\CapThirty{} comparison does not establish a lead for Luna.} The real \CapThirty{}-step score of
Luna minus Sonnet is \eThreeDLS{} \eThreeDLSCI{} over all rollouts and
\eThreeDLSStarted{} \eThreeDLSStartedCI{} over rollouts whose agent started, so neither interval
excludes zero. The registered criterion for a Luna lead was not met.
The reason lies in the term that emulation leaves out. The credit that stopped rollouts receive, $g_m^{\mathrm{cap}}(\CapThirty)$, ranges
from \gMin{} to \gMax{} across models: Sonnet stopped at the cap with a passing fix
already in place in \eThreeGSonnet{} of its stopped rollouts, compared with \eThreeGLuna{} for Luna
and \eThreeGMini{} for GPT-mini. A passing state can precede confirmed completion.

\paragraph{The score gap differs across runs.} Sonnet leads
Luna by \gapOneFifty{} at cap \CapLong{} and by \gapThirty{} at cap \CapThirty{}, a change of \gapChange{}
\gapChangeCI{} (task-clustered bootstrap over the two runs). Both values count every rollout whose agent started,
with harness and verifier failures as unsuccessful, and none failed in setup at cap \CapLong{}. Over graded rollouts only, the
lead is \gapOneFiftyGraded{} and \gapThirtyGraded, a change of \gapChangeGraded. At cap \CapThirty{} these are the two leading
models and their difference is no longer distinguishable from zero. As pre-registered, with every rollout counted, \eThreePThreeAll{} of \nModels{} real scores lie inside their emulated bounds
(the bounds prediction), and \eThreePThreeMissAll{} falls just below its bound. Excluding the \eThreeSetup{} (\eThreeSetupPct) rollouts that
failed in setup, before the agent was started, brings all \eThreePThreeStarted{} inside.

\paragraph{Deviations from the pre-registration.} The pre-registered emulated values were computed with an
earlier channel rule that did not read the completion marker. They differ from the emulated values in
Table~\ref{tab:e3} by at most \preregMaxDiff{}, and the emulated bounds by at most \preregMaxDiffU{}, and no verdict
changes. The two-sample drift test and the started-only analysis
were added after the data arrived. Setup failures, which did not occur in the discovery study, most likely came from
load on the shared evaluation machine and are reported, not rerun.

\section{Pitfalls this design avoids}\label{sec:wrong}
Each check below changed a number or a label during the study. We list them because anyone repeating this kind of
measurement is likely to meet them.
\paragraph{Cap comparisons across populations.} Setting a \oldCapCap-step cap against \CapLong{} across two studies
(\oldCapModels{} model on \oldCapTasks{} tasks at \oldCapReps{} repeats, against five models on \nTasks{} tasks at six)
suggests that the cap ``invents'' a horizon effect. That comparison mixes two populations. Proposition~\ref{prop:emu}
holds the population fixed and varies only the cap.
\paragraph{Harness errors occur mid-trajectory.} Harness errors can look like failures before the agent acts. The
trajectories show \harnessStepsMin{} to \harnessStepsMax{} agent steps before each error.
\paragraph{Unconfirmed completions.} A rule that treats any rollout whose last step called \texttt{mark\_task\_complete}
as a confirmed completion also counts a first, unconfirmed call on the final turn that the cap cut off. Labelling these
correctly moves \UnconfAware{} limit-aware and \UnconfBlind{} limit-blind rollouts at \CapThirty{} steps and removes an
apparent declaration-rate drift of DeepSeek.
\paragraph{Estimators checked against known answers.} A dispersion statistic that divides across-task
variance by a pooled binomial term measures task heterogeneity, so we do not use it. A Spearman correlation computed with
\texttt{argsort(argsort(x))} breaks ties arbitrarily, so we use average-tie ranks. The emulation-check rerun's bootstrap first
resampled tasks non-uniformly. Fixing it left every verdict unchanged and moved one interval off zero.

\section{Names and registered identifiers}\label{sec:names}
Table~\ref{tab:runs} lists every model-evaluation run.
\begin{table*}[t]
\centering\footnotesize\setlength{\tabcolsep}{2.5pt}
\caption{Model-evaluation runs and the names used for them. All runs use the \nTasks{}-task discovery set unless stated.
``Reps'' is repeats per (model, task), and ``period'' is the week of collection, counting the discovery study as week 1. Each collection took
\PeriodSpanMin--\PeriodSpanMax{} days, and the follow-ups began \PeriodGapWeeks{} weeks after the discovery study. Serving
period matters for the drift comparisons of \S\ref{sec:rq6}. Follow-up data collection was pre-registered before
launch, whereas replay analyses use existing rollouts. The \hB{} long runs and the same-week GPT-mini runs form one study, which
cost \SHSpend{} in logged API charges, smoke tests and excluded trials included. ``Both'': \texttt{terminus-2} and
\texttt{mini-swe-agent}.}
\label{tab:runs}
\begin{tabular}{llllrll>{\raggedright\arraybackslash}p{3.3cm}}
\toprule
run & period & harness & models & limit & reps & rollouts & purpose \\
\midrule
150-step discovery study & \PeriodMain & terminus-2 & \nModels & \CapLong & \nRepeats & \nRollouts & curves by replay (\S\ref{sec:rq1}, \ref{sec:rq2}) \\
emulation check, 30 steps & \PeriodEThree & terminus-2 & \nModels & \CapThirty & \nFollowRepeats & \eThreeN & cap-30 validation (\S\ref{sec:rq3}) \\
limit-reminder run & \PeriodEFive & terminus-2, reminder & \nModels & \CapThirty & \nFollowRepeats & \EFiveRollouts & limit-aware variant (\S\ref{sec:rq4}) \\
discovery run, \hB{} & \PeriodHarness & mini-swe-agent & \nModels & \CapLong & \nFollowRepeats & \MiniRollouts & harness comparison (\S\ref{sec:rq5}) \\
Multilingual run & \PeriodML & terminus-2 & \nModels & \CapLong & \nFollowRepeats & \MLRollouts & \MLTasks{} Multilingual tasks (\S\ref{sec:rq5}) \\
emulation check, 10 steps & \PeriodMFortyFive & terminus-2 & \nCapTenModels & \CapTen & \nFollowRepeats & \MFortyFiveRollouts & real 10-step check (\S\ref{sec:rq2}, \ref{sec:rq3}) \\
emulation check, rerun & \PeriodMFortySix & terminus-2 & \nDriftModels & \CapThirty & \nFollowRepeats & \MFortySixRollouts & same-week drift, replay (\S\ref{sec:rq3}, \ref{sec:rq6}) \\
long runs, \hA{} & \PeriodMFortySeven & terminus-2, checkpoints & \nModels & \CapLong & \MFortySevenReps & \LCRollouts & \MFortySevenFresh{} fresh tasks plus \MFortySevenAnchors{} anchors, live snapshots (\S\ref{sec:m47}, \ref{sec:rq2}) \\
long runs, \hB{} & \PeriodMFiftyThree & mini-swe-agent & \nModels & \SHCapRun & \SHRepsOne--\SHRepsPair & \SHRollouts & fresh tasks, live snapshots (\S\ref{sec:m53}) \\
same-week GPT-mini runs & \PeriodMFiftyThree & terminus-2 & \SHTermModels & \CapTen, \CapThirty & \SHTermReps & \SHTermRollouts & GPT-mini's cap-\CapTen{} gap (\S\ref{sec:rq3}) \\
open-network run (set aside) & \PeriodMFiftyFour & both & 2 & \CapTen, \CapThirty, \CapLong & 1--2 & 3{,}000 & upstream fixes fetched (App.~\ref{sec:m54}) \\
real-limit test & \PeriodMFiftyFive & both, hosts blocked & 2 & \CapThirty & 2 & 1{,}200 & two readings at a real limit (\S\ref{sec:rq-missing}) \\
\bottomrule
\end{tabular}
\end{table*}

One pre-registered run, on Terminal-Bench, was stopped early by an error in its spending safeguard after \EFourARollouts{} rollouts and is not analysed. The text names runs and predictions by content. Table~\ref{tab:names} maps each name to the identifier under
which it was registered and stored in the artifact (\texttt{prereg/}, \texttt{results/}).
\begin{table}[t]
\centering\footnotesize
\caption{Plain names used in this paper and their registered identifiers.}
\label{tab:names}
\begin{tabular}{@{}p{0.60\columnwidth}p{0.36\columnwidth}@{}}\toprule
name in the text & registered identifier\\\midrule
150-step discovery study & main study, M32\\
emulation check, 30 steps & M37, run E3\\
extended gold-patch control & M37, run E1\\
ungraded-cell rerun & M37, run E2\\
limit-reminder run & M39, run E5\\
stopped Terminal-Bench run & M39, run E4a\\
discovery run on \hB{} & M41 and M42\\
Multilingual run & M40\\
emulation check, 10 steps & M45\\
emulation check, rerun & M46\\
long runs, \hA{} & M47\\
partial-credit analysis & M48\\
reversal rule (discovery) & prediction 1, analysis M43\\\midrule
Luna leads (emulation check, 30 steps) & M37 P1\\
emulation consistency (30-step run) & M37 P2\\
bounds (emulation check, 30 steps) & M37 P3\\
verifier failure recurs (gold-patch control) & M37 P4\\
harness errors recur (cell rerun) & M37 P5\\
completion-only success change (reminder run) & M39 P9\\
DeepSeek completion rise (reminder run) & M39 P10\\
credit differs (Multilingual run) & M40 P11\\
pair changes (Multilingual run) & M40 P12\\
fidelity gate (Multilingual run) & M40 P13\\
harness moves a score (discovery run on \hB{}) & M41 P14\\
credit differs (discovery run on \hB{}) & M41 P15\\
rank changes (discovery run on \hB{}) & M41 P16\\
reversal prediction (\hA{} long runs) & M47 P1\\
per-dollar prediction & M47 P2\\
replay validity & M47 P3\\
diff sufficiency & M47 P4\\
pairwise change & M47 P5\\
budget unit & M47 P6; M49 C\\
decision value; worst case; verifier repeat & M49 A; B; D\\
reconstruction cost; stopping rule & M50 B; A\\
partial-credit curves; reversal & M48 Q1; Q2\\
early progress; switching what-if & M48 Q3; Q4\\
decision fidelity; selection utility & M51 B; C\\
sparse baseline; beyond-150 bound & M52 A; B\\
anchors (\hA{} long runs) & M47, anchor analysis\\\midrule
long runs, \hB{} & M53\\
open-network run (set aside) & M54\\
real-limit test (code hosts blocked) & M55\\
same-week GPT-mini runs & M53\\
confirmation: reversal; replay validity & M53 Q1; Q2\\
confirmation: early steps & M53 Q2e\\
confirmation: diff sufficiency; billed cost & M53 Q3; Q4\\
confirmation: verifier repeat & M53 Q5\\
confirmation: GPT-mini same-week check & M53 Q6\\
confirmation: budget unit; long limit & M53 Q7; Q8\\
\bottomrule\end{tabular}
\end{table}

\end{document}